\documentclass[10pt,twocolumn,letterpaper]{article}

\usepackage{cvpr}      %

\newcommand{\CSstar}{CineSync$^{\star}$}
\newcommand{\gain}{\Delta}
\newcommand{\ci}[2]{{\scriptsize$[#1,\,#2]$}}

\newcommand{\fitwidth}[1]{\resizebox{\ifdim\width>\linewidth\linewidth\else\width\fi}{!}{#1}}
\newcommand{\stk}[1]{\begingroup\renewcommand{\ci}[2]{\\[-2.5pt]{\scriptsize$[##1,\,##2]$}}\begin{tabular}[t]{@{}c@{}}#1\end{tabular}\endgroup}

\usepackage{array}
\newcolumntype{L}[1]{>{\raggedright\arraybackslash}p{#1}}

\definecolor{cvprblue}{rgb}{0.21,0.49,0.74}

\usepackage{pgfplots}
\pgfplotsset{compat=1.18}
\usepgfplotslibrary{groupplots}
\pgfplotsset{
  suppstyle/.style={
    font=\footnotesize, tick label style={font=\footnotesize}, label style={font=\footnotesize},
    title style={font=\footnotesize\bfseries, yshift=-2pt},
    legend style={font=\footnotesize, draw=none, fill=white, fill opacity=0.85, text opacity=1},
    legend cell align=left,
    axis lines*=left, axis line style={gray!70},
    grid=major, grid style={gray!18, line width=0.3pt},
    tick align=outside, major tick length=2pt, tick style={gray!70},
    every axis plot/.append style={line width=0.9pt},
    mark size=1.8pt,
    enlarge x limits=0.04, enlarge y limits=0.06,
  },
  supp dot/.style={only marks, mark=*, mark size=2.4pt, error bars/.cd, x dir=both, x explicit, error bar style={line width=1.1pt}, error mark options={rotate=90, mark size=2pt}},
}
\pgfplotsset{suppbig/.style={suppstyle, font=\footnotesize, tick label style={font=\footnotesize}, label style={font=\footnotesize}, title style={font=\footnotesize\bfseries, yshift=-2pt}, legend style={font=\footnotesize, draw=none, fill=white, fill opacity=0.85, text opacity=1}}}
\usetikzlibrary{arrows.meta,positioning,calc,shapes.geometric,decorations.pathreplacing}
\pgfplotsset{w5big/.style={font=\footnotesize, tick label style={font=\footnotesize}, label style={font=\footnotesize}, title style={font=\footnotesize\bfseries, yshift=-2pt}}}
\pgfplotsset{w5row/.style={suppstyle,w5big,y dir=reverse,axis x line*=bottom,axis y line*=left,ytick style={draw=none},clip=false,ymajorgrids=false,enlarge y limits=false,yticklabel style={align=right},scaled x ticks=false,xticklabel style={/pgf/number format/fixed}}}
\tikzset{w5v/.style={anchor=west,font=\footnotesize,inner sep=1.5pt,text=black!75}}
\usepackage{booktabs}
\usepackage{placeins} %
\usepackage{xcolor}
\definecolor{vgreen}{HTML}{1F8A70}   %
\definecolor{vgrey}{HTML}{9A9890}    %
\definecolor{vorange}{HTML}{E07B39}  %
\definecolor{vblue}{HTML}{3A6EA5}    %
\definecolor{vred}{HTML}{B5443B}     %
\providecommand{\holds}{\textcolor{vgreen}{$\checkmark$\,\textbf{holds}}}
\providecommand{\fails}{\textcolor{vgrey}{$\times$\,fails}}
\providecommand{\confirmed}{\textcolor{vgreen}{$\checkmark$\,\textbf{confirmed}}}

\newcommand{\pintab}[1]{\setcounter{table}{\numexpr#1-1\relax}}
\newcommand{\pinfig}[1]{\setcounter{figure}{\numexpr#1-1\relax}}

\usepackage[breaklinks,colorlinks,allcolors=cvprblue]{hyperref}
\hypersetup{pdftitle={Does the Video Come from the Brain? Evaluating and Preserving Brain Information in Brain-to-Video Reconstruction}}
\newcommand{\suppnum}[1]{\ref{#1}}
\newcommand{\supp}[1]{Supp.~Sec.~\suppnum{#1}}
\newcommand{\supptab}[1]{Supp.~Tab.~\suppnum{#1}}
\newcommand{\suppfig}[1]{Supp.~Fig.~\suppnum{#1}}

\title{Does the Video Come from the Brain?\\
Evaluating and Preserving Brain Information in Brain-to-Video Reconstruction}
\hypersetup{pdfauthor={Erfan Baghaei Potraghloo, Parsa Razmara, Saeid Shokoufa, Arya Fayyazi, Seyedarmin Azizi, Souvik Kundu, Massoud Pedram}}
\author{%
Erfan Baghaei Potraghloo\textsuperscript{1}\quad
Parsa Razmara\textsuperscript{1}\quad
Saeid Shokoufa\textsuperscript{1}\quad
Arya Fayyazi\textsuperscript{1}\\
Seyedarmin Azizi\textsuperscript{1}\quad
Souvik Kundu\textsuperscript{2}\quad
Massoud Pedram\textsuperscript{1}\\[3pt]
{\normalsize \textsuperscript{1}University of Southern California, Los Angeles, CA, USA\qquad
\textsuperscript{2}Intel Labs, USA}\\
{\normalsize Correspondence to Erfan Baghaei Potraghloo \textless\href{mailto:baghaeip@usc.edu}{\texttt{baghaeip@usc.edu}}\textgreater}%
}
\begin{document}
\twocolumn[{%
\renewcommand\twocolumn[1][]{#1}%
\maketitle
\begin{center}
\centering
\captionsetup{type=figure}
\includegraphics[width=\textwidth]{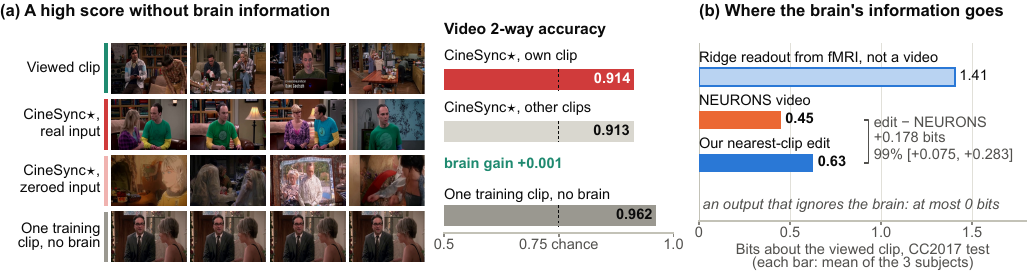}
\captionof{figure}{\textbf{Does the video come from the brain?} (a) Frame 17 of the first four subject-2 CineBrain test clips, by index: the viewed clip, the released \CSstar{} output for the real and zeroed brain input, and one fixed training clip, which uses no brain data. Bars: video 2-way accuracy over all subject-2 test clips of \CSstar{} against its own clips and against other clips, and of the fixed clip; dashed: chance as implemented. (b) DINOv2 identification bits on the even CC2017 test clips (600 per subject), mean of three subjects, for the ridge readout from fMRI (1.24 to 1.54 per subject on these clips), NEURONS' videos and our nearest-clip edit; the 99\% interval is over blocks of 30 clips shared by the subjects. Our decoder was tuned with DINOv2 bits, and an output that ignores the brain has at most 0 bits. The ratios of 26\% to 29\% in \cref{sec:m-audit-bits} are per subject on all 1{,}200 test clips, where NEURONS carries 0.36 to 0.45 bits.}
\label{fig:m-teaser}
\end{center}%
\vspace{2pt}
}]

\begin{abstract}
Brain-to-video decoders are judged by one shared evaluation protocol, whose raw scores do not show how much of a reconstruction comes from the brain.
We add controls, computed from released outputs and data, that change what the published results show. They are the chance level of the metric as implemented (0.75 for two-way accuracy instead of 0.5, first noted in a CineBrain issue), brain-free outputs, a brain gain tested against time shifts and against a position-matched floor, both calibrated on footage without brain signal, and identification bits, a lower bound on what an output reveals about the viewed clip.
One training clip, chosen as the best constant output on the training data and returned for every test clip, matches or beats every published video two-way value that we read.
A constant class distribution, with no clip chosen, scores above every published CC2017 two-way value and CineBrain $N$-way value (both comparisons exact only for NEURONS).
Three CC2017 decoders have brain gains, yet NEURONS and SemVideo carry 26\% to 29\% as many DINOv2 identification bits as a linear readout of the same subjects' fMRI.
On CineBrain, four of the six released CineSync$^\star$ checkpoints, run in two independent pipelines, show no measurable brain gain under the documented pairing.
The released fMRI shows shared stimulus-locked signal only after standardisation within runs, which the release does not apply.
In a controlled test with a frozen image generator, an adapter trained from scratch on brain readouts carries fewer bits than one trained only on stimuli, most clearly when rendering from noise, while a fine-tune on readouts is not consistently lower.
As a proof of concept, and not as a better decoder, a decoder whose generator is never trained on brain data scores 0.178 more bits than NEURONS in DINOv2 features, the space used to tune it, also on interleaved confirmation clips.
On a third dataset, Friends, linear retrieval with decoder and rule fixed in advance exceeds the position-matched floor for each of four subjects.
\end{abstract}
\section{Introduction}
\label{sec:m-intro}

Brain-to-video reconstruction conditions a generative video model on features decoded from fMRI or EEG recorded while a subject watches a video~\cite{chen2023mindvideo,gong2024neuroclips,lu2024mindanimator,wang2025neurons,yang2026semvideo,liu2024eeg2video,li2024glfa,gao2026cinebrain}.
The generator produces a plausible clip for any input, so an evaluation must separate three sources of a high score: the brain signal, the generator's prior, and the statistics of the stimulus set.
The field uses one protocol, the $N$-way classification accuracy and SSIM code released with MinD-Video~\cite{chen2023mindvideo}, whose raw scores do not show what an output that ignores the brain would score.

\begin{figure*}[t]
\centering
\includegraphics[width=\textwidth]{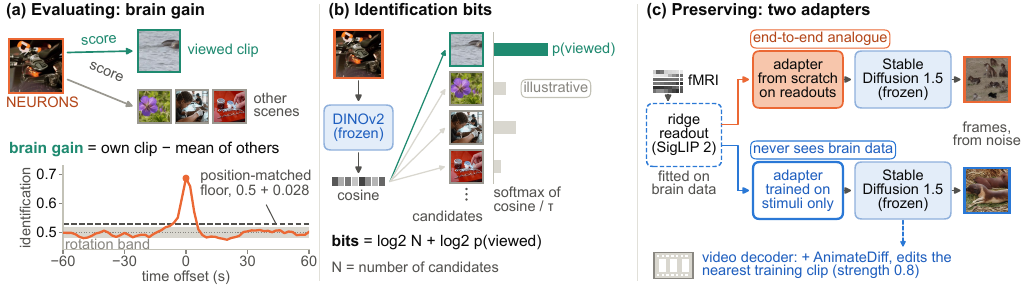}
\caption{\textbf{Overview.} (a) Brain gain: an output's score against its own clip minus its score against other scenes' clips. Scored against the time-shifted ground truth, NEURONS' outputs (subject 1, CC2017, DINOv2 pairwise identification) peak at offset 0 (identification gain $+0.187$), above the band of circular rotations (shaded) and the position-matched floor at $0.5 + 0.028$ (dashed). (b) Identification bits: $\log_2 N$ plus $\log_2$ of the softmax probability of the viewed clip among $N$ candidates (bar lengths illustrative). (c) The same ridge readout conditions a frozen Stable Diffusion 1.5 through an adapter trained from scratch on readouts, or through the separated renderer's adapter, trained only on stimuli. Frames (from noise, subject 2, test clip 0) are illustrative; neither shows the viewed clip. }
\label{fig:m-framework}
\end{figure*}

We add reference points from released outputs and data (\cref{fig:m-teaser,fig:m-framework}; \cref{sec:m-measure}): the chance level as implemented, brain-free outputs and two measures.
The \emph{brain gain} is an output's score against its own clip minus that against other clips, tested against time shifts and a position-matched floor calibrated on footage without signal.
\emph{Identification bits} are a lower bound on what an output carries about the viewed clip, with a ridge \emph{readout} of the same subjects' fMRI as reference.

\textbf{Results of the audit.}
A constant class distribution with no choice of clip scores above every published two-way value on CC2017 and every published $N$-way value on CineBrain that we read (exact only for NEURONS; \cref{sec:m-audit-cb,sec:m-audit-cc}).
On CC2017 three decoders have brain gains on every $N$-way metric, yet NEURONS and SemVideo carry 26\% to 29\% as many DINOv2 identification bits as the readout (a ratio of bounds).
On CineBrain, four of six released \CSstar{} checkpoints, in two pipelines, show no measurable brain gain under the documented pairing, a finding about the release as distributed.
A linear decoder exceeds the position-matched floor for subjects 3 and 5 but not for subject 2, so the test is informative for those two (\cref{sec:m-audit}).

\textbf{Training on brain readouts.}
In a controlled test with a frozen Stable Diffusion 1.5 and fixed readouts, an adapter trained from scratch on readouts carries fewer DINOv2 bits than one trained only on stimuli, most clearly when rendering from noise, across three training runs and with a tuned recipe.
An adapter fine-tuned on readouts is not consistently lower, so its pre-specified claim fails.

\textbf{A proof-of-concept decoder.}
Our decoder edits the training clip nearest to the readout, using a generator trained without brain data.
Under a claim fixed before its test videos existed (tier B, \cref{sec:m-measure}), its videos carry 0.178 more DINOv2 bits than NEURONS on CC2017 (\cref{fig:m-teaser}), also on interleaved confirmation clips.
The decoder was tuned with DINOv2 bits, and the retrieved clip alone is not distinguishable from NEURONS.
We use the decoder to show that such a generator can carry more bits, and do not present it as a better decoder.

Our contributions are:
(1) controls from released outputs and data~\cite{cinebrain_issue3_m8,shirakawa2025spurious,mayo2024brainbits}, calibrated on footage without signal (\cref{sec:m-measure});
(2) an audit of released decoders on two datasets, and linear retrieval on a third, Friends, with decoder and rule fixed in advance (\cref{sec:m-audit,sec:m-preserve});
(3) a Gaussian account of how training on readouts can lose information and a controlled test with pre-specified claims, including those that fail (\cref{sec:m-preserve});
(4) a proof-of-concept decoder whose generator is trained without brain data, presented as a diagnostic and not as a better decoder, which scores more DINOv2 bits than NEURONS, the measure used to tune it, also on interleaved confirmation clips (\cref{sec:m-preserve}).
\section{Related Work}
\label{sec:m-related}

\textbf{Brain-to-video decoding.}
MinD-Video~\cite{chen2023mindvideo}, NeuroClips~\cite{gong2024neuroclips}, GLFA~\cite{li2024glfa}, Mind-Animator~\cite{lu2024mindanimator}, NEURONS~\cite{wang2025neurons} and SemVideo~\cite{yang2026semvideo} reconstruct video from fMRI, most on CC2017~\cite{wen2018neural}, and EEG2Video~\cite{liu2024eeg2video} from EEG.
CineBrain~\cite{gao2026cinebrain} conditions CogVideoX-5B~\cite{yang2025cogvideox} on fMRI and EEG without brain-free or shuffled controls.

\textbf{Controls for decoding.}
For images, BrainBits~\cite{mayo2024brainbits} finds that little brain information is needed to reach the fidelity of reconstruction methods, and Shirakawa \etal~\cite{shirakawa2025spurious} feed shuffled brain data through a decoder and run the generators on true features as a ceiling; several of our controls are video versions of theirs.
Kamitani and Shirakawa~\cite{kamitani2026phantom} ask for negative controls and criteria fixed before the outputs are seen, and propose reporting evidence in bits, which they compute for no released decoder.
Circular shifts are a standard null for autocorrelated series~\cite{harris2020shift}.
We add only the shift test's calibration on footage without signal and a position-matched floor.
Earlier video controls test a decoder's own outputs: mismatched EEG~\cite{singh2025beyond}, frame shuffling~\cite{lu2024mindanimator,yang2026semvideo} and a mismatched pairing for an encoder~\cite{wang2026neuronspp}.
To our knowledge, none applies such controls to other groups' released reconstructions on full test sets.

\textbf{Information bounds and separated generators.}
Our measure is an InfoNCE bound~\cite{oord2018cpc,poole2019variational}, used by Mulrooney and Brockmeier~\cite{mulrooney2024contrastive} between image features and fMRI.
We apply it to released video outputs and use a readout of the same fMRI as reference~\cite{borst1999information}.
For Gaussian signals the estimator with perfect perceptual quality~\cite{blau2018perception} is the optimal-transport map of the posterior mean, while a posterior sample has twice the minimum mean squared error~\cite{freirich2021theory}.
Our propositions state this contrast in mutual information and build on~\cite{theis2022lossy,zou2026selfcoupling}.
Rendering a readout with a generator trained without brain data is an established design~\cite{takagi2023high,ozcelik2023natural}.
MindEye2~\cite{scotti2024mindeye2} and NEURONS~\cite{wang2025neurons} sample a diffusion prior trained on brain embeddings, and MinD-Video co-trains its generator, and our test concerns this choice.
\section{Measuring Brain Information}
\label{sec:m-measure}

Our controls need only released outputs and data (\cref{fig:m-framework}).\footnote{The supplement gives the full analyses and data for every claim (Secs.~1 to 8) and appendices A to AJ.}

\paragraph{Chance level as implemented.}
The shared $N$-way function scores clips with a video classifier and frames with an image classifier~\cite{tong2022videomae,dosovitskiy2021vit}. A trial is correct if, for the output, any of the ground truth's three top classes has a higher probability than all of $N-1$ random other classes.
If the output's probabilities for these $N+2$ classes are exchangeable, so that its ranking does not depend on which classes the ground truth ranks highest, the trial is correct with probability
\begin{equation}
\Pr[\text{correct}] \;=\; \frac{3}{N+2},
\label{eq:m-chance}
\end{equation}
which is 0.75 at 2-way and $3/52 \approx 0.058$ at 50-way, values first noted in a CineBrain issue~\cite{cinebrain_issue3_m8}.
A constant output that follows the class frequencies of the stimuli is not exchangeable and scores higher (0.978 on CineBrain video 2-way, \cref{tab:m-cinesync}), so $3/(N+2)$ is only a lower reference.

\paragraph{Brain-free outputs.}
As in the image controls of Shirakawa \etal~\cite{shirakawa2025spurious} and BrainBits~\cite{mayo2024brainbits}, we score outputs that ignore the brain. A \emph{fixed training clip} is chosen on training data for the highest expected video 2-way score and output for every test clip. The \emph{mean training distribution} gives the training clips' mean classifier probabilities for every test clip, a constant class distribution that needs no choice of clip and is not a video (\supp{sec:baselines}).
A \emph{readout} is a kernel ridge regression from fMRI to clip features (to DINOv2 or CLIP embeddings for bits, to SigLIP~2 embeddings for the renderers of \cref{sec:m-preserve}), fitted on the training clips. \emph{Ridge retrieval} outputs the training clip nearest to it.

\paragraph{Brain gain.}
Let $y_i$ be the ground truth of test clip $i$, $o_i$ the output decoded from its recording and $s(o, y)$ a paired metric. The \emph{brain gain} is $\gain = \frac{1}{n}\sum_i d_i$ with
\begin{equation}
d_i \;=\; s(o_i, y_i) \;-\; \frac{1}{|P_i|} \sum_{j \in P_i} s(o_i, y_j),
\label{eq:m-gain}
\end{equation}
where the partners $P_i$ are the test clips of other scenes on CC2017, separated at cuts that we detect, and all other test clips on CineBrain. A decoder that ignores the brain has $\gain = 0$ in expectation, whatever its raw score.
Let $M(r)$ be the mean score of the outputs, in viewing order, against the ground truth rotated by $r$ clips. When every other test clip is a partner, $\gain$ is $M(0)$ minus the mean of $M(r)$ over $r \neq 0$ (within 0.0006 on CC2017, whose partners exclude the same scene). Brain gain therefore equals the alignment gain of a time-shift test (\suppfig{fig:shiftcurves}).
We test it by an interval from a bootstrap over blocks of neighbouring clips (30 on CC2017 and 10 on CineBrain) and by the rotation $p$-value $(1 + \#\{r \neq 0 : M(r) \geq M(0)\})/n$, which keeps the order of the outputs~\cite{harris2020shift}.
In feature spaces the score is \emph{pairwise identification}~\cite{kay2008identifying}, the share of partner clips that match an output less well than its own clip (chance 0.5). A \emph{second pipeline} was written independently by one of the authors with its own code and scorer and run on the same released checkpoints and data. It reports the pairwise identification $I$ as an \emph{identification gain} $\tfrac{n}{n-1}(I - 0.5)$, which we also use (\cref{fig:m-framework}).

\paragraph{Calibration on no-signal footage.}
No-signal pairs score a stretch of training clips against one from other episodes or movies, started at a random point or at the same point of the episode (\emph{position-matched}). With a random start, block intervals lie above zero in 0.4\% to 3.8\% of pairs (nominal 2.5\%), and single-clip intervals in 4.2\% to 15.6\%, so only block intervals stay near the nominal rate.
On CineBrain, where episodes share structure at the same point, a position-matched start raises the block rate to 0.8\% to 6.7\%. A positive claim there must exceed a \emph{position-matched floor}, a threshold from such no-signal gains (the upper bootstrap limit of their 95th percentile; \supptab{tab:calibration}). The second pipeline's rule with this floor gave 1.25\% false alarms on held-out pairs (\supp{sec:supp-second}).

\paragraph{Identification bits.}
With $s_{ij}$ the cosine similarity of the embeddings of $o_i$ and $y_j$ in a frozen image model, standardised per feature over the training clips (the \emph{fixed critic}), $C_i$ the set of clip $i$ and every test clip of another scene, and $\tau$ a temperature chosen on the other half of the test movies,
\begin{equation}
b_i \;=\; \log_2 |C_i| \;+\; \log_2 \frac{\exp(s_{ii}/\tau)}{\sum_{j \in C_i} \exp(s_{ij}/\tau)} .
\label{eq:m-bits}
\end{equation}
With all test clips as one fixed candidate set, the mean of $b_i$ is the InfoNCE lower bound~\cite{oord2018cpc} on the mutual information between output and viewed clip. The sets $C_i$ change it by at most 0.037 bits (\supptab{tab:bitssens}), so we read it as identification bits in a feature space.
A video is embedded as the mean of the embeddings of its scored frames, so the bits do not measure temporal fidelity.
A \emph{learned critic} replaces the cosine by a linear map fitted on other test movies (\supp{sec:supp-bits}).
With a cross-fitted temperature the estimate can fall below zero for an output without information (the fixed training clip, $-0.002$), so we compare outputs with their null under circular shifts of the pairing instead of zero.
The primary space is DINOv2~\cite{oquab2024dinov2}. No audited decoder or metric used as evidence takes it as input or target (only our readout targets it), but our decoder's settings in \cref{sec:m-preserve} were chosen by its bits on validation clips. CLIP~\cite{radford2021clip}, which NEURONS and ridge retrieval use in part, is secondary.

\paragraph{Reference and validation.}
An output carries no more information about the viewed clip than the recording~\cite{borst1999information,kamitani2026phantom}, so our reference is the bits of a readout, a lower bound on what the fMRI carries in that space.
On twelve synthetic decoders with known information the estimate stays below the truth and orders them with Spearman correlation 0.993 in DINOv2 and CLIP space, within one family. Across three families (40 decoders), the correlation is 0.885 and 0.920 (\supp{sec:supp-bits}).
A ratio of two outputs' bounds is therefore a ratio of identification bounds whose tightness may differ.

\paragraph{Pre-specified claims.}
Claims fixed before their test use 99\% intervals and descriptive results 95\%, unless a rule set another level. Where a Holm family is named, its decisions use Holm-adjusted $p$-values; intervals in brackets are unadjusted. \supptab{tab:ledger} gives each rule, recorded by us and not publicly registered, with its date and tier: A, written before any test data of that kind existed; B, after related test results; C, descriptive.
\section{Audit of Released Decoders}
\label{sec:m-audit}

\subsection{CineBrain}
\label{sec:m-audit-cb}

CineBrain~\cite{gao2026cinebrain} holds fMRI and EEG of six subjects watching one television series in 4-second clips, 4{,}860 for training and 540 for testing per subject. Its released model, \CSstar{} (the CineBrain variant whose fMRI input includes auditory regions), conditions a LoRA-tuned CogVideoX-5B~\cite{yang2025cogvideox} on fused fMRI and EEG, one checkpoint per subject~\cite{cinesync_weights_m8}.
The release has no list pairing clips with fMRI samples, so we reconstruct the pairing from its dataset card (clip $j$ with samples $5j$ to $5j+4$, the \emph{documented pairing}). We run the released checkpoints of subjects 2 and 3, one per test split, on all 539 and 540 usable test clips (\supp{sec:supp-cbsetup}).

\begin{table}[t]
\centering
\caption{\textbf{Released \CSstar{} checkpoints against brain-free outputs, CineBrain.} Pub.: published mean of six subjects~\cite{gao2026cinebrain}. S2, S3: ours for subjects 2 and 3 under the documented pairing (539 and 540 clips). Fixed: fixed training clip. Mean: mean training distribution (not a video). Both average the two splits. $\gain$: real minus shuffled pairing over 1{,}078 outputs, with 95\% intervals over blocks of ten clips; pooling was planned; one all-black subject-2 output is left out. Bottom: second pipeline only, subject 5 on all 540 test clips and subjects 3 and 4 on 135 each. For subject 5 the rotation $p$ Holm-adjusted over three feature spaces is 1.000.}
\label{tab:m-cinesync}
\footnotesize
\setlength{\tabcolsep}{3pt}
\fitwidth{%
\begin{tabular}{@{}lcccccc@{}}
\toprule
 & Pub. & S2 & S3 & Fixed & Mean & Pooled $\gain$ \\
\midrule
Video 2-way & 0.926 & 0.914 & 0.933 & 0.969 & 0.978 & \stk{$+0.001$ \ci{-0.005}{+0.008}} \\
Video 50-way & 0.336 & 0.260 & 0.343 & 0.535 & 0.586 & \stk{$-0.007$ \ci{-0.030}{+0.016}} \\
Frame 2-way & 0.954 & 0.917 & 0.940 & 0.935 & 0.976 & \stk{$+0.002$ \ci{-0.007}{+0.010}} \\
Frame 50-way & 0.423 & 0.325 & 0.336 & 0.353 & 0.641 & \stk{$+0.002$ \ci{-0.020}{+0.026}} \\
SSIM & 0.297 & 0.242 & 0.273 & 0.253 & -- & \stk{$0.000$ \ci{-0.006}{+0.006}} \\
PSNR & 12.18 & 12.10 & 11.05 & 12.12 & -- & \stk{$-0.03$ \ci{-0.13}{+0.06}} \\
\midrule
\multicolumn{7}{@{}l}{\emph{Second pipeline: identification gain, CLIP ViT-L/14 (one-sided rotation $p$)}} \\
\multicolumn{6}{@{}l}{Subject 5, 540 clips; rotation $p$ 0.996} & $-0.016$ \\
\multicolumn{6}{@{}l}{Subject 3, 135 clips; rotation $p$ 0.704} & $-0.012$ \\
\multicolumn{6}{@{}l}{Subject 4, 135 clips; rotation $p$ 0.215} & $+0.014$ \\
\end{tabular}%
}
\end{table}

\paragraph{Constant outputs and published scores.}
A fixed training clip scores 0.969 on video 2-way (mean of the two test splits) against 0.926 published, and is higher on video 50-way. The mean training distribution is above all ten published CineBrain rows that we read on all four $N$-way metrics (\cref{tab:m-cinesync}; \supptab{tab:literaturecb}).

\paragraph{Under the documented pairing, the released checkpoints show no measurable brain gain.}
Under rules fixed after the first 100 clips per subject and before the rest were scored, the real and shuffled pairings score the same on all six paired metrics. Pooled over the 1{,}078 outputs, the video 2-way gain is $+0.001$ $[-0.005, +0.008]$, and all eighteen intervals, per subject and pooled, include zero (\cref{tab:m-cinesync}; per subject: \supptab{tab:stage2full}).
Every gain of the two checkpoints is below a quarter of its position-matched floor in absolute value (\cref{sec:m-measure}), and identification is at chance in four feature spaces (\supptab{tab:floorapply}; \supptab{tab:csident}).
Our run does not reproduce the published frame scores: for subject 2, frame 50-way is 0.325 against the published 0.426 (\cref{tab:m-cinesync} shows the six-subject mean; \supptab{tab:repro}). Our results thus describe the released checkpoints, code and data as we could run them.
We checked for stimulus-locked activity shared across viewers~\cite{hasson2004intersubject} using Season~7, which subjects 2 and 3 both watched.
After standardisation within each run, subject 2's fMRI identifies the matching clip in subject 3's fMRI at 0.845 against a null of 0.626. With the released values supplied to \CSstar{}, identification falls to 0.570 against a null of 0.607 (\supptab{tab:cbxsub}).
The time-shift curves of the outputs also have no peak (\suppfig{fig:shiftcurves}).
With fMRI taken 7 samples (5.6~s) earlier (the lag at which linear decoding of subject 2's fMRI is best), subject 2's checkpoint shows no measurable gain either on the 50 training clips where we ran it (\supp{sec:supp-shift}).
The protocol scores subject 2's outputs almost equally against their own clips and others (\cref{fig:m-teaser}a), so the raw score does not show whether the outputs use the brain input.

\paragraph{Results of a second pipeline.}
The second pipeline of \cref{sec:m-measure}, with its own scorer and sampler patches (file paths, memory, VAE decoding; no model weight or sampler setting changed), finds no measurable alignment for the checkpoints of subjects 5, 3 and 4 (\cref{tab:m-cinesync}). On the same clips of subject 5, a one-subject ridge decoder gains $+0.062$ $[+0.033, +0.087]$ against the pipeline's position-matched floor of 0.059 and exceeds it (Holm $p$ 0.011; \supptab{tab:cs2nd}).
Fed the fMRI and EEG of 351 training clips, the subject-5 checkpoint gives videos with a CLIP identification gain of $+0.119$, against $-0.009$ for its test-input videos at the same positions, a difference of $+0.128$ $[+0.065, +0.162]$. The model was trained on these clips and an output that used only their episode could gain this much. These videos therefore show that the test detects alignment through this generator, but not that the model decodes (\supp{sec:supp-mechanism}).
Four of the six released checkpoints (subjects 2 to 5) thus show no measurable brain gain under the documented pairing. Subject 3's raw scores agree within 0.008 between the pipelines.
For subject 2, our ridge retrieval (which, like the second pipeline's, reads fMRI standardised within each run) stays below the position-matched floor on all six measures, so there the test cannot separate the model from the data as released. For subject 3 the retrieval exceeds the floor on five of six measures, and for subject 5 the second pipeline's ridge meets its rule, so for these two a gain of a linear decoder's size would have been detected (\supptab{tab:floorapply}).

\paragraph{The release and the published recipe.}
The configurations stored with the checkpoints depart from the paper's two-stage recipe: they load no pretrained encoder, list only the diffusion loss, freeze the fusion layer that the paper optimises, and differ in the LoRA and the number of steps (\supptab{tab:recipe}).
The released fMRI is z-scored per vertex over each subject's whole recording, which matches neither reading of the paper's ``z-scoring across vertices within each run''.
As the pairing is reconstructed and the frame scores not reproduced, the lack of measurable gain is a finding about the release as distributed; our runs cannot tell which of these, if any, explains it (\supptab{tab:hypotheses}).
The archives labelled subjects 1 and 5 hold the same fMRI files~\cite{cinebrain_issue1_m8}, and inter-subject correlation shows that they are subject 5's (\supp{sec:supp-cbsetup}).

\begin{figure}[t]
\centering
\includegraphics[width=\linewidth]{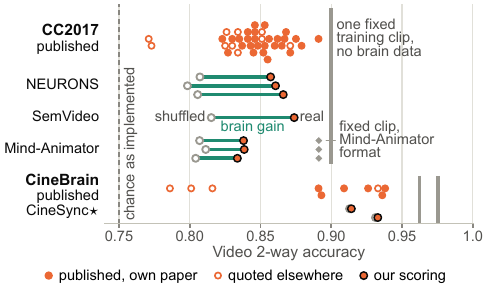}
\caption{\textbf{Published video 2-way accuracy against one constant output.} Orange dots without an edge: every published value that we read (filled: published, own paper; hollow: quoted elsewhere, also re-trained or rebuilt), 37 values of 17 methods on CC2017 and 10 rows on CineBrain. Grey lines: one fixed training clip, no brain data, under our scoring (CC2017 in the NEURONS format; 0.962 and 0.975 on the two CineBrain test splits; diamonds: Mind-Animator's format, equal to the highest published value~\cite{zeng2025mindshot}). Audited decoders, our scoring, one line per subject: grey ring, against other clips; black-edged dot, against the viewed clip; green, the brain gain. Sources: \supp{sec:supp-literature}.}
\label{fig:m-published}
\end{figure}

\subsection{CC2017}
\label{sec:m-audit-cc}

CC2017~\cite{wen2018neural} holds fMRI of three subjects watching natural videos in 2-second clips, with 1{,}200 test clips. NEURONS~\cite{wang2025neurons} and Mind-Animator~\cite{lu2024mindanimator} release all test reconstructions for three subjects and SemVideo~\cite{yang2026semvideo} for subject 2.
We score each in its release format with our reimplementation of the NEURONS script, which reproduces its subject-1 log within 0.002 on every metric (\supp{sec:supp-cc}).

\paragraph{Brain gains of the CC2017 decoders.}
For all seven decoder-subject pairs the brain gain is positive on every $N$-way metric, with 95\% block intervals excluding zero (\supp{sec:supp-power}). On SSIM and PSNR, only single-clip intervals exclude zero, which are too narrow on no-signal pairs to rely on (\supptab{tab:allci}).

\paragraph{Brain-free scores on CC2017.}
A fixed training clip, chosen on training clips by the same rule in each format, scores 0.900 in the NEURONS format and 0.891 in the Mind-Animator format, above all seven decoder-subject pairs. It is also the best of the 4{,}320 training clips as a constant output, an extreme case among brain-free outputs. The same rule on half of the training movies still picks a clip above every published value in 64\% of 500 draws (median 0.893) (\cref{fig:m-published}; \supp{sec:supp-constant}).
The mean training distribution, with no selection, scores 0.925 on video 2-way, above all published video 2-way values, and 0.853 on frame 2-way, above all 17 published frame 2-way values of 9 methods (at most 0.838). Each paper uses its own script and frame format, so the comparison is exact only for NEURONS (\supptab{tab:literature}).
On both 50-way metrics, NEURONS and SemVideo score above every brain-free output and the mean training distribution. On frame 2-way they score above the fixed training clip but below the mean training distribution.

\subsection{Bits of released decoders}
\label{sec:m-audit-bits}

In DINOv2 space, on all 1{,}200 test clips per subject, the videos of NEURONS carry 0.36 to 0.45 identification bits (\cref{sec:m-measure}), against 1.24 to 1.55 for a readout of the same subject's fMRI in the NeuroClips release~\cite{gong2024neuroclips}, which NEURONS' code also reads. The files that produced NEURONS' released videos are not documented (\supptab{tab:bits}).
The videos of NEURONS and SemVideo thus carry 26\% to 29\% as many DINOv2 bits as the readout, and those of Mind-Animator, which reads its own selection of voxels, 7\% to 8\%, all per subject on all test clips (ratios of two bounds whose tightness may differ; they are not shares of the information).

Pooled over subjects, the \CSstar{} outputs have a DINOv2 bound of $-0.045$ $[-0.076, -0.015]$. This is within its null under 480 circular shifts of the pairing (mean $-0.035$, SD 0.010, lower-tail $p$ 0.14). No critic detects which clip within an episode was seen. A critic that may use the run detects the episode, and that detection comes from subject 3 alone (\supptab{tab:bitscb}).
\begin{figure}[t]
\centering
\IfFileExists{fig/m_strip6.pdf}{\includegraphics[width=\linewidth]{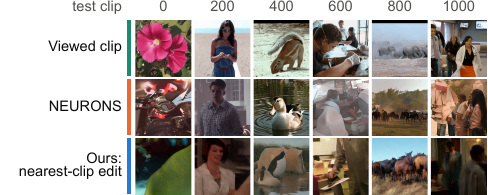}}{\fbox{\parbox[c][1.3in][c]{0.95\linewidth}{\centering Fig.~4 (6-clip strip) from the Visual Agent}}}
\caption{\textbf{Test frames, CC2017 subject 1, every 200th test clip}, chosen by index, not by appearance: the viewed clip, NEURONS and our nearest-clip edit (third of six scored frames). Several columns show the right kind of scene; few show the specific content. Bits are the mean over clips of how much closer an output is to its clip than to others.}
\label{fig:m-strip}
\end{figure}
\section{Preserving Brain Information}
\label{sec:m-preserve}

We study why a generator can lose a readout's information (\cref{sec:m-audit}) and test one design, with claims of tier B (\cref{sec:m-measure}).

\paragraph{Why training on readouts can lose information.}
Let the clip's features $x$ and a readout $d$, such as a ridge regression from fMRI, be jointly Gaussian with canonical correlations $\rho_i$.
A conditional generator trained to its optimum by maximum likelihood on readout--stimulus pairs and sampled without guidance outputs a sample $y_s$ from $p(x \mid d)$. It has the distribution of $x$ and canonical correlations $\rho_i^2$ with $x$ (Proposition 1):
\begin{equation}
\begin{aligned}
I(x; d) &= -\tfrac12 \textstyle\sum_i \log(1 - \rho_i^2),\\
I(x; y_s) &= -\tfrac12 \textstyle\sum_i \log(1 - \rho_i^4)\\
&\le \bigl(\max_i \rho_i^2\bigr)\, I(x; d),
\end{aligned}
\label{eq:m-prop1}
\end{equation}
so a sample keeps at most $\max_i \rho_i^2$ of $I(x; d)$, and about $\rho^2$ when the readout is weak.
Classifier-free guidance~\cite{ho2022classifier} keeps more, at a cost in realism (Proposition 1$'$; \supptab{tab:theorynumg}). The propositions motivate the separated design but do not predict the measured losses.
Proposition 3 gives one cause that this model leaves out, untested here: a condition this weak removes only about $\rho^2/3$ of the noise-prediction error per canonical coordinate, averaged over noise levels, a weak learning signal for a denoiser such as Stable Diffusion~1.5~\cite{rombach2022ldm}.
The posterior-mean estimate of $x$ from $d$ itself keeps all of $I(x; d)$, even when mapped onto the distribution of the stimulus (Proposition 2;~\cite{blau2018perception,freirich2021theory,theis2022lossy}).
This motivates the \emph{separation hypothesis}: estimate the stimulus features from the brain data, then render them with a generator trained without brain data (Supp.~Secs.~\suppnum{sec:theory}, \suppnum{sec:supp-proofs}).

\paragraph{A controlled test.}
We fix the readouts (to z-scored SigLIP~2~\cite{tschannen2025siglip2} embeddings), a frozen Stable Diffusion~1.5, seeds and guidance. Four arms differ in the adapter that turns an embedding into cross-attention tokens. The \emph{separated} renderer is trained only on noised clean embeddings of training frames. A \emph{clean fine-tune} serves as a control. A \emph{readout fine-tune} uses readouts of training clips predicted without them. The \emph{from-scratch arm} (the closest analogue of end-to-end training) is trained from scratch on those readouts, with the regression fixed. A fifth arm, a \emph{posterior sample}, gives the separated renderer the readout plus a random training clip's out-of-fold residual.
Two differences favour the separated renderer: its training adds noise to clean embeddings, and the readout-trained arms learn from readouts of fMRI averaged over two repeats but receive readouts averaged over ten at test; of all arms, only the posterior arm is calibrated for this shift.
On every second test clip, each arm renders a frame from noise and one by SDEdit~\cite{meng2022sdedit} at strength 0.6 from the training frame nearest to the readout. Each arm's adapter was trained three times; the readout-trained arms were also tuned on validation clips. The odd clips, interleaved with the even ones from the same scenes, were kept for a split-half check; they are not a disjoint test set.

\paragraph{Results of the controlled test.}
Over three training runs, the from-scratch arm minus the separated renderer is $-0.264$ $[-0.397, -0.152]$ DINOv2 bits from noise and below zero from the nearest frame (99\%); the same holds in the first run and with a tuned recipe, so its three claims hold (\cref{tab:m-ctest}; first-run rows: \supptab{tab:septest}; robustness checks: \supptab{tab:depcheck}).
The posterior sample is below the separated renderer in both modes, also on the odd clips.
The readout fine-tune, closest to common practice, is below its clean control. Against the separated renderer its interval is below zero only from noise over three runs and only from the nearest frame once tuned, so its claims fail.

\begin{table}[t]
\centering
\caption{\textbf{Controlled test, CC2017.} DINOv2 bits of single frames pooled over subjects, each arm minus the separated renderer unless a row names another arm (FT: fine-tune; the posterior sample is calibrated). Each arm has its own unconditional tokens. Even test clips except the last group. Intervals: 99\%, blocks of 30 clips shared by the subjects; over runs, a two-level bootstrap. Claims (pre-specified, tier B) need an interval below zero in both modes, three-run claims in every run too; the five odd-clip confirmations (listed in \supptab{tab:ledger}) are Holm-adjusted together. First-run rows and rules: Supp.~Tabs.~\suppnum{tab:septest}, \suppnum{tab:ledger}.}
\label{tab:m-ctest}
\footnotesize
\setlength{\tabcolsep}{2pt}
\fitwidth{%
\begin{tabular}{@{}lccc@{}}
\toprule
Arm $-$ separated & From noise & Nearest frame & Claim \\
\midrule
Separated, bits & 0.508 & 0.559 & \\
\multicolumn{4}{l}{\emph{Mean over three training runs}} \\
Readout FT & \stk{$-0.093$ \ci{-0.180}{-0.009}} & \stk{$-0.029$ \ci{-0.061}{+0.002}} & \fails \\
Readout FT $-$ clean FT & \stk{$-0.123$ \ci{-0.204}{-0.046}} & \stk{$-0.048$ \ci{-0.091}{-0.006}} & \holds \\
From scratch & \stk{$-0.264$ \ci{-0.397}{-0.152}} & \stk{$-0.057$ \ci{-0.105}{-0.011}} & \holds \\
Posterior sample & \stk{$-0.479$ \ci{-0.585}{-0.367}} & \stk{$-0.173$ \ci{-0.239}{-0.113}} & \holds \\
\multicolumn{4}{l}{\emph{Recipe tuned on validation clips}} \\
Readout FT & \stk{$-0.030$ \ci{-0.090}{+0.032}} & \stk{$-0.026$ \ci{-0.053}{-0.001}} & \fails \\
From scratch & \stk{$-0.217$ \ci{-0.312}{-0.129}} & \stk{$-0.067$ \ci{-0.119}{-0.014}} & \holds \\
\multicolumn{4}{l}{\emph{Odd test clips, first run}} \\
From scratch & \stk{$-0.182$ \ci{-0.293}{-0.086}} & \stk{$-0.041$ \ci{-0.094}{+0.012}} & \stk{\textcolor{vgrey}{$\times$\,not}\\\textcolor{vgrey}{confirmed}} \\
Posterior sample & \stk{$-0.435$ \ci{-0.562}{-0.330}} & \stk{$-0.192$ \ci{-0.254}{-0.132}} & \confirmed \\
\bottomrule
\end{tabular}%
}
\end{table}

\paragraph{A proof of concept: a separated video decoder.}
The \emph{nearest-clip edit} renders one subject's readout through the separated adapter with Stable Diffusion~1.5 and AnimateDiff~\cite{guo2024animatediff}, editing the 16 frames of the training clip nearest to the readout at strength 0.8. Its strength and design were chosen with DINOv2 bits on validation clips, and no choice used a held-out space.
Its claims were fixed before its test videos existed, after a single-frame version had passed on the same test clips (tier B).
Its main claim holds: on every second test clip its videos score 0.628 DINOv2 bits against 0.449 for NEURONS~\cite{wang2025neurons}, $+0.178$ $[+0.075, +0.283]$ (99\%; \cref{tab:m-dectest,fig:m-strip}). This higher identification bound in DINOv2, the space used to choose its settings, does not by itself show more information.
The split-half check on the interleaved odd clips, which these decoders had not rendered, confirms the difference.
With the fixed critic, the difference is not detected in CLIP ViT-B/32, CLIP ViT-L/14~\cite{radford2021clip} or ResNet-18~\cite{he2016resnet}. A learned critic detects it in both CLIP spaces. On the odd clips, a rule fixed before their renders predicted confirmation in CLIP ViT-L/14 and not in ResNet-18, and both held.
The difference therefore does not meet recommendation (4) of \cref{sec:m-recs} (\supptab{tab:t1sens}).
The training clip the decoder edits, retrieved as in the clip-library reconstruction of Nishimoto \etal~\cite{nishimoto2011reconstructing} and output unchanged, is not distinguishable from NEURONS, $+0.020$ $[-0.069, +0.107]$; the edit adds $+0.158$ $[+0.065, +0.250]$ to it (99\% intervals, descriptive).
A second claim, that its videos have higher bits than retrieve-then-generate (a frozen generator started from the retrieved clip), holds at 95\% (\supptab{tab:sepvideotest}; all pre-specified claims and their outcomes: \supptab{tab:ledger}).

\begin{table}[t]
\centering
\caption{\textbf{The separated video decoder, CC2017.} Nearest-clip edit minus NEURONS in bits (before rounding), 99\% intervals over blocks of 30 clips shared by the subjects. Odd clips: the interleaved split-half check. Mean DINOv2 bits of three subjects on the even clips: edit 0.628, unedited nearest training clip 0.470, Mind-Animator 0.095. SemVideo, 0.44874, is for subject 2 only and not comparable. Claim: the main claim, fixed before the test videos existed, and its odd-clip repeat (Holm within five), or a learned-critic check fixed for the odd clips (Holm within two); all tier B (\supptab{tab:ledger}); other cells descriptive.}
\label{tab:m-dectest}
\footnotesize
\setlength{\tabcolsep}{2.5pt}
\fitwidth{%
\begin{tabular}{@{}lccc@{}}
\toprule
Edit $-$ NEURONS & Even clips & Odd clips & Claim \\
\midrule
DINOv2, fixed critic & \stk{$+0.178$ \ci{+0.075}{+0.283}} & \stk{$+0.261$ \ci{+0.142}{+0.377}} & \stk{\holds\\\confirmed} \\
CLIP B/32, fixed & \stk{$+0.065$ \ci{-0.050}{+0.178}} & \stk{$+0.064$ \ci{-0.057}{+0.182}} & \\
CLIP B/32, learned & \stk{$+0.155$ \ci{+0.047}{+0.261}} & \stk{$+0.127$ \ci{+0.005}{+0.242}} & \\
CLIP L/14, fixed & \stk{$+0.052$ \ci{-0.065}{+0.167}} & \stk{$+0.084$ \ci{-0.035}{+0.195}} & \\
CLIP L/14, learned & \stk{$+0.181$ \ci{+0.076}{+0.299}} & \stk{$+0.202$ \ci{+0.087}{+0.312}} & \confirmed \\
ResNet-18, fixed & \stk{$+0.064$ \ci{-0.081}{+0.206}} & \stk{$+0.088$ \ci{-0.059}{+0.229}} & \\
ResNet-18, learned & \stk{$+0.072$ \ci{-0.071}{+0.213}} & \stk{$+0.096$ \ci{-0.042}{+0.221}} & \stk{\textcolor{vgrey}{$\times$\,not}\\\textcolor{vgrey}{confirmed}} \\
\bottomrule
\end{tabular}%
}
\end{table}

\paragraph{A third dataset, Friends.}
On Friends~\cite{gifford2025algonauts,boyle2023cneuromod} the second pipeline fixed its decoders and decision rule (\cref{sec:m-measure}) before reading brain data of its test season. Linear retrieval meets the rule for each of four subjects alone in all ten test stretches, with identification gains of $+0.141$ to $+0.165$ against a position-matched floor of 0.044, while the same predictions in random order meet it in 0 of 50. SANA-WM~\cite{zhu2026sanawm} videos from the retrieved frame meet it for the one subject tried (Supp.~Tabs.~\suppnum{tab:friends}, \suppnum{tab:sanawm}).
\section{Recommendations and Limitations}
\label{sec:m-recs}

We recommend reporting, next to the raw scores:
(1) the chance level as implemented, $3/(N+2)$ for exchangeable outputs, next to the mean training distribution's score;
(2) the brain gain with block intervals, the rotation $p$-value and, on episodic stimuli, a position-matched floor; (3) brain-free outputs in the decoder's format;
(4) identification bits in at least two spaces that neither decoder nor metric uses, with fixed and learned critics and a linear readout as reference.
We recommend (5) a linear retrieval decoder, (6) outputs released as videos in viewing order and (7) settings chosen without test clips and claims fixed before testing~\cite{kriegeskorte2009circular}.
FVD~\cite{unterthiner2018fvd}, a distribution distance, and the temporal-consistency scores DTC and CTC reported for CineBrain~\cite{gao2026cinebrain} ignore the pairing and do not show decoding.

\textbf{Limitations.}
On CineBrain, the pairing is reconstructed, and the normalisation and training configurations differ from the paper's. Our scores are below the published ones on all six metrics for subject 2 and on the frame metrics, SSIM and PSNR for subject 3 (\cref{sec:m-audit}). Our results do not test CineSync as trained by its authors; we do not claim that the model ignores its brain input.
The controlled test uses one generator, adapter design, dataset and recipe per arm, single frames and bits, without human observers.

\textbf{Human data.}
We analyse only public, de-identified datasets (CineBrain, CC2017 and Friends), released by their authors under the approvals of those studies, together with the outputs that other groups released; we collected no new data from human subjects. Decoding perceived content from brain activity raises mental-privacy concerns; the decoders studied here need several hours of fMRI from a cooperating subject in a scanner, and the controls we propose make overstated decoding claims easier to detect.
\section{Conclusion}
\label{sec:m-concl}

Controls from released outputs and data show how much of a reconstruction comes from the brain; the shared protocol's raw scores do not.
The controls show a modest brain effect on CC2017 and none measurable in four of six released \CSstar{} checkpoints under the documented pairing; linear decoders exceed the floor for subjects 3 and 5 but not 2.
Generators trained on weak readouts can lose information, most clearly from noise.
As a proof of concept, not a better decoder, a decoder whose generator was trained without brain data exceeds NEURONS in DINOv2 bits, the measure used to tune it.

\paragraph{Code availability.}
We will make the code publicly available upon publication of the paper.

\section*{LLM Usage Statement}
Generative AI tools, specifically Claude Code (Anthropic), were used in the preparation of this paper for language editing, drafting and revising prose under the authors' direction, to find related work, and as a coding assistant for plotting and verification scripts that turn raw experiment records into the tables and figures reported here. Ideation, the research question, the method, and the experimental design are the authors' own. No text, claim or number was accepted without checking. Generative AI was not used to generate experimental data, model outputs or results, and was not used for peer review. We have reviewed all AI-assisted work and take responsibility for the final content of this paper, including text, claims and artifacts produced with the aid of generative AI.

{
    \small
    \bibliographystyle{ieeenat_fullname}
    \bibliography{main}
}

\clearpage
\setcounter{section}{0}
\setcounter{subsection}{0}
\setcounter{equation}{0}
\setcounter{figure}{0}
\setcounter{table}{0}
\renewcommand{\theHsection}{suppbody.\arabic{section}}
\renewcommand{\theHfigure}{suppbody.\arabic{figure}}
\renewcommand{\theHtable}{suppbody.\arabic{table}}
\renewcommand{\theHequation}{suppbody.\arabic{equation}}
\renewcommand{\topfraction}{0.9}\renewcommand{\dbltopfraction}{0.9}\renewcommand{\bottomfraction}{0.8}\renewcommand{\textfraction}{0.08}\renewcommand{\floatpagefraction}{0.75}\renewcommand{\dblfloatpagefraction}{0.75}
\setcounter{topnumber}{4}\setcounter{dbltopnumber}{4}\setcounter{totalnumber}{6}
\makeatletter\def\cvprsection{\@startsection{section}{1}{\z@}{-11pt plus -2pt minus -2pt}{6pt}{\large\bf}}\def\cvprsubsection{\@startsection{subsection}{2}{\z@}{-9pt plus -2pt minus -2pt}{4pt}{\elvbf}}\makeatother
\captionsetup{font=footnotesize,skip=5pt}
\renewcommand{\arraystretch}{1.15}
\setlength{\aboverulesep}{0.4ex}\setlength{\belowrulesep}{0.65ex}
\setlength{\textfloatsep}{14pt plus 4pt minus 2pt}\setlength{\dbltextfloatsep}{14pt plus 4pt minus 2pt}\setlength{\floatsep}{12pt plus 4pt minus 2pt}\setlength{\dblfloatsep}{12pt plus 4pt minus 2pt}\setlength{\intextsep}{12pt plus 4pt minus 2pt}
\renewcommand{\dbltopfraction}{0.9}\renewcommand{\topfraction}{0.9}\renewcommand{\bottomfraction}{0.8}\renewcommand{\textfraction}{0.08}\renewcommand{\dblfloatpagefraction}{0.7}\setlength{\textfloatsep}{14pt plus 4pt minus 2pt}\setlength{\dbltextfloatsep}{14pt plus 4pt minus 2pt}\setlength{\floatsep}{12pt plus 4pt minus 2pt}\setlength{\intextsep}{12pt plus 4pt minus 2pt}
\raggedbottom %

\maketitlesupplementary
\small

\section{Overview}\label{sec:intro}

This supplement backs the claims of the main paper. \Cref{tab:claimmap} lists questions about these results, each with a short answer and where the evidence is. Every section, appendix, figure and table that the main paper cites keeps the number that the main paper prints, so table and figure numbers are not consecutive, and each reference to them is a link. Appendices A to AJ hold the methods and checks.

Brain-to-video decoders are judged by one shared protocol, whose raw scores do not show how much of a reconstruction comes from the brain.
We add four controls that need only released outputs and data: the chance level of the metric as implemented, brain-free outputs, a brain gain with a position-matched floor, and identification bits.

These controls show brain gains for three CC2017 decoders and no measurable gain for four of six released CineSync$^\star$ checkpoints, in two independent pipelines. On Friends, a linear retrieval decoder exceeds its floor for each of four subjects. A Gaussian account, a controlled test and a separated video decoder show how training on brain readouts can lose information and how a generator trained without brain data can keep more.

Intervals are 95\% percentile bootstrap intervals over blocks of neighbouring clips, 30 on CC2017 and 10 on CineBrain, unless a caption says otherwise.

Claims fixed before their test use 99\% intervals, and \cref{tab:ledger} lists each with its rule, date and tier. Tier A was written before any test data of that kind existed, tier B after related test results, and tier C is descriptive. The rules are recorded by the authors and not publicly registered.

The datasets are public and de-identified, and we collected no new data from human subjects. CineBrain has 6 subjects and 4-second clips, CC2017 has 3 subjects and 2-second clips, and Friends has 4 subjects and 4.5-second clips (counts in Secs.~4 and~6.1).

\pintab{1}
\begin{table*}[t]
\centering
\begin{tikzpicture}[x=1cm,y=1cm]
\newcommand{\qtile}[6]{%
  \begin{scope}[shift={({0.9877*#1},#2)}]%
    \draw[rounded corners=2pt, draw=vgreen!45, fill=vgreen!6, line width=0.5pt] (0,0) rectangle (8.6,-1.3);
    \fill[vgreen] (0.33,-0.36) circle (0.22);
    \node[white, font=\scriptsize\bfseries] at (0.33,-0.36) {#3};
    \node[anchor=north west, text width=5.4cm, align=left, font=\footnotesize\bfseries, inner sep=0] at (0.70,-0.07) {#4};
    \node[anchor=north east, text width=2.3cm, align=right, font=\scriptsize, text=vslate, inner sep=0] at (8.48,-0.1) {#6};
    \node[anchor=north west, text width=7.8cm, align=left, font=\scriptsize, inner sep=0, text=black!85] at (0.70,-0.42) {#5};
  \end{scope}}
\definecolor{vslate}{HTML}{3F6572}
\newcommand{\verd}[1]{\textcolor{vgreen}{\textbf{#1}}}
\qtile{0}{0}{1}{Is $3/(N+2)$ the chance level?}{\verd{Yes.} The code counts three true classes, so an output without class information is right with probability $3/(N+2)$: 0.75 at 2-way, 0.058 at 50-way.}{\Cref{sec:chance}}
\qtile{0}{-1.38}{2}{Is the fixed clip a lucky pick?}{\verd{No.} The mean training distribution needs no choice of clip, and the same rule on half of the training movies still picks a clip above every published 2-way value in 64\% of 500 draws.}{Sec.~\ref{sec:baselines}, App.~\ref{sec:supp-constant}}
\qtile{0}{-2.76}{3}{Do similar clips raise false alarms?}{\verd{Handled.} Random starts stay near nominal, at most 3.8\%. Position-matched starts reach 6.7\%, so CineBrain claims must pass the floor, and with it the full rule of the second pipeline gave 1.25\%.}{\Cref{tab:calibration,fig:calib}}
\qtile{0}{-4.14}{4}{Does the floor work on other footage?}{\verd{Yes.} On Friends the full rule, with each pair held out of its own floor, gave 3.0\% and 2.8\% false alarms at 135 and 540 clips, against 14\% for the rotation $p$ alone.}{\Cref{fig:calib}}
\qtile{0}{-5.52}{5}{Does the gain measure clip-level content?}{\verd{Yes.} Averaging each prediction over $\pm w$ neighbouring scans lowers the gain, from 0.083 to 0.057 at $w=5$, which is what clip-level content predicts.}{\Cref{fig:calib}d}
\qtile{0}{-6.9}{6}{Could our own scoring be wrong?}{\verd{Checked.} Our code reproduces the NEURONS subject-1 log within 0.002 on every metric (App.~V), and a second pipeline with its own scorer agrees on 27 shared values within 0.011.}{\Cref{sec:supp-cc,sec:supp-second}}
\qtile{0}{-8.28}{7}{Is the null an artefact?}{\verd{Release only.} It covers the released checkpoints and the documented pairing, not CineSync as its authors trained it. Standardised fMRI is stimulus-locked (0.845 vs 0.626); released values are not (0.570 vs 0.607).}{Tabs.~\ref{tab:cbxsub}, \ref{tab:hypotheses}}
\qtile{0}{-9.66}{8}{Could another pairing or lag hide a gain?}{\verd{Checked.} Clip offsets of $-5$ to $+5$ give no gain on the test pools. With fMRI taken 7 samples earlier, subject 2's 50 training clips show no gain. The authors' pairing list is not released.}{\Cref{tab:hypotheses}, \cref{sec:supp-shift}}
\qtile{8.95}{0}{9}{Do the controls find real signal?}{\verd{Yes.} Three CC2017 decoders gain on every $N$-way metric, and ridge retrieval passes the floor on five of six measures for CineBrain subject 3 and on Friends for all four subjects.}{Figs.~\ref{fig:ccgain}, \ref{fig:friends}}
\qtile{8.95}{-1.38}{10}{Do brain-free scores beat published ones?}{\verd{Yes, exactly for NEURONS.} The fixed clip and the mean training distribution beat all 37 published video 2-way values. Only NEURONS is scored with the same script; the other values are as published.}{\Cref{fig:lit}, \cref{tab:literature}}
\qtile{8.95}{-2.76}{11}{Are identification bits valid?}{\verd{Yes, as a lower bound.} On twelve synthetic decoders the estimate stays below the truth (Spearman 0.993), and over 40 decoders it is 0.885 in DINOv2 and 0.920 in CLIP. Ratios of two bounds are not shares of information.}{\Cref{sec:supp-bits}, \cref{fig:bitsvalid}}
\qtile{8.95}{-4.14}{12}{Is the lead only tuning?}{\verd{Not only tuning.} The 0.178 DINOv2-bit lead repeats on odd test clips that no setting was chosen on, $+0.261$ $[+0.142, +0.377]$. Fixed CLIP and ResNet critics do not detect it, so it is a DINOv2 proof of concept.}{\Cref{sec:sepvideo}, \cref{tab:t1sens}}
\qtile{8.95}{-5.52}{13}{Were the claims fixed in advance?}{\verd{Recorded.} The authors recorded each rule before its test data were scored, without public registration. Tab.~72 gives date, tier and outcome, and 21 of the 27 claims about separation hold.}{\Cref{tab:ledger}}
\qtile{8.95}{-6.9}{14}{Can the test detect a real gain?}{\verd{Yes.} With all 1{,}200 CC2017 clips a gain of 0.012 to 0.014 on video 2-way is detected with 80\% power. For the full floor rule on CineBrain, a gain near 0.10 passes in 90\% of stretches at 135 clips and 97\% at 540.}{\Cref{sec:supp-power}}
\qtile{8.95}{-8.28}{15}{Is the controlled test fair?}{\verd{Controlled.} Arms share the generator, readouts, seeds and scoring; App.~K gives how their training differs. From scratch stays below the separated renderer over three runs, tuned, and on odd clips from noise.}{\Cref{tab:septest}, \cref{sec:supp-septest}}
\qtile{8.95}{-9.66}{16}{Do the block lengths change the intervals?}{\verd{No.} The CC2017 gains stay above zero and the CineBrain null holds with other block lengths. Claims 1 and 3 of the nearest-clip edit keep their side of zero under every shared-block scheme.}{\Cref{tab:depcheck}, \cref{fig:detectfig}}
\end{tikzpicture}
\caption{\textbf{Questions about the results, with short answers and where the evidence is.}}
\label{tab:claimmap}
\end{table*}%

\section{Related Work}\label{sec:related}
This section backs the main paper's statements about what earlier work controlled and where our measures come from.
MinD-Video~\cite{chen2023mindvideo}, NeuroClips~\cite{gong2024neuroclips}, Mind-Animator~\cite{lu2024mindanimator}, NEURONS~\cite{wang2025neurons} and SemVideo~\cite{yang2026semvideo} reconstruct video from fMRI, and CineBrain~\cite{gao2026cinebrain} adds fMRI and EEG.
The CineBrain paper states no chance level and reports no brain-free or shuffled control.
BrainBits~\cite{mayo2024brainbits} and Shirakawa \etal~\cite{shirakawa2025spurious} run brain-free controls and ceilings for image reconstruction, and several of our controls are their video forms.
Kamitani and Shirakawa~\cite{kamitani2026phantom} ask for negative controls and evidence in bits, and circular shifts are a standard null~\cite{harris2020shift}.
To our knowledge, no earlier work applies brain-free outputs or a shuffled pairing to other groups' released brain-to-video reconstructions on full test sets.
Our bits use the InfoNCE bound~\cite{oord2018cpc}. Propositions 1 and 2 restate in mutual information the known contrast between a posterior sample and the transported posterior mean~\cite{blau2018perception,freirich2021theory}. Rendering a readout with a generator trained without brain data is an established design~\cite{takagi2023high,ozcelik2023natural}.%

\section{Measuring Brain Information}\label{sec:protocol}
This section backs the main paper's claim that four controls need only released outputs and data, and change what the published scores show (calibration in \cref{sec:supp-protocol,sec:supp-bits}).

\subsection{Chance level as implemented}\label{sec:chance}
The shared $N$-way function scores an output against a ground-truth clip with a pretrained classifier of $C$ classes.
It is VideoMAE~\cite{tong2022videomae} for clips (400 classes) and a ViT-B/16~\cite{dosovitskiy2021vit} for frames (1000 classes).
It takes the set $G$ of the three highest-scoring classes of the ground truth and draws $N-1$ distractor classes $D$ from the $C-3$ classes outside $G$.
A trial is correct when the highest output probability within $G$ beats the highest among $D$, and the score is the share of correct trials among 100.
For an output without class information the $N+2$ probabilities are exchangeable and three belong to $G$, so a trial is correct with the following probability.
\begin{equation}
\Pr[\text{correct}] \;=\; \frac{3}{N+2}.
\label{eq:chance}
\end{equation}
This is 0.75 at 2-way and 0.058 at 50-way, so a 2-way score of 0.90 is 0.15 above chance, not 0.40.
The 100 trials estimate the following closed form, where $a$ is the number of classes outside $G$ with a probability below the largest in $G$.
\begin{equation}
\pi(o, y) \;=\; \binom{a}{N-1} \Big/ \binom{C-3}{N-1}.
\label{eq:exact}
\end{equation}
We use it for every shuffled-pairing and identification result (\cref{sec:supp-topk}).

\subsection{Brain-free outputs}\label{sec:baselines}
A brain-free reference is the score of an output that matches the stimulus distribution and ignores the brain, chosen without brain data.
We use a \emph{fixed training clip} (the highest expected video 2-way score against all training clips, output for every test clip), a \emph{random training clip} and a \emph{pixel-mean clip}.
The fourth, the \emph{mean training distribution}, is the mean of the training clips' classifier probabilities, used as the class distribution of every test clip.
It needs no choice of clip and is not a video.
A \emph{readout} is a kernel ridge regression from fMRI to clip features fitted on the training clips, and \emph{ridge retrieval} outputs the training clip nearest to it.
On CineBrain a fixed training clip and the mean training distribution both score above the published CineSync$^\star$ on video 2-way and 50-way (\cref{tab:literaturecb}). On CC2017 both score above all three audited decoders on video 2-way (\cref{sec:supp-literature,sec:supp-constant}).

\subsection{Brain gain and the time-shift test}\label{sec:gaindef}
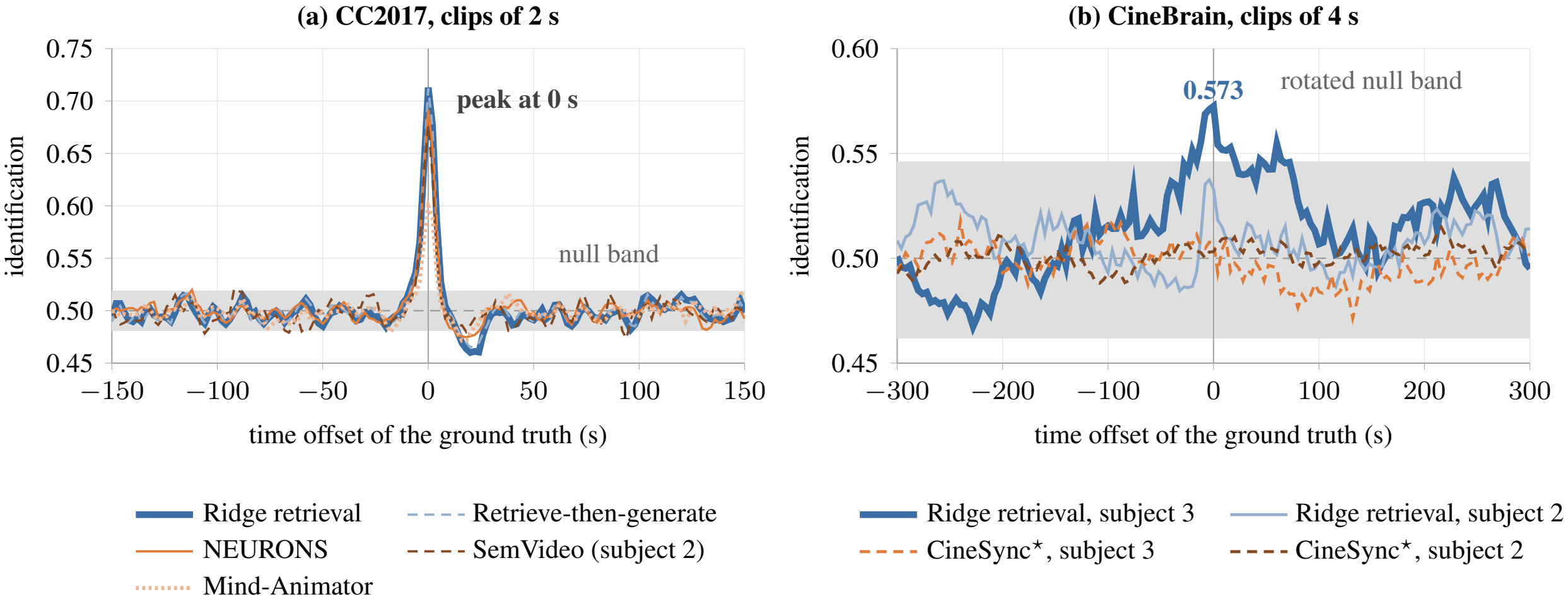
\begin{figure*}[t]
\centering
\begin{tikzpicture}
\pgfplotsset{shiftax/.style={suppstyle, font=\footnotesize, tick label style={font=\footnotesize}, label style={font=\footnotesize}, title style={font=\footnotesize\bfseries, yshift=-2pt}, scale only axis, enlarge x limits=false, enlarge y limits=false, width=0.38\textwidth, height=3.3cm, ymin=0.45, ymax=0.75, ytick={0.45,0.5,0.55,0.6,0.65,0.7,0.75}, yticklabels={0.45,0.50,0.55,0.60,0.65,0.70,0.75}, ylabel={identification}, xlabel={time offset of the ground truth (s)}, legend style={font=\footnotesize, draw=none, fill=none, at={(0.5,-0.40)}, anchor=north, legend columns=2, /tikz/every even column/.append style={column sep=8pt}, legend cell align=left}, every axis plot/.append style={line width=0.9pt}}}
\begin{axis}[shiftax, name=a, xmin=-150, xmax=150, xtick={-150,-100,-50,0,50,100,150}, title={(a) CC2017, clips of 2~s}]
\fill[gray!25] (axis cs:-150,0.4811) rectangle (axis cs:150,0.519);
\draw[vgrey, densely dashed] (axis cs:-150,0.5) -- (axis cs:150,0.5);
\draw[gray!70] (axis cs:0,0.45) -- (axis cs:0,0.75);
\node[anchor=west, font=\footnotesize\bfseries, text=black!75, inner sep=2pt] at (axis cs:10,0.70) {peak at 0 s};
\node[anchor=west, font=\footnotesize, text=black!60, inner sep=1pt] at (axis cs:60,0.555) {null band};
\addplot[vblue, line width=2.0pt] coordinates {(-150.0,0.4944) (-148.0,0.5069) (-146.0,0.5068) (-144.0,0.4981) (-142.0,0.4911) (-140.0,0.4895) (-138.0,0.4928) (-136.0,0.4894) (-134.0,0.4997) (-132.0,0.5021) (-130.0,0.4956) (-128.0,0.4937) (-126.0,0.4942) (-124.0,0.4933) (-122.0,0.4897) (-120.0,0.4982) (-118.0,0.5097) (-116.0,0.5146) (-114.0,0.5132) (-112.0,0.5046) (-110.0,0.4978) (-108.0,0.4917) (-106.0,0.4878) (-104.0,0.4971) (-102.0,0.5037) (-100.0,0.5001) (-98.0,0.4908) (-96.0,0.4872) (-94.0,0.4918) (-92.0,0.4989) (-90.0,0.5048) (-88.0,0.5140) (-86.0,0.5086) (-84.0,0.4961) (-82.0,0.4992) (-80.0,0.4920) (-78.0,0.4877) (-76.0,0.4925) (-72.0,0.4997) (-70.0,0.4968) (-68.0,0.4890) (-66.0,0.4942) (-64.0,0.4986) (-62.0,0.5006) (-58.0,0.5110) (-56.0,0.5056) (-54.0,0.4948) (-52.0,0.4880) (-50.0,0.4851) (-48.0,0.4923) (-46.0,0.4981) (-44.0,0.4992) (-42.0,0.5045) (-40.0,0.5016) (-38.0,0.5013) (-36.0,0.4994) (-34.0,0.4905) (-32.0,0.4917) (-30.0,0.4986) (-28.0,0.4983) (-26.0,0.4941) (-24.0,0.4945) (-22.0,0.4903) (-20.0,0.4846) (-18.0,0.4910) (-16.0,0.4946) (-14.0,0.4949) (-12.0,0.5072) (-10.0,0.5123) (-8.0,0.5247) (-6.0,0.5358) (-4.0,0.5663) (-0.0,0.7128) (2.0,0.6779) (4.0,0.5869) (6.0,0.5269) (8.0,0.5041) (10.0,0.4972) (12.0,0.4890) (16.0,0.4693) (18.0,0.4637) (20.0,0.4601) (22.0,0.4612) (24.0,0.4605) (26.0,0.4775) (28.0,0.4895) (30.0,0.4966) (32.0,0.4988) (34.0,0.4980) (36.0,0.4987) (38.0,0.4938) (40.0,0.4862) (42.0,0.4873) (44.0,0.4945) (46.0,0.4961) (48.0,0.4929) (50.0,0.4912) (52.0,0.4953) (54.0,0.5011) (56.0,0.4924) (58.0,0.4958) (60.0,0.5053) (62.0,0.5057) (64.0,0.4993) (66.0,0.4879) (68.0,0.4854) (70.0,0.4900) (72.0,0.4987) (74.0,0.5028) (76.0,0.5000) (78.0,0.4947) (80.0,0.4923) (82.0,0.4943) (84.0,0.4913) (86.0,0.4969) (88.0,0.4984) (90.0,0.5004) (92.0,0.4982) (96.0,0.4822) (98.0,0.4867) (100.0,0.4960) (102.0,0.5120) (104.0,0.5144) (106.0,0.5110) (108.0,0.5068) (110.0,0.5020) (112.0,0.5010) (114.0,0.5037) (116.0,0.5029) (118.0,0.5110) (120.0,0.5151) (122.0,0.5104) (124.0,0.5095) (126.0,0.5109) (132.0,0.4932) (136.0,0.4910) (138.0,0.4924) (140.0,0.4895) (142.0,0.4912) (144.0,0.4925) (146.0,0.4995) (148.0,0.5092) (150.0,0.4982)};
\addlegendentry{Ridge retrieval}
\addplot[line width=0.7pt, vblue!55, densely dashed] coordinates {(-150.0,0.4894) (-148.0,0.5001) (-146.0,0.5045) (-144.0,0.4952) (-142.0,0.4888) (-140.0,0.4928) (-138.0,0.4989) (-136.0,0.4881) (-132.0,0.4998) (-130.0,0.4934) (-128.0,0.4906) (-126.0,0.4929) (-124.0,0.4917) (-122.0,0.4879) (-120.0,0.5022) (-118.0,0.5124) (-116.0,0.5153) (-114.0,0.5165) (-112.0,0.5075) (-110.0,0.5018) (-108.0,0.4943) (-106.0,0.4884) (-104.0,0.4924) (-102.0,0.5020) (-100.0,0.4991) (-98.0,0.4941) (-96.0,0.4883) (-94.0,0.4926) (-92.0,0.4998) (-90.0,0.5053) (-88.0,0.5083) (-86.0,0.5009) (-84.0,0.4916) (-82.0,0.4967) (-80.0,0.4898) (-78.0,0.4846) (-76.0,0.4918) (-72.0,0.5012) (-70.0,0.4999) (-68.0,0.4885) (-66.0,0.4908) (-64.0,0.4953) (-62.0,0.5028) (-60.0,0.5095) (-58.0,0.5113) (-56.0,0.5064) (-54.0,0.5003) (-52.0,0.4970) (-50.0,0.4971) (-48.0,0.4990) (-46.0,0.5052) (-44.0,0.5047) (-42.0,0.5065) (-40.0,0.5010) (-38.0,0.4975) (-36.0,0.4985) (-34.0,0.4942) (-32.0,0.4960) (-30.0,0.5027) (-28.0,0.5032) (-26.0,0.5018) (-22.0,0.4949) (-20.0,0.4878) (-18.0,0.4879) (-16.0,0.4902) (-14.0,0.4950) (-12.0,0.5084) (-10.0,0.5105) (-8.0,0.5220) (-6.0,0.5356) (-4.0,0.5678) (-0.0,0.7121) (2.0,0.6748) (4.0,0.5822) (6.0,0.5223) (8.0,0.5014) (10.0,0.4985) (12.0,0.4918) (14.0,0.4821) (16.0,0.4742) (18.0,0.4698) (20.0,0.4647) (22.0,0.4685) (24.0,0.4692) (26.0,0.4782) (28.0,0.4863) (30.0,0.4968) (32.0,0.5023) (34.0,0.5043) (36.0,0.5036) (38.0,0.4955) (40.0,0.4922) (42.0,0.4935) (44.0,0.5002) (46.0,0.4981) (48.0,0.4918) (50.0,0.4895) (52.0,0.4907) (54.0,0.4968) (56.0,0.4970) (58.0,0.4991) (60.0,0.5047) (62.0,0.5041) (64.0,0.4980) (66.0,0.4896) (68.0,0.4883) (70.0,0.4916) (72.0,0.5005) (74.0,0.5042) (76.0,0.5003) (78.0,0.4973) (80.0,0.4932) (82.0,0.4977) (84.0,0.4952) (86.0,0.5001) (88.0,0.5009) (90.0,0.5039) (92.0,0.4969) (94.0,0.4942) (96.0,0.4864) (98.0,0.4851) (100.0,0.4912) (102.0,0.5059) (104.0,0.5155) (108.0,0.5029) (110.0,0.5020) (112.0,0.5035) (114.0,0.5034) (116.0,0.5011) (118.0,0.5061) (120.0,0.5129) (122.0,0.5081) (124.0,0.5086) (126.0,0.5084) (128.0,0.5027) (130.0,0.4953) (132.0,0.4911) (134.0,0.4937) (136.0,0.4954) (138.0,0.4967) (140.0,0.4913) (142.0,0.4949) (144.0,0.4956) (146.0,0.5012) (148.0,0.5075) (150.0,0.5001)};
\addlegendentry{Retrieve-then-generate}
\addplot[line width=0.7pt, vorange] coordinates {(-150.0,0.4996) (-148.0,0.5022) (-146.0,0.4998) (-142.0,0.5024) (-140.0,0.5024) (-138.0,0.5000) (-136.0,0.5033) (-134.0,0.5023) (-132.0,0.5072) (-130.0,0.5084) (-128.0,0.4933) (-126.0,0.4930) (-124.0,0.5007) (-122.0,0.5011) (-120.0,0.5022) (-118.0,0.5091) (-116.0,0.5112) (-114.0,0.5145) (-112.0,0.5198) (-110.0,0.5071) (-108.0,0.5030) (-106.0,0.4945) (-104.0,0.4959) (-102.0,0.4986) (-100.0,0.4969) (-98.0,0.4910) (-96.0,0.4885) (-94.0,0.4906) (-92.0,0.4955) (-90.0,0.5038) (-88.0,0.5045) (-86.0,0.4992) (-84.0,0.4978) (-82.0,0.4949) (-80.0,0.4946) (-78.0,0.4917) (-76.0,0.4959) (-74.0,0.5007) (-72.0,0.5018) (-70.0,0.4969) (-68.0,0.4930) (-66.0,0.4958) (-64.0,0.5021) (-62.0,0.5053) (-60.0,0.5073) (-58.0,0.5035) (-56.0,0.4968) (-54.0,0.4927) (-52.0,0.4910) (-50.0,0.4877) (-48.0,0.4919) (-46.0,0.5013) (-44.0,0.5048) (-42.0,0.5040) (-40.0,0.5081) (-38.0,0.5034) (-36.0,0.4905) (-34.0,0.4879) (-32.0,0.4942) (-30.0,0.4982) (-28.0,0.4929) (-26.0,0.4919) (-24.0,0.4893) (-22.0,0.4882) (-20.0,0.4920) (-18.0,0.4917) (-16.0,0.4968) (-14.0,0.5001) (-12.0,0.5075) (-8.0,0.5176) (-6.0,0.5317) (-4.0,0.5651) (-2.0,0.6334) (-0.0,0.6915) (2.0,0.6558) (4.0,0.5736) (6.0,0.5165) (8.0,0.4928) (10.0,0.4838) (12.0,0.4824) (14.0,0.4759) (16.0,0.4757) (18.0,0.4746) (22.0,0.4769) (24.0,0.4805) (26.0,0.4861) (28.0,0.5021) (30.0,0.5014) (32.0,0.5032) (34.0,0.5014) (36.0,0.5040) (38.0,0.5025) (40.0,0.5077) (42.0,0.5099) (44.0,0.5098) (46.0,0.5032) (48.0,0.4956) (50.0,0.4986) (52.0,0.4920) (54.0,0.4903) (56.0,0.4938) (58.0,0.4949) (62.0,0.5077) (66.0,0.4908) (68.0,0.4868) (70.0,0.4981) (72.0,0.5107) (74.0,0.5027) (76.0,0.4973) (78.0,0.4900) (80.0,0.4886) (82.0,0.4991) (84.0,0.5052) (86.0,0.5070) (88.0,0.5067) (90.0,0.5018) (92.0,0.4944) (94.0,0.4962) (96.0,0.4976) (98.0,0.4971) (100.0,0.4994) (102.0,0.5028) (104.0,0.5096) (106.0,0.5037) (108.0,0.5060) (110.0,0.4968) (112.0,0.5059) (114.0,0.5078) (116.0,0.5014) (118.0,0.5020) (120.0,0.4996) (122.0,0.5030) (124.0,0.5034) (126.0,0.5019) (128.0,0.4941) (130.0,0.4831) (132.0,0.4818) (134.0,0.4842) (136.0,0.4917) (138.0,0.4883) (140.0,0.4902) (142.0,0.4958) (144.0,0.4985) (146.0,0.5019) (148.0,0.5005) (150.0,0.4925)};
\addlegendentry{NEURONS}
\addplot[line width=0.7pt, vorange!60!black, densely dashed] coordinates {(-150.0,0.5013) (-148.0,0.4931) (-146.0,0.4869) (-144.0,0.4886) (-142.0,0.4914) (-140.0,0.4904) (-138.0,0.4903) (-136.0,0.4909) (-134.0,0.4968) (-132.0,0.5011) (-130.0,0.4900) (-128.0,0.4865) (-126.0,0.4923) (-124.0,0.5038) (-122.0,0.5073) (-120.0,0.5149) (-118.0,0.5054) (-116.0,0.4999) (-114.0,0.5053) (-112.0,0.5076) (-110.0,0.5036) (-108.0,0.4859) (-106.0,0.4782) (-104.0,0.4833) (-102.0,0.4905) (-100.0,0.4917) (-98.0,0.4962) (-96.0,0.4972) (-94.0,0.4986) (-92.0,0.5212) (-90.0,0.5188) (-88.0,0.5171) (-86.0,0.5000) (-84.0,0.4919) (-82.0,0.4935) (-80.0,0.4990) (-78.0,0.5017) (-76.0,0.4922) (-74.0,0.4956) (-72.0,0.4948) (-68.0,0.4811) (-66.0,0.4791) (-62.0,0.4948) (-60.0,0.4802) (-58.0,0.4835) (-56.0,0.4824) (-54.0,0.4910) (-52.0,0.5006) (-50.0,0.4986) (-48.0,0.5030) (-46.0,0.5106) (-44.0,0.5057) (-42.0,0.4989) (-40.0,0.4979) (-38.0,0.4983) (-36.0,0.4932) (-34.0,0.5025) (-32.0,0.5031) (-30.0,0.5144) (-28.0,0.5139) (-26.0,0.5157) (-24.0,0.5070) (-22.0,0.4894) (-20.0,0.4837) (-18.0,0.4886) (-16.0,0.4923) (-14.0,0.4950) (-12.0,0.4930) (-10.0,0.5027) (-8.0,0.5107) (-6.0,0.5259) (-4.0,0.5638) (-2.0,0.6321) (-0.0,0.6772) (2.0,0.6300) (4.0,0.5535) (6.0,0.5111) (8.0,0.4932) (10.0,0.4991) (12.0,0.4852) (14.0,0.4853) (16.0,0.4861) (18.0,0.4799) (22.0,0.4927) (24.0,0.4891) (26.0,0.4959) (28.0,0.4971) (30.0,0.4996) (32.0,0.5097) (34.0,0.5051) (36.0,0.4967) (38.0,0.4811) (42.0,0.4859) (44.0,0.4921) (46.0,0.4904) (48.0,0.4937) (50.0,0.4915) (52.0,0.4941) (54.0,0.4917) (56.0,0.4840) (58.0,0.4858) (60.0,0.4955) (62.0,0.5009) (64.0,0.5012) (66.0,0.4927) (68.0,0.4893) (70.0,0.4976) (72.0,0.5110) (74.0,0.5139) (78.0,0.4916) (80.0,0.4870) (82.0,0.4877) (84.0,0.4948) (86.0,0.5161) (88.0,0.5083) (90.0,0.5014) (92.0,0.4808) (94.0,0.4734) (96.0,0.4919) (98.0,0.4999) (100.0,0.4914) (102.0,0.5047) (104.0,0.5062) (106.0,0.4925) (108.0,0.5056) (110.0,0.5134) (112.0,0.5042) (114.0,0.5121) (116.0,0.5109) (118.0,0.5091) (122.0,0.5027) (124.0,0.4979) (126.0,0.4951) (128.0,0.4966) (130.0,0.4923) (132.0,0.4895) (134.0,0.4947) (136.0,0.5059) (140.0,0.4945) (142.0,0.4976) (144.0,0.4920) (146.0,0.5041) (148.0,0.5010) (150.0,0.5009)};
\addlegendentry{SemVideo (subject 2)}
\addplot[vorange!55, densely dotted, line width=1.2pt] coordinates {(-150.0,0.4996) (-148.0,0.4989) (-146.0,0.4951) (-144.0,0.4967) (-142.0,0.4960) (-138.0,0.4964) (-136.0,0.4976) (-134.0,0.5065) (-132.0,0.5018) (-130.0,0.4957) (-128.0,0.4911) (-126.0,0.4932) (-124.0,0.4946) (-122.0,0.5011) (-120.0,0.5017) (-118.0,0.5000) (-116.0,0.5024) (-114.0,0.5111) (-112.0,0.5131) (-110.0,0.5057) (-108.0,0.4931) (-106.0,0.4948) (-104.0,0.5025) (-102.0,0.5033) (-100.0,0.5019) (-98.0,0.4988) (-96.0,0.4964) (-94.0,0.4952) (-92.0,0.4972) (-90.0,0.5050) (-88.0,0.5115) (-84.0,0.4958) (-82.0,0.4989) (-80.0,0.4991) (-78.0,0.4887) (-76.0,0.4833) (-72.0,0.4903) (-70.0,0.4918) (-68.0,0.4883) (-66.0,0.4876) (-64.0,0.4908) (-62.0,0.4896) (-60.0,0.4987) (-58.0,0.4996) (-56.0,0.4906) (-54.0,0.4932) (-52.0,0.4998) (-50.0,0.4975) (-48.0,0.4947) (-46.0,0.4982) (-44.0,0.4994) (-42.0,0.4995) (-40.0,0.5042) (-38.0,0.5060) (-34.0,0.4978) (-32.0,0.4996) (-30.0,0.5009) (-28.0,0.5026) (-26.0,0.5027) (-24.0,0.5009) (-22.0,0.4980) (-20.0,0.4869) (-18.0,0.4797) (-16.0,0.4839) (-12.0,0.4954) (-10.0,0.5066) (-6.0,0.5156) (-4.0,0.5280) (-2.0,0.5677) (-0.0,0.5999) (2.0,0.5889) (4.0,0.5374) (6.0,0.5060) (8.0,0.4975) (10.0,0.4918) (12.0,0.4879) (14.0,0.4792) (16.0,0.4714) (18.0,0.4715) (20.0,0.4795) (22.0,0.4844) (24.0,0.4876) (26.0,0.5010) (28.0,0.5005) (30.0,0.5033) (32.0,0.5025) (36.0,0.5094) (38.0,0.5162) (40.0,0.5088) (42.0,0.5059) (44.0,0.5009) (46.0,0.4989) (50.0,0.4961) (52.0,0.4956) (54.0,0.4976) (56.0,0.4957) (58.0,0.4948) (60.0,0.4984) (62.0,0.5060) (64.0,0.5036) (66.0,0.4993) (68.0,0.4918) (70.0,0.4922) (72.0,0.5018) (74.0,0.5029) (76.0,0.4987) (78.0,0.4929) (80.0,0.4900) (82.0,0.4896) (84.0,0.4915) (88.0,0.5017) (90.0,0.5016) (92.0,0.5035) (94.0,0.4976) (96.0,0.4937) (98.0,0.4973) (100.0,0.4950) (102.0,0.5002) (104.0,0.5040) (106.0,0.5015) (108.0,0.4996) (110.0,0.4996) (112.0,0.5011) (114.0,0.5050) (116.0,0.5019) (118.0,0.5072) (120.0,0.4991) (122.0,0.4898) (124.0,0.4978) (126.0,0.5098) (128.0,0.5040) (130.0,0.5024) (132.0,0.4978) (134.0,0.4981) (136.0,0.5022) (138.0,0.4949) (140.0,0.4975) (142.0,0.5007) (144.0,0.4989) (146.0,0.5067) (148.0,0.5157) (150.0,0.5174)};
\addlegendentry{Mind-Animator}
\end{axis}
\begin{axis}[shiftax, name=b, at={($(a.east)+(1.6cm,0)$)}, anchor=west, xmin=-300, xmax=300, xtick={-300,-200,-100,0,100,200,300}, title={(b) CineBrain, clips of 4~s}, ymax=0.60, ytick={0.45,0.5,0.55,0.6}, yticklabels={0.45,0.50,0.55,0.60}]
\fill[gray!25] (axis cs:-300,0.4618) rectangle (axis cs:300,0.5461);
\draw[vgrey, densely dashed] (axis cs:-300,0.5) -- (axis cs:300,0.5);
\draw[gray!70] (axis cs:0,0.45) -- (axis cs:0,0.75);
\node[anchor=west, font=\footnotesize, text=black!60, inner sep=1pt] at (axis cs:60,0.585) {rotated null band};
\node[anchor=south, font=\footnotesize\bfseries, text=vblue, inner sep=1pt] at (axis cs:0,0.574) {0.573};
\addplot[vblue, line width=2.0pt] coordinates {(-300.0,0.5008) (-296.0,0.4958) (-292.0,0.4952) (-288.0,0.4965) (-284.0,0.4899) (-280.0,0.4847) (-276.0,0.4830) (-272.0,0.4838) (-268.0,0.4790) (-264.0,0.4799) (-260.0,0.4783) (-256.0,0.4789) (-252.0,0.4737) (-248.0,0.4775) (-244.0,0.4806) (-240.0,0.4779) (-236.0,0.4776) (-232.0,0.4739) (-228.0,0.4675) (-224.0,0.4721) (-220.0,0.4785) (-216.0,0.4768) (-212.0,0.4737) (-208.0,0.4825) (-204.0,0.4870) (-200.0,0.4958) (-196.0,0.4987) (-192.0,0.4962) (-188.0,0.4929) (-184.0,0.5044) (-180.0,0.5014) (-176.0,0.4962) (-172.0,0.4903) (-168.0,0.4884) (-164.0,0.4841) (-160.0,0.4903) (-156.0,0.4942) (-152.0,0.4975) (-148.0,0.4963) (-144.0,0.5046) (-140.0,0.4968) (-136.0,0.5110) (-132.0,0.5180) (-128.0,0.5189) (-124.0,0.5043) (-120.0,0.5106) (-116.0,0.5053) (-112.0,0.5212) (-108.0,0.5115) (-104.0,0.5140) (-100.0,0.5155) (-96.0,0.5141) (-92.0,0.5142) (-88.0,0.5205) (-84.0,0.5146) (-80.0,0.5171) (-76.0,0.5313) (-72.0,0.5104) (-68.0,0.5107) (-64.0,0.5134) (-60.0,0.5180) (-56.0,0.5147) (-52.0,0.5123) (-48.0,0.5139) (-44.0,0.5298) (-40.0,0.5364) (-36.0,0.5350) (-32.0,0.5281) (-28.0,0.5448) (-24.0,0.5415) (-20.0,0.5513) (-16.0,0.5464) (-12.0,0.5555) (-8.0,0.5688) (-4.0,0.5710) (-0.0,0.5725) (4.0,0.5541) (8.0,0.5518) (12.0,0.5514) (16.0,0.5528) (20.0,0.5469) (24.0,0.5403) (28.0,0.5398) (32.0,0.5403) (36.0,0.5423) (40.0,0.5363) (44.0,0.5471) (48.0,0.5453) (52.0,0.5424) (56.0,0.5425) (60.0,0.5545) (64.0,0.5469) (68.0,0.5454) (72.0,0.5458) (76.0,0.5377) (80.0,0.5272) (84.0,0.5203) (88.0,0.5221) (92.0,0.5165) (96.0,0.5133) (100.0,0.5068) (104.0,0.5076) (108.0,0.5184) (112.0,0.5095) (116.0,0.5018) (120.0,0.5026) (124.0,0.5059) (128.0,0.5097) (132.0,0.5140) (136.0,0.5035) (144.0,0.4960) (148.0,0.5130) (152.0,0.5094) (156.0,0.4938) (160.0,0.4979) (164.0,0.5014) (168.0,0.5021) (172.0,0.5152) (176.0,0.5144) (180.0,0.5195) (184.0,0.5193) (188.0,0.5220) (192.0,0.5138) (196.0,0.5257) (200.0,0.5266) (204.0,0.5270) (208.0,0.5252) (212.0,0.5138) (216.0,0.5248) (220.0,0.5214) (224.0,0.5284) (228.0,0.5382) (232.0,0.5336) (236.0,0.5281) (244.0,0.5208) (248.0,0.5245) (252.0,0.5271) (256.0,0.5302) (260.0,0.5202) (264.0,0.5353) (268.0,0.5362) (276.0,0.5199) (284.0,0.5126) (288.0,0.5087) (292.0,0.5070) (296.0,0.4975) (300.0,0.4951)};
\addlegendentry{Ridge retrieval, subject 3}
\addplot[vblue!55] coordinates {(-300.0,0.5084) (-296.0,0.5046) (-292.0,0.5101) (-288.0,0.5114) (-284.0,0.5159) (-280.0,0.5254) (-272.0,0.5269) (-268.0,0.5218) (-264.0,0.5355) (-260.0,0.5366) (-256.0,0.5370) (-252.0,0.5299) (-248.0,0.5320) (-244.0,0.5259) (-240.0,0.5259) (-236.0,0.5222) (-232.0,0.5204) (-228.0,0.5196) (-224.0,0.5144) (-220.0,0.5198) (-216.0,0.5184) (-208.0,0.5000) (-204.0,0.5002) (-200.0,0.5094) (-196.0,0.5074) (-192.0,0.5081) (-188.0,0.5104) (-184.0,0.5055) (-180.0,0.5068) (-176.0,0.5013) (-172.0,0.5030) (-168.0,0.5132) (-164.0,0.5216) (-160.0,0.5115) (-156.0,0.5215) (-152.0,0.5137) (-148.0,0.5151) (-144.0,0.5208) (-140.0,0.5148) (-136.0,0.5099) (-132.0,0.5137) (-128.0,0.5076) (-124.0,0.5073) (-120.0,0.5152) (-116.0,0.5099) (-112.0,0.5021) (-108.0,0.5030) (-104.0,0.4973) (-100.0,0.4931) (-96.0,0.5038) (-92.0,0.4969) (-88.0,0.4965) (-84.0,0.5039) (-80.0,0.5006) (-76.0,0.4970) (-72.0,0.4908) (-68.0,0.4974) (-64.0,0.4935) (-60.0,0.4920) (-56.0,0.4875) (-52.0,0.4936) (-48.0,0.4915) (-44.0,0.4864) (-40.0,0.4881) (-36.0,0.4904) (-32.0,0.4845) (-28.0,0.4863) (-24.0,0.4860) (-20.0,0.4866) (-16.0,0.4936) (-12.0,0.5107) (-8.0,0.5353) (-4.0,0.5374) (-0.0,0.5330) (4.0,0.5182) (8.0,0.5150) (12.0,0.5094) (16.0,0.5093) (20.0,0.5047) (24.0,0.5015) (32.0,0.5167) (36.0,0.5152) (40.0,0.5098) (44.0,0.5106) (48.0,0.5029) (52.0,0.5113) (56.0,0.5039) (60.0,0.5017) (64.0,0.5106) (68.0,0.5153) (72.0,0.5009) (76.0,0.5039) (80.0,0.4999) (84.0,0.5095) (92.0,0.4944) (96.0,0.4950) (100.0,0.4983) (104.0,0.4964) (108.0,0.4904) (112.0,0.4897) (116.0,0.4864) (120.0,0.4932) (124.0,0.4933) (128.0,0.4988) (132.0,0.4915) (136.0,0.5018) (140.0,0.4972) (144.0,0.4944) (148.0,0.4974) (152.0,0.4960) (156.0,0.4958) (160.0,0.4961) (164.0,0.5044) (168.0,0.5013) (172.0,0.5049) (176.0,0.4962) (180.0,0.5063) (184.0,0.5090) (188.0,0.5075) (192.0,0.5122) (196.0,0.5119) (200.0,0.5070) (204.0,0.5104) (208.0,0.5212) (212.0,0.5234) (216.0,0.5204) (220.0,0.5191) (224.0,0.5104) (228.0,0.5181) (236.0,0.5113) (240.0,0.5159) (244.0,0.5163) (248.0,0.5226) (252.0,0.5216) (256.0,0.5188) (260.0,0.5207) (264.0,0.5203) (268.0,0.5119) (272.0,0.5006) (276.0,0.4997) (280.0,0.5017) (288.0,0.5095) (292.0,0.5045) (296.0,0.5138) (300.0,0.5141)};
\addlegendentry{Ridge retrieval, subject 2}
\addplot[vorange, densely dashed] coordinates {(-300.0,0.4931) (-292.0,0.5026) (-288.0,0.4995) (-284.0,0.4997) (-280.0,0.4959) (-276.0,0.5034) (-272.0,0.5075) (-268.0,0.5079) (-264.0,0.5106) (-260.0,0.5118) (-256.0,0.5103) (-252.0,0.5013) (-248.0,0.4980) (-244.0,0.5045) (-240.0,0.5177) (-236.0,0.5062) (-232.0,0.5084) (-228.0,0.5070) (-224.0,0.5017) (-220.0,0.5001) (-216.0,0.5014) (-212.0,0.5083) (-208.0,0.5079) (-204.0,0.5014) (-200.0,0.4931) (-196.0,0.4944) (-192.0,0.4962) (-188.0,0.4976) (-184.0,0.4955) (-180.0,0.4942) (-176.0,0.4875) (-172.0,0.4956) (-168.0,0.4975) (-164.0,0.4951) (-160.0,0.4999) (-156.0,0.4965) (-152.0,0.4922) (-148.0,0.5001) (-140.0,0.4987) (-136.0,0.5034) (-132.0,0.5122) (-128.0,0.5133) (-124.0,0.5134) (-120.0,0.5160) (-116.0,0.5064) (-112.0,0.5087) (-108.0,0.5070) (-104.0,0.5095) (-100.0,0.5183) (-96.0,0.5162) (-92.0,0.5121) (-88.0,0.5169) (-84.0,0.5114) (-80.0,0.5079) (-76.0,0.5021) (-72.0,0.4981) (-68.0,0.4986) (-64.0,0.4962) (-60.0,0.5013) (-56.0,0.5006) (-52.0,0.4984) (-48.0,0.5036) (-44.0,0.5022) (-40.0,0.5085) (-36.0,0.5007) (-32.0,0.4998) (-28.0,0.5041) (-24.0,0.5075) (-20.0,0.5070) (-16.0,0.5112) (-12.0,0.5057) (-8.0,0.5047) (-4.0,0.5077) (-0.0,0.5075) (4.0,0.4930) (8.0,0.5042) (12.0,0.5086) (16.0,0.4937) (20.0,0.4976) (24.0,0.4953) (28.0,0.4892) (32.0,0.4944) (36.0,0.4925) (40.0,0.4982) (44.0,0.4948) (48.0,0.4893) (52.0,0.4967) (60.0,0.4954) (64.0,0.4837) (68.0,0.4865) (72.0,0.4829) (76.0,0.4830) (80.0,0.4764) (84.0,0.4826) (88.0,0.4791) (92.0,0.4823) (96.0,0.4877) (100.0,0.4840) (104.0,0.4833) (108.0,0.4842) (112.0,0.4919) (116.0,0.4824) (120.0,0.4842) (124.0,0.4887) (128.0,0.4823) (132.0,0.4714) (136.0,0.4794) (140.0,0.4889) (148.0,0.4845) (152.0,0.4949) (156.0,0.4971) (160.0,0.4899) (164.0,0.4915) (168.0,0.4895) (172.0,0.4907) (176.0,0.4911) (180.0,0.5012) (184.0,0.4960) (188.0,0.4927) (192.0,0.4886) (196.0,0.4888) (200.0,0.4898) (204.0,0.4877) (208.0,0.4898) (212.0,0.5011) (216.0,0.4919) (220.0,0.4966) (224.0,0.5039) (228.0,0.4986) (232.0,0.4925) (236.0,0.4908) (240.0,0.4964) (244.0,0.4975) (248.0,0.5007) (252.0,0.4908) (256.0,0.4935) (260.0,0.4900) (264.0,0.4928) (268.0,0.4911) (272.0,0.4958) (276.0,0.5013) (280.0,0.5060) (284.0,0.5096) (288.0,0.5088) (292.0,0.5095) (296.0,0.5037) (300.0,0.5012)};
\addlegendentry{\CSstar{}, subject 3}
\addplot[vorange!60!black, densely dashed] coordinates {(-300.0,0.4927) (-296.0,0.4959) (-288.0,0.4909) (-284.0,0.4887) (-280.0,0.4944) (-276.0,0.4927) (-272.0,0.4969) (-268.0,0.4995) (-264.0,0.5015) (-260.0,0.4990) (-256.0,0.4993) (-252.0,0.5012) (-248.0,0.5061) (-244.0,0.5080) (-240.0,0.5078) (-236.0,0.5036) (-232.0,0.5003) (-228.0,0.5029) (-224.0,0.5004) (-220.0,0.5005) (-216.0,0.4996) (-212.0,0.5036) (-208.0,0.5064) (-204.0,0.5108) (-200.0,0.5101) (-196.0,0.5064) (-192.0,0.5034) (-188.0,0.5046) (-184.0,0.5051) (-180.0,0.4989) (-176.0,0.4953) (-172.0,0.4953) (-168.0,0.4944) (-164.0,0.4990) (-160.0,0.4973) (-156.0,0.4997) (-152.0,0.5015) (-148.0,0.5029) (-144.0,0.4994) (-140.0,0.5054) (-132.0,0.4965) (-128.0,0.4991) (-124.0,0.4994) (-120.0,0.4939) (-116.0,0.4929) (-112.0,0.4888) (-108.0,0.4881) (-104.0,0.4900) (-100.0,0.4927) (-96.0,0.4911) (-92.0,0.4936) (-88.0,0.4922) (-84.0,0.4884) (-80.0,0.4894) (-76.0,0.4948) (-72.0,0.4969) (-68.0,0.4983) (-64.0,0.5017) (-60.0,0.5010) (-56.0,0.4979) (-52.0,0.5010) (-48.0,0.5017) (-44.0,0.5028) (-40.0,0.5004) (-32.0,0.5075) (-28.0,0.5065) (-24.0,0.5066) (-20.0,0.5034) (-16.0,0.5035) (-12.0,0.5027) (-8.0,0.5001) (-4.0,0.5030) (-0.0,0.5031) (4.0,0.5066) (8.0,0.5092) (12.0,0.5096) (16.0,0.5076) (20.0,0.5101) (24.0,0.5051) (28.0,0.5027) (32.0,0.5075) (36.0,0.5093) (40.0,0.5057) (44.0,0.5025) (48.0,0.5033) (52.0,0.5047) (56.0,0.5046) (60.0,0.5033) (64.0,0.5079) (68.0,0.5062) (72.0,0.5025) (76.0,0.4971) (80.0,0.4978) (84.0,0.4960) (88.0,0.5026) (92.0,0.5022) (96.0,0.4962) (100.0,0.4982) (104.0,0.4962) (112.0,0.4970) (116.0,0.4990) (120.0,0.5045) (124.0,0.5001) (128.0,0.5006) (132.0,0.5042) (136.0,0.5041) (140.0,0.4978) (144.0,0.4995) (148.0,0.5053) (152.0,0.5049) (156.0,0.5081) (160.0,0.5041) (164.0,0.5055) (172.0,0.5024) (176.0,0.5017) (180.0,0.5046) (184.0,0.5062) (188.0,0.5025) (192.0,0.5057) (196.0,0.5045) (200.0,0.5014) (204.0,0.5019) (212.0,0.5121) (216.0,0.5148) (220.0,0.5108) (224.0,0.5091) (228.0,0.5040) (232.0,0.5065) (236.0,0.5053) (240.0,0.5067) (244.0,0.5027) (248.0,0.5031) (252.0,0.5039) (256.0,0.5055) (260.0,0.5009) (264.0,0.4993) (268.0,0.4949) (276.0,0.5050) (280.0,0.5045) (288.0,0.5081) (292.0,0.5063) (296.0,0.5038) (300.0,0.5053)};
\addlegendentry{\CSstar{}, subject 2}
\end{axis}
\end{tikzpicture}
\caption{\textbf{On CC2017 all decoders peak at zero offset, and on CineBrain the released \CSstar{} does not, while ridge retrieval for subject 3 does.} Each curve scores a decoder's outputs, in viewing order, against the ground truth moved by the offset, in DINOv2 pairwise identification (chance 0.5, dashed). Offset 0 is the identification of the decoder, and the mean over the other offsets is the reference of the brain gain (\cref{eq:rotgain}). The grey band spans the 2.5 to 97.5 percentiles over all non-zero offsets. (a) CC2017, clips of 2~s, means over subjects: the decoders peak at zero offset, at 0.60 to 0.71, and are at 0.57 to 0.68 one clip away. (b) CineBrain, clips of 4~s, per subject: the released \CSstar{} outputs do not peak (0.503 and 0.508 at zero offset; subject 2 without its all-black output). Ridge retrieval peaks above every rotation for subject 3 (0.573) and stays inside its rotation band for subject 2 (0.533, \cref{tab:floorapply}).}
\label{fig:shiftcurves}
\end{figure*}

Let $y_i$ be the ground-truth video of test clip $i$ and $o_i$ the output for its recording.
Scoring $o_i$ against another clip is a shuffled-brain experiment whose output already exists.
For a paired metric $s$ and the partner clips $P_i$ of clip $i$ we define the following gap.
\begin{equation}
d_i \;=\; s(o_i, y_i) \;-\; \frac{1}{|P_i|} \sum_{j \in P_i} s(o_i, y_j).
\label{eq:gain}
\end{equation}
The \emph{brain gain} $\gain$ is the mean of $d_i$ over the $n$ test clips, and a decoder that ignores the brain has $\gain=0$ in expectation, whatever its raw score.
On CC2017 the partners share no scene with clip $i$ (we detect cuts), and on CineBrain they are all other test clips (other choices are in \cref{sec:supp-protocol}).
Let $M(r)$ be the mean score of the outputs, in viewing order, against the ground truth rotated by $r$ clips.
When every other test clip is a partner, the brain gain and the rotation $p$-value, a shift test~\cite{harris2020shift} that keeps the order of the outputs, are the following (\cref{fig:shiftcurves}).
\begin{align}
\gain &= M(0) - \frac{1}{n-1}\sum_{r=1}^{n-1} M(r), \label{eq:rotgain}\\
p &= \frac{1 + \#\{r \neq 0 : M(r) \geq M(0)\}}{n}.\nonumber
\end{align}

\pinfig{4}

\paragraph{Calibration on no-signal pairs.}
On pairs of training stretches that share no brain signal, block intervals stay at or below 3.8\% false alarms with a random start (nominal 2.5\%).
A position-matched start raises the CineBrain block rate to 0.8\% to 6.7\%, since episodes share structure at the same point.
A positive CineBrain claim must therefore exceed a \emph{position-matched floor} (\cref{tab:calibration,fig:calib}). With the floor, the full rule of the second pipeline (\cref{sec:supp-second}) gave 1.25\% false alarms.

\subsection{Identification bits}\label{sec:bits}
Let $\bar f(c)$ be the embedding of clip $c$ in a frozen image model, the mean over six frames, standardised per feature over the training clips.
Let $s_{ij}$ be the cosine similarity of $\bar f(o_i)$ and $\bar f(y_j)$, and $C_i$ the set of clip $i$ and every test clip of another scene.
The \emph{identification bits} of output $o_i$ are as follows.
\begin{equation}
b_i \;=\; \log_2 |C_i| \;+\; \log_2 \frac{\exp(s_{ii}/\tau)}{\sum_{j \in C_i} \exp(s_{ij}/\tau)} .
\label{eq:bits}
\end{equation}
The temperature $\tau$ is fitted on the other half of the test movies, in the same way for every output and without method labels. Tab.~\ref{tab:bitssens} shows how the estimate moves with it.
The mean of the bits is an InfoNCE estimate~\cite{oord2018cpc}, a lower bound on the mutual information between output and viewed clip.
In finite samples the bound can sit slightly below zero for an output without information, so we also compare outputs with their null under circular shifts of the pairing.

The primary space is DINOv2~\cite{oquab2024dinov2}, which no audited decoder or metric takes as input or target, and CLIP~\cite{radford2021clip} is secondary, because NEURONS and ridge retrieval use CLIP embeddings in part.
Only our readout targets DINOv2, and our own decoder's settings were chosen with DINOv2 bits on validation clips.
The reference is the bits of a readout of the same fMRI, a lower bound on what the fMRI carries~\cite{kamitani2026phantom}, so a ratio to it is a ratio of two lower bounds. The checks of the estimate are in \cref{sec:supp-bits}.%

\newcommand{\wdot}[3]{\addplot[only marks, mark=*, mark size=2.4pt, color=#3] coordinates {(#1,#2)};}
\newcommand{\wpt}[5]{\pgfmathsetmacro{\wdp}{#3-#1}\pgfmathsetmacro{\wdm}{#1-#2}\addplot[color=#5, supp dot] coordinates {(#1,#4) += (\wdp,0) -= (\wdm,0)};}
\newcommand{\wrange}[4]{\addplot[color=#4, line width=1.3pt, mark=*, mark size=1.8pt] coordinates {(#1,#3) (#2,#3)};}

\pgfplotsset{
  w2big/.style={clip mode=individual, font=\footnotesize, tick label style={font=\footnotesize}, label style={font=\footnotesize},
    title style={font=\footnotesize\bfseries, yshift=-2pt}, yticklabel style={font=\footnotesize}, mark size=2.2pt},
  w2zero/.style={extra x ticks={0}, extra x tick labels={}, extra x tick style={grid=major, grid style={draw=black!55, dash pattern=on 4pt off 2pt, line width=1.1pt}}},
}
\newcommand{\wpth}[5]{\pgfmathsetmacro{\wdp}{#3-#1}\pgfmathsetmacro{\wdm}{#1-#2}\addplot[color=#5, mark options={fill=white, line width=1.1pt}, supp dot] coordinates {(#1,#4) += (\wdp,0) -= (\wdm,0)};}
\newcommand{\wdoth}[3]{\addplot[only marks, mark=*, mark size=2.2pt, mark options={fill=white, line width=1.1pt}, color=#3] coordinates {(#1,#2)};}
\newcommand{\wlab}[4]{\node[font=\scriptsize, anchor=south, text=#3, inner sep=1.2pt] at (axis cs:#1,{#2-0.12}) {#4};}
\newcommand{\wkey}[2]{\textcolor{#1}{$\bullet$}\,#2}%

\section{Audit of Released Decoders}\label{sec:audit}
This section backs the main paper's Sec.~4, the audit of the released \CSstar{} checkpoints and of the released outputs of three CC2017 decoders.

\subsection{CineBrain}\label{sec:audit-cb}
This section backs two claims of the main paper. Brain-free outputs reach the published CineBrain scores, and the released \CSstar{} checkpoints show no measurable brain gain under the documented pairing. Appendices B to I hold the controls.

\paragraph{Setup.}
CineBrain~\cite{gao2026cinebrain} holds fMRI and EEG of six subjects who watched 20 episodes of one series, in 4-second clips, 4{,}860 for training and 540 for testing per subject. The release has no pairing list, but its dataset card says that a clip corresponds to five samples of 0.8~s. We pair clip $j$ with the samples
\begin{equation*}
\text{samples}(j) = \{5j,\, 5j+1,\, 5j+2,\, 5j+3,\, 5j+4\},
\end{equation*}
the \emph{documented pairing}, and run the released \CSstar{} checkpoints of subjects 2 and 3 on all usable test clips, 539 and 540 (\cref{sec:supp-cbsetup}).

\Cref{tab:recipe} sets the paper's description of CineSync against the configuration stored with each released checkpoint.

\pintab{3}
\begin{table*}[t]
\centering
\footnotesize\renewcommand{\arraystretch}{1.25}
\setlength{\tabcolsep}{4pt}
\begin{tabular}{@{}p{0.13\textwidth}p{0.36\textwidth}p{0.47\textwidth}@{}}
\toprule
 & CineBrain paper & Released checkpoints, code and data \\
\midrule
Training stages & Two: fusion encoder with a contrastive loss, then the full model & One: no pretrained encoder is loaded, only the diffusion loss is named \\
LoRA & Rank 64, $\alpha = 64$, attention and feed-forward layers & Rank 128, $\alpha = 1$ (update scaled by $1/128$), attention projections only \\
Trained parameters & Fusion encoder, fusion MLP $\psi$, aggregation $\varphi$ & Only the LoRA matrices, encoder and clip parameters, the fusion layer is frozen \\
Steps & 5{,}000 steps, 4 GPUs, batch 2 each & Subject 2: 6{,}500 iterations, subject 3: 10{,}000, accumulation 4 and 8 \\
fMRI normalisation & z-scored across vertices within each run & z-scored per vertex over the whole recording, matching neither reading \\
\bottomrule
\end{tabular}
\caption{\textbf{CineSync as the paper describes it against the released artefact.} Left: the CineBrain paper and its dataset card~\cite{gao2026cinebrain}. Right: the configuration stored with each released checkpoint~\cite{cinesync_weights_m8}, the released code and data (\cref{sec:supp-cbsetup,sec:supp-cinesync,sec:supp-mechanism}).}
\label{tab:recipe}
\end{table*}

\paragraph{A fixed training clip reaches the published scores.}
A fixed training clip scores 0.969 on video 2-way and 0.535 on video 50-way, against 0.926 and 0.336 published for \CSstar{} (\cref{tab:literaturecb}). A random clip matches CineSync on both video metrics, and all ten published rows are below the mean training distribution on the four $N$-way metrics (\cref{sec:supp-literature}).

\begin{figure*}[t]
\centering
\newcommand{\cbfr}[1]{\raisebox{-0.5\height}{\includegraphics[width=0.79\textwidth]{fig/frames_#1.jpg}}}
\setlength{\tabcolsep}{0pt}
\begin{tabular}{@{}r@{\hspace{6pt}}l@{}}
 & \parbox{0.79\textwidth}{\centering\footnotesize\makebox[0.1317\textwidth]{Clip 1}\makebox[0.1317\textwidth]{Clip 2}\makebox[0.1317\textwidth]{Clip 3}\makebox[0.1317\textwidth]{Clip 4}\makebox[0.1317\textwidth]{Clip 5}\makebox[0.1317\textwidth]{Clip 6}} \\[2pt]
\footnotesize\textbf{Viewed clip} & \cbfr{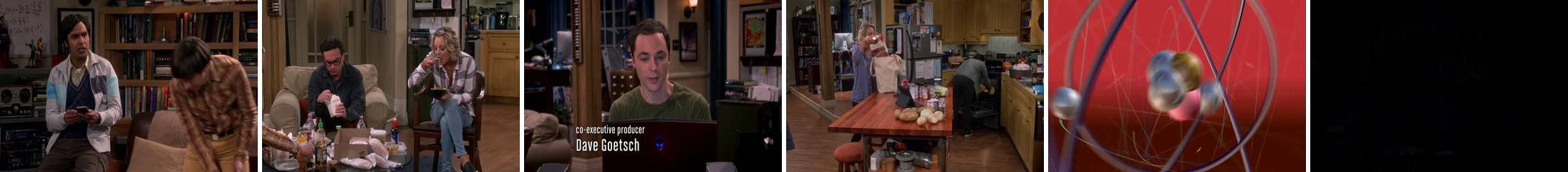} \\[2pt]
\footnotesize\textbf{\CSstar{}, real brain input} & \cbfr{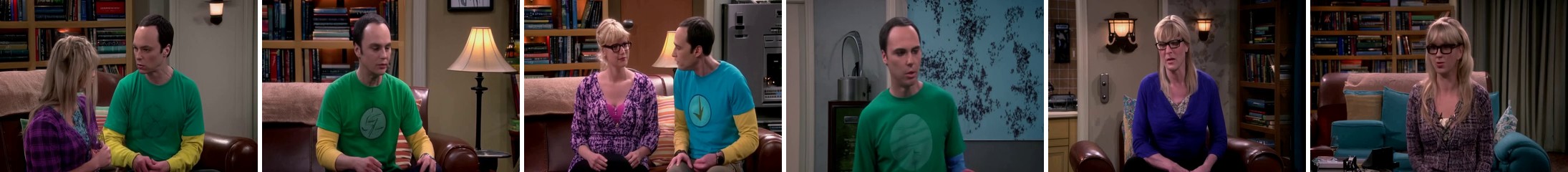} \\[2pt]
\footnotesize\textbf{\CSstar{}, input set to zero} & \cbfr{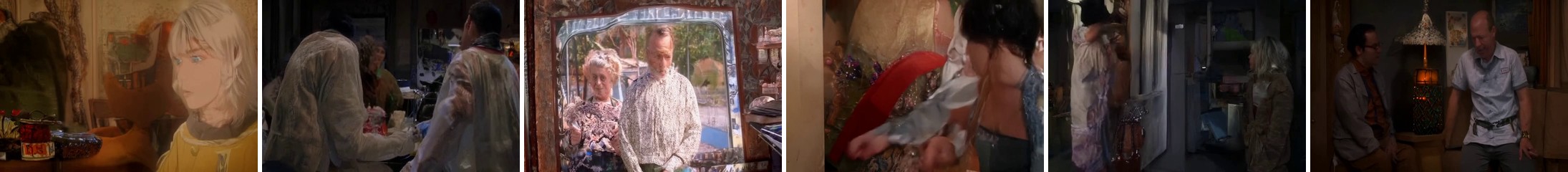} \\[2pt]
\footnotesize\textbf{Fixed training clip} & \cbfr{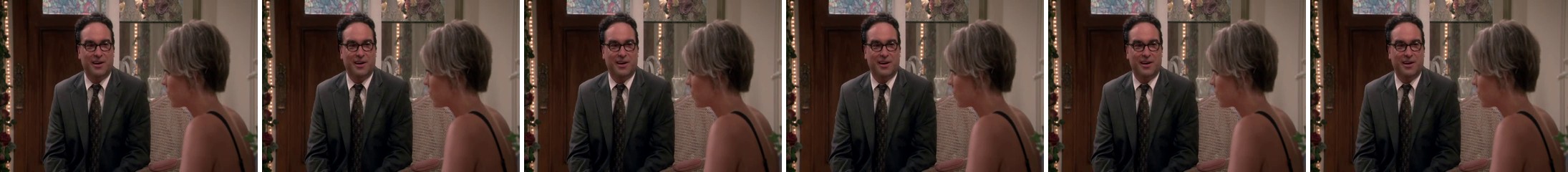} \\
\end{tabular}
\caption{\textbf{The released \CSstar{} outputs look like the show, with the real brain input and with the input set to zero.} Frame 17 of 33 of six subject-2 test clips, the first six by index of the 20 that have a zero-input sample, not chosen by appearance. The viewed frame of clip 6 is nearly black in the source video. The zero-input output uses the same seed. The fixed training clip uses no brain data and is the same for every clip.}
\label{fig:cbframes}
\end{figure*}
\paragraph{No measurable brain gain.}
\Cref{tab:stage2full} gives the brain gain of the released \CSstar{}, the score under the real pairing minus the shuffled pairing. Pooled over the 1{,}078 outputs, the gain on video 2-way is $+0.001$ with $[-0.005, +0.008]$, and all eighteen test intervals include zero. \Cref{fig:cbframes} shows example frames. The pooled outputs would reveal a gain of 5\% to 17\% of the gain ceiling with 80\% power (\cref{sec:supp-power}).

\pintab{5}
\begin{table*}[t]
\centering
\footnotesize\renewcommand{\arraystretch}{1.25}
\setlength{\tabcolsep}{6pt}
\begin{tabular}{lcccc}
\toprule
Brain gain $\gain$ [95\% CI] & S2 test, 538 & S3 test, 540 & Pooled, 1{,}078 & S2 train, 50 \\
\midrule
Video 2-way & $+0.001$ \ci{-0.008}{+0.010} & $+0.002$ \ci{-0.008}{+0.010} & $+0.001$ \ci{-0.005}{+0.008} & $-0.007$ \ci{-0.035}{+0.020} \\
Video 50-way & $-0.006$ \ci{-0.042}{+0.030} & $-0.008$ \ci{-0.037}{+0.022} & $-0.007$ \ci{-0.030}{+0.016} & $-0.005$ \ci{-0.096}{+0.093} \\
Frame 2-way & $+0.003$ \ci{-0.013}{+0.018} & $+0.001$ \ci{-0.006}{+0.008} & $+0.002$ \ci{-0.007}{+0.010} & $+0.003$ \ci{-0.011}{+0.016} \\
Frame 50-way & $+0.006$ \ci{-0.032}{+0.044} & $-0.001$ \ci{-0.026}{+0.025} & $+0.002$ \ci{-0.020}{+0.026} & $-0.022$ \ci{-0.076}{+0.035} \\
SSIM & $+0.000$ \ci{-0.007}{+0.007} & $0.000$ \ci{-0.010}{+0.009} & $0.000$ \ci{-0.006}{+0.006} & $+0.005$ \ci{-0.008}{+0.019} \\
PSNR & $+0.00$ \ci{-0.16}{+0.16} & $-0.07$ \ci{-0.19}{+0.05} & $-0.03$ \ci{-0.13}{+0.06} & $-0.04$ \ci{-0.31}{+0.22} \\
\bottomrule
\end{tabular}
\caption{\textbf{The released \CSstar{} checkpoints show no measurable brain gain on any metric.} Brain gain, real minus shuffled pairing, with 95\% intervals over blocks of ten clips (single clips for the 50 training clips). S2 and S3: subjects 2 and 3. Every interval includes zero. One all-black output of subject 2 is left out.}
\label{tab:stage2full}
\end{table*}

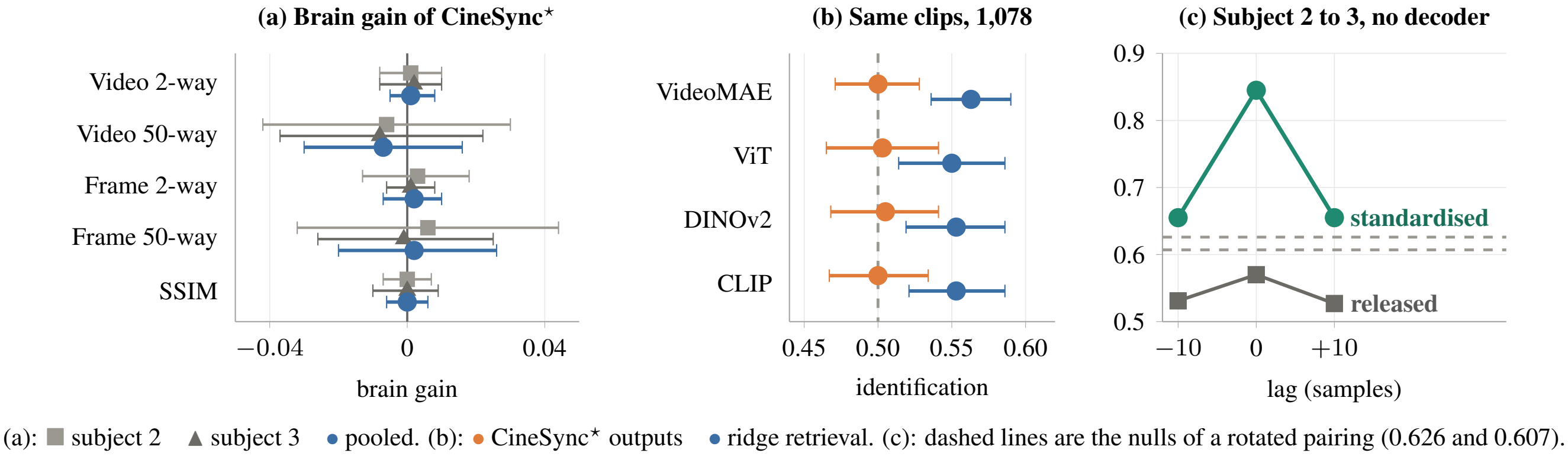
\begin{figure*}[t]
\centering
\begin{tikzpicture}
\pgfplotsset{cax/.style={suppstyle, scale only axis, enlarge x limits=false, enlarge y limits=false, y dir=reverse, ymajorgrids=false, ytick style={draw=none}, height=3.0cm, scaled x ticks=false}}
\begin{axis}[cax, name=a, width=0.22\textwidth, xmin=-0.05, xmax=0.05, xtick={-0.04,0,0.04}, xticklabels={$-0.04$,0,0.04}, xlabel={brain gain}, ymin=0.4, ymax=5.6, ytick={1,...,5}, yticklabels={Video 2-way,Video 50-way,Frame 2-way,Frame 50-way,SSIM}, title={(a) Brain gain of \CSstar{}}]
\draw[black!60, line width=0.7pt] (axis cs:0,0.4) -- (axis cs:0,5.6);
\addplot[vgrey, supp dot, /tikz/mark=square*, /tikz/mark size=2pt, error bar style={line width=0.8pt}] coordinates {(0.001,0.78) += (0.009,0) -= (0.009,0) (-0.006,1.78) += (0.036,0) -= (0.036,0) (0.003,2.78) += (0.015,0) -= (0.016,0) (0.006,3.78) += (0.038,0) -= (0.038,0) (0.000,4.78) += (0.007,0) -= (0.007,0)};
\addplot[vgrey!70!black, supp dot, /tikz/mark=triangle*, /tikz/mark size=2.4pt, error bar style={line width=0.8pt}] coordinates {(0.002,1.00) += (0.008,0) -= (0.010,0) (-0.008,2.00) += (0.030,0) -= (0.029,0) (0.001,3.00) += (0.007,0) -= (0.007,0) (-0.001,4.00) += (0.026,0) -= (0.025,0) (-0.000,5.00) += (0.009,0) -= (0.010,0)};
\addplot[vblue, supp dot, /tikz/mark=*, /tikz/mark size=2.6pt] coordinates {(0.001,1.22) += (0.007,0) -= (0.006,0) (-0.007,2.22) += (0.023,0) -= (0.023,0) (0.002,3.22) += (0.008,0) -= (0.009,0) (0.002,4.22) += (0.024,0) -= (0.022,0) (-0.000,5.22) += (0.006,0) -= (0.006,0)};
\end{axis}
\begin{axis}[cax, name=b, at={(a.east)}, anchor=west, xshift=2.35cm, width=0.17\textwidth, xmin=0.44, xmax=0.62, xtick={0.45,0.5,0.55,0.6}, xticklabels={0.45,0.50,0.55,0.60}, xlabel={identification}, ymin=0.4, ymax=4.6, ytick={1,...,4}, yticklabels={VideoMAE,ViT,DINOv2,CLIP}, title={(b) Same clips, 1{,}078}]
\draw[vgrey, dashed, line width=0.9pt] (axis cs:0.5,0.4) -- (axis cs:0.5,4.6);
\addplot[vorange, supp dot, /tikz/mark=*, /tikz/mark size=2.6pt] coordinates {(0.500,0.88) += (0.028,0) -= (0.029,0) (0.503,1.88) += (0.038,0) -= (0.038,0) (0.505,2.88) += (0.036,0) -= (0.037,0) (0.500,3.88) += (0.034,0) -= (0.033,0)};
\addplot[vblue, supp dot, /tikz/mark=*, /tikz/mark size=2.6pt] coordinates {(0.563,1.12) += (0.027,0) -= (0.027,0) (0.550,2.12) += (0.036,0) -= (0.036,0) (0.553,3.12) += (0.033,0) -= (0.034,0) (0.553,4.12) += (0.033,0) -= (0.032,0)};
\end{axis}
\begin{axis}[cax, name=c, at={(b.east)}, anchor=west, xshift=1.2cm, width=0.22\textwidth, y dir=normal, xmin=-12, xmax=32, xtick={-10,0,10}, xticklabels={$-10$,0,$+10$}, xlabel={lag (samples)}, ymin=0.5, ymax=0.9, ytick={0.5,0.6,0.7,0.8,0.9}, yticklabels={0.5,0.6,0.7,0.8,0.9}, ymajorgrids=true, ytick style={draw=gray!70}, title={(c) Subject 2 to 3, no decoder}]
\draw[vgrey, dashed, line width=0.9pt] (axis cs:-12,0.626) -- (axis cs:32,0.626);
\draw[vgrey, dashed, line width=0.9pt] (axis cs:-12,0.607) -- (axis cs:32,0.607);
\addplot[vgreen, mark=*, mark size=2.4pt, line width=1.3pt] coordinates {(-10,0.655) (0,0.845) (10,0.655)};
\addplot[vgrey!70!black, mark=square*, mark size=2.2pt, line width=1.1pt] coordinates {(-10,0.531) (0,0.570) (10,0.527)};
\node[font=\footnotesize\bfseries, text=vgreen!80!black, anchor=west, inner sep=2pt] at (axis cs:11.2,0.655) {standardised};
\node[font=\footnotesize\bfseries, text=black!65, anchor=west, inner sep=2pt] at (axis cs:11.2,0.527) {released};
\end{axis}
\end{tikzpicture}

\vspace{1pt}
{\footnotesize (a): \textcolor{vgrey}{$\blacksquare$} subject 2\quad \textcolor{vgrey!70!black}{$\blacktriangle$} subject 3\quad \textcolor{vblue}{$\bullet$} pooled. (b): \textcolor{vorange}{$\bullet$} \CSstar{} outputs\quad \textcolor{vblue}{$\bullet$} ridge retrieval. (c): dashed lines are the nulls of a rotated pairing (0.626 and 0.607).\par}
\caption{\textbf{On CineBrain the released \CSstar{} has no brain gain and its outputs are at chance, while ridge retrieval on the same clips is above chance and the standardised fMRI carries signal across subjects.} (a) Tab.~\ref{tab:stage2full}, 95\% intervals over blocks of ten clips. (b) Tab.~\ref{tab:csident}, pooled over subjects 2 and 3, chance 0.5 dashed. (c) Tab.~\ref{tab:cbxsub}: identification of a Season 7 clip from subject 2's fMRI to subject 3's, by the lag between them, with each vertex standardised within its run or as released.}
\label{fig:cbcontrols}
\end{figure*}

\paragraph{Identification of the outputs.}
In four feature spaces, the \CSstar{} outputs identify their own clip at chance, 0.5 (\cref{tab:csident}, \cref{fig:cbcontrols}). Ridge retrieval on the same clips is above them. The pooled differences are $+0.063$, $+0.047$, $+0.048$ and $+0.054$, with block intervals that exclude zero (\cref{tab:csident}).

\pintab{6}
\begin{table*}[t]
\centering
\footnotesize\renewcommand{\arraystretch}{1.25}
\setlength{\tabcolsep}{4pt}
\fitwidth{%
\begin{tabular}{llcccccc}
\toprule
 & Subj. & $n$ & VideoMAE & ViT & DINOv2 & CLIP \\
\midrule
\CSstar{} outputs & 2 & 538 & 0.495 \ci{0.451}{0.539} & 0.503 \ci{0.445}{0.562} & 0.502 \ci{0.446}{0.559} & 0.500 \ci{0.449}{0.551} \\
\CSstar{} outputs & 3 & 540 & 0.505 \ci{0.468}{0.544} & 0.503 \ci{0.457}{0.550} & 0.508 \ci{0.461}{0.553} & 0.499 \ci{0.456}{0.543} \\
\CSstar{} outputs & 2, 3 & 1{,}078 & 0.500 \ci{0.471}{0.528} & 0.503 \ci{0.465}{0.541} & 0.505 \ci{0.468}{0.541} & 0.500 \ci{0.467}{0.534} \\
Ridge retrieval, same clips & 2, 3 & 1{,}078 & 0.563 \ci{0.536}{0.590} & 0.550 \ci{0.514}{0.586} & 0.553 \ci{0.519}{0.586} & 0.553 \ci{0.521}{0.586} \\
Ridge retrieval $-$ \CSstar{} & 2, 3 & 1{,}078 & $+0.063$ \ci{+0.035}{+0.092} & $+0.047$ \ci{+0.015}{+0.079} & $+0.048$ \ci{+0.019}{+0.078} & $+0.054$ \ci{+0.027}{+0.082} \\
\bottomrule
\end{tabular}%
}
\caption{\textbf{The released \CSstar{} outputs are at chance in all four feature spaces, while ridge retrieval on the same clips is above it.} Pairwise identification (chance 0.5) with 95\% intervals over blocks of ten clips. ``2, 3'': both subjects pooled. VideoMAE and ViT leave out the all-black output of subject 2 (538 outputs); DINOv2 and CLIP keep it (539).}
\label{tab:csident}
\end{table*}

\paragraph{What the controls show.}
The released model responds to its brain input but shows no clip-specific alignment (\cref{sec:supp-seed,sec:supp-swap,sec:supp-mechanism,sec:supp-insim,sec:supp-shift}). Four of the six checkpoints were run, subjects 2 and 3 in our pipeline and subjects 3, 4 and 5 in a second one (\cref{sec:supp-second}), and three of the nine metrics cannot tell a right pairing from a wrong one (\cref{sec:supp-blind}).

\subsection{CC2017}
\label{sec:audit-cc}

This section backs two claims of the main paper.
The released CC2017 decoders show a real brain gain, and one fixed training clip with no brain data scores above all of them on raw video 2-way.
The setup is in \cref{sec:supp-cc} and \cref{sec:supp-mindvideo}.

For all seven decoder-subject pairs the real pairing beats the shuffled pairing on every metric, with 95\% intervals above zero (\cref{tab:allci,sec:supp-power}).
The gains are 1.9 to 7.1 times the position-matched floor (\cref{sec:supp-protocol}).
The fixed training clip scores 0.900 in the NEURONS format and 0.891 in the Mind-Animator format, and is the best of the 4{,}320 training clips (\cref{sec:supp-constant}).
The mean training distribution, with no selection, scores 0.925 on video 2-way and 0.853 on frame 2-way, above all 37 published video 2-way values and all 17 published frame 2-way values (\cref{tab:literature}).

\begin{figure*}[t]
\centering
\begin{tikzpicture}
\pgfplotsset{gax/.style={suppstyle, scale only axis, enlarge x limits=false, enlarge y limits=false, y dir=reverse, ymajorgrids=false, ytick style={draw=none}, height=3.0cm, width=0.183\textwidth, ymin=0.4, ymax=7.6, ytick={1,...,7}, yticklabels={},scaled x ticks=false}}
\begin{axis}[gax, name=p0, yticklabels={NEURONS 1,NEURONS 2,NEURONS 3,SemVideo 2,Mind-Animator 1,Mind-Animator 2,Mind-Animator 3}, xmin=0, xmax=0.08, xtick={0,0.04,0.08}, xticklabels={0,0.04,0.08}, xlabel={brain gain}, title={(a) Video 2-way}]
\fill[black!6] (axis cs:0,0.4) rectangle (axis cs:0.08,3.5);\fill[black!6] (axis cs:0,4.5) rectangle (axis cs:0.08,7.6);\draw[vred, line width=1.5pt] (axis cs:0.014,0.4) -- (axis cs:0.014,7.6);\node[vred, font=\scriptsize\bfseries, anchor=south west, rotate=90, inner sep=1.5pt, fill=white, fill opacity=0.8, text opacity=1] at (axis cs:0.014,7.6) {floor 0.014};
\addplot[vorange, supp dot, /tikz/mark size=2.4pt] coordinates {(0.050,1.00) += (0.010,0) -= (0.010,0) (0.062,2.00) += (0.009,0) -= (0.009,0) (0.060,3.00) += (0.009,0) -= (0.009,0) (0.059,4.00) += (0.009,0) -= (0.009,0) (0.031,5.00) += (0.009,0) -= (0.009,0) (0.027,6.00) += (0.010,0) -= (0.009,0) (0.029,7.00) += (0.010,0) -= (0.009,0)};
\end{axis}
\begin{axis}[gax, name=p1, at={(p0.east)}, anchor=west, xshift=0.75cm, xmin=0, xmax=0.2, xtick={0,0.1,0.2}, xticklabels={0,0.1,0.2}, xlabel={brain gain}, title={(b) Video 50-way}]
\fill[black!6] (axis cs:0,0.4) rectangle (axis cs:0.2,3.5);\fill[black!6] (axis cs:0,4.5) rectangle (axis cs:0.2,7.6);\draw[vred, line width=1.5pt] (axis cs:0.022,0.4) -- (axis cs:0.022,7.6);\node[vred, font=\scriptsize\bfseries, anchor=north west, inner sep=1.5pt, fill=white, fill opacity=0.8, text opacity=1] at (axis cs:0.022,0.4) {floor 0.022};
\addplot[vorange, supp dot, /tikz/mark size=2.4pt] coordinates {(0.135,1.00) += (0.020,0) -= (0.019,0) (0.142,2.00) += (0.020,0) -= (0.020,0) (0.156,3.00) += (0.020,0) -= (0.021,0) (0.136,4.00) += (0.019,0) -= (0.019,0) (0.046,5.00) += (0.017,0) -= (0.016,0) (0.053,6.00) += (0.017,0) -= (0.016,0) (0.054,7.00) += (0.016,0) -= (0.015,0)};
\end{axis}
\begin{axis}[gax, name=p2, at={(p1.east)}, anchor=west, xshift=0.75cm, xmin=0, xmax=0.13, xtick={0,0.05,0.1}, xticklabels={0,0.05,0.10}, xlabel={brain gain}, title={(c) Frame 2-way}]
\fill[black!6] (axis cs:0,0.4) rectangle (axis cs:0.13,3.5);\fill[black!6] (axis cs:0,4.5) rectangle (axis cs:0.13,7.6);\draw[vred, line width=1.5pt] (axis cs:0.018,0.4) -- (axis cs:0.018,7.6);\node[vred, font=\scriptsize\bfseries, anchor=north west, inner sep=1.5pt, fill=white, fill opacity=0.8, text opacity=1] at (axis cs:0.018,0.4) {floor 0.018};
\addplot[vorange, supp dot, /tikz/mark size=2.4pt] coordinates {(0.089,1.00) += (0.010,0) -= (0.010,0) (0.096,2.00) += (0.010,0) -= (0.010,0) (0.102,3.00) += (0.010,0) -= (0.009,0) (0.103,4.00) += (0.008,0) -= (0.009,0) (0.058,5.00) += (0.009,0) -= (0.009,0) (0.067,6.00) += (0.009,0) -= (0.008,0) (0.078,7.00) += (0.008,0) -= (0.008,0)};
\end{axis}
\begin{axis}[gax, name=p3, at={(p2.east)}, anchor=west, xshift=0.75cm, xmin=0, xmax=0.18, xtick={0,0.08,0.16}, xticklabels={0,0.08,0.16}, xlabel={brain gain}, title={(d) Frame 50-way}]
\fill[black!6] (axis cs:0,0.4) rectangle (axis cs:0.18,3.5);\fill[black!6] (axis cs:0,4.5) rectangle (axis cs:0.18,7.6);\draw[vred, line width=1.5pt] (axis cs:0.028,0.4) -- (axis cs:0.028,7.6);\node[vred, font=\scriptsize\bfseries, anchor=north west, inner sep=1.5pt, fill=white, fill opacity=0.8, text opacity=1] at (axis cs:0.028,0.4) {floor 0.028};
\addplot[vorange, supp dot, /tikz/mark size=2.4pt] coordinates {(0.123,1.00) += (0.015,0) -= (0.014,0) (0.138,2.00) += (0.016,0) -= (0.016,0) (0.131,3.00) += (0.016,0) -= (0.015,0) (0.140,4.00) += (0.016,0) -= (0.015,0) (0.077,5.00) += (0.013,0) -= (0.014,0) (0.082,6.00) += (0.013,0) -= (0.012,0) (0.077,7.00) += (0.012,0) -= (0.011,0)};
\end{axis}
\end{tikzpicture}

\vspace{1pt}
{\footnotesize \textcolor{vorange}{$\bullet$} brain gain with its 95\% interval \quad \textcolor{vred}{\rule[0.4ex]{1.2em}{1.5pt}} position-matched floor of the measure \quad grey bands: NEURONS and Mind-Animator\par}
\caption{\textbf{All seven decoder-subject pairs have a brain gain above zero and above the floor on every $N$-way metric of CC2017.} Dots are the gains of Tab.~\ref{tab:allci} and bars their 95\% intervals over single test clips. The floors are 0.014, 0.022, 0.018 and 0.028. Over blocks of 30 clips every $N$-way gain also keeps an interval above zero (App.~\ref{sec:supp-power}).}
\label{fig:ccgain}
\end{figure*}
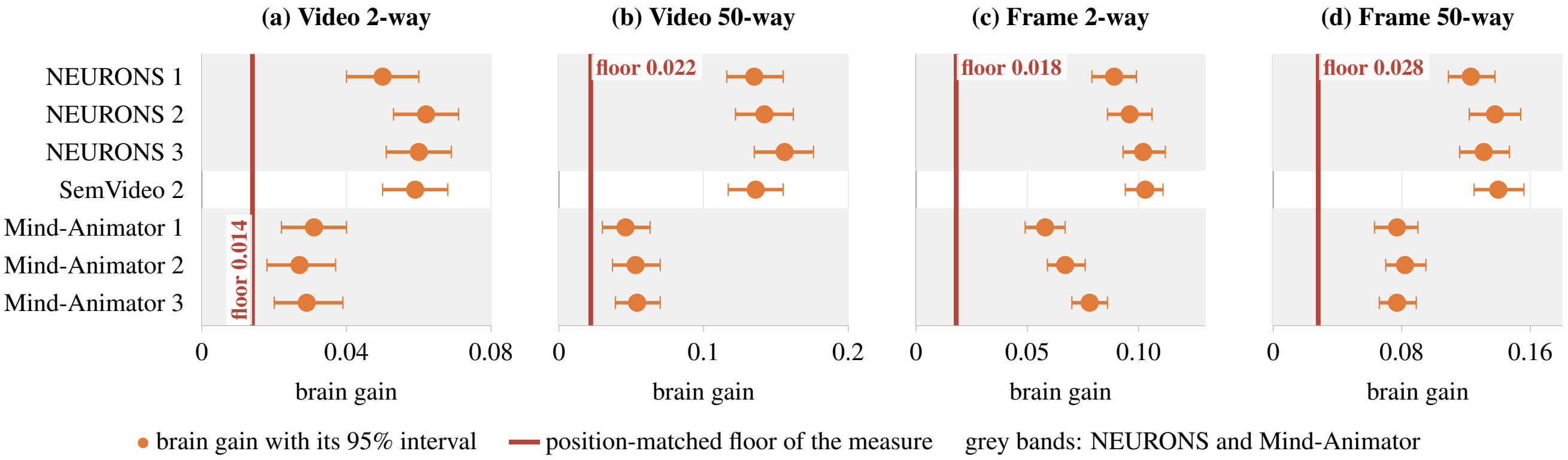%

\subsection{Bits of released decoders and the gain ceiling}
\label{sec:ceiling}

This section backs the main paper's bits of released decoders (\cref{tab:bits} and \cref{sec:supp-bits}). It also gives the largest gain a dataset allows, a descriptive scale for the brain gains and not an information share.
For this ceiling, the ground truth of each clip is the output, scored against its own clip and against partners from other scenes.
\begin{align*}
\gain_{\max} &= \bar s_{\mathrm{own}} - \bar s_{\mathrm{partners}} , \\
\text{share} &= \gain / \gain_{\max} .
\end{align*}
Here $\bar s$ is the mean score of the ground truth against its own clip or its partners, and $\gain$ is the decoder's brain gain.
On video 2-way the ceiling is $+0.177$ on CC2017 and $+0.092$ and $+0.062$ on the two CineBrain subjects, and NEURONS reaches 28\% to 35\% of it.
The released \CSstar{}, pooled over its two subjects, reaches 2\%, $-$1\%, 3\% and 0\% on the four $N$-way metrics.
The 99\% upper ends (13\%, 4\%, 17\%, 5\%) lie below the smallest shares of NEURONS.%

\section{Preserving Brain Information}\label{sec:separation}
This section backs the main paper's claim that a generator trained on brain readouts can lose information that the readouts carry, and that a renderer trained without brain data can keep more. Proofs are in \cref{sec:supp-proofs}, the full test in \cref{sec:supp-septest} and the renderer checks in \cref{sec:supp-seploss}.

\subsection{Why training on readouts can lose information}\label{sec:theory}
This subsection backs the main paper's propositions and the separation hypothesis. Let $x$ be the features of the viewed clip and $d$ a readout, jointly Gaussian with canonical correlations $\rho_i$. The readout keeps the following information.
\begin{equation}
I(x; d) = -\tfrac12 \textstyle\sum_i \log(1 - \rho_i^2).
\label{eq:infod}
\end{equation}

\paragraph{Proposition 1: a posterior sample keeps the squared correlations.}
A generator at its maximum-likelihood optimum, used without guidance, draws a sample $y_s$ from the posterior of $x$ given $d$. Its canonical correlations with $x$ are $\rho_i^2$. For a weak readout it keeps about $\rho^2$ of the information.
\begin{equation}
I(x; y_s) = -\tfrac12 \textstyle\sum_i \log(1 - \rho_i^4) \;\le\; \bigl(\max_i \rho_i^2\bigr)\, I(x; d).
\label{eq:prop1}
\end{equation}

\paragraph{Proposition 1$'$: guidance keeps more.}
Classifier-free guidance~\cite{ho2022classifier} at weight $w$ samples from $p(x \mid d)^{w}\, p(x)^{1-w}$. It keeps the following information, where $c_i$ is the sample's correlation with the $i$th canonical coordinate of $x$ (\cref{sec:supp-proofs}).
\begin{equation}
I(x; y_w) = -\tfrac12 \textstyle\sum_i \log(1 - c_i^2).
\label{eq:prop1g}
\end{equation}
At weight 6, the guidance scale of our renderers, a coordinate keeps 40\% of its information at a squared correlation of 0.02 and 72\% at 0.1 (\cref{tab:theorynumg}).

\paragraph{Proposition 2: realism need not cost information.}
If every canonical correlation is positive, the optimal-transport map of the posterior mean onto the distribution of $x$ keeps all of $I(x; d)$. No function of $d$ keeps more~\cite{blau2018perception,freirich2021theory}.

\paragraph{Proposition 3: a weak condition is a small part of the denoising loss.}
A condition with correlation $\rho$ removes the following share of the noise-prediction loss. Here $a$ and $b$ are the signal and noise scales of one coordinate.
\begin{equation}
\frac{b^2 \rho^2}{1 - a^2 \rho^2}
\label{eq:prop3}
\end{equation}
For Stable Diffusion~1.5~\cite{rombach2022ldm} this share, averaged over the noise levels, is about one third of $\rho^2$.

\paragraph{The separation hypothesis.}
For our SigLIP~2~\cite{tschannen2025siglip2} readouts a posterior sample keeps 18\% to 30\% of the readout's information and a guided sample 70\% to 81\% (\cref{tab:theorynumg}). The account gives the direction of the losses, not their size. It suggests rendering an estimate of the stimulus representation with a generator trained without brain data~\cite{kamitani2025visual}.

\subsection{A controlled test}\label{sec:septest}
This subsection backs the main paper's controlled test, in which a renderer trained only on clean embeddings carries more of a readout's information than the same renderer trained from scratch on readouts.
The \emph{clean fine-tune} controls for fine-tuning as such. The \emph{readout fine-tune} is how a brain-conditioned generator is trained. The \emph{from-scratch} arm is the closest analogue of end-to-end training. The \emph{posterior sample} gives the separated renderer the readout plus a residual. Each arm renders one frame per clip from noise and one by SDEdit~\cite{meng2022sdedit} from the nearest training frame, scored in identification bits (\cref{sec:bits}).

\pintab{9}
\begin{table*}[t]
\centering
\footnotesize
\setlength{\tabcolsep}{3.4pt}
\begin{tabular}{lcccc}
\toprule
 & \multicolumn{2}{c}{From noise} & \multicolumn{2}{c}{From the nearest training frame} \\
\cmidrule(lr){2-3}\cmidrule(lr){4-5}
Renderer (test, first run) & DINOv2 & CLIP & DINOv2 & CLIP \\
\midrule
Separated & 0.508 & 0.592 & 0.559 & 0.556 \\
Separated, clean fine-tune & 0.543 & 0.624 & 0.585 & 0.553 \\
Readout fine-tune & 0.426 & 0.545 & 0.532 & 0.546 \\
Trained from scratch & 0.311 & 0.385 & 0.488 & 0.492 \\
Posterior sample, calibrated & 0.051 & 0.037 & 0.370 & 0.348 \\
\midrule
Clean fine-tune $-$ separated & $+0.035$ \ci{-0.017}{+0.087} & $+0.032$ \ci{-0.010}{+0.076} & $+0.026$ \ci{-0.000}{+0.053} & $-0.003$ \ci{-0.025}{+0.019} \\
Readout fine-tune $-$ separated & $-0.082$ \ci{-0.163}{+0.002} & $-0.047$ \ci{-0.134}{+0.039} & $-0.027$ \ci{-0.062}{+0.004} & $-0.011$ \ci{-0.048}{+0.027} \\
Readout fine-tune $-$ clean fine-tune & $-0.117$ \ci{-0.208}{-0.028} & $-0.079$ \ci{-0.184}{+0.026} & $-0.053$ \ci{-0.098}{-0.012} & $-0.008$ \ci{-0.050}{+0.034} \\
From scratch $-$ separated & $-0.197$ \ci{-0.281}{-0.117} & $-0.206$ \ci{-0.318}{-0.102} & $-0.071$ \ci{-0.120}{-0.017} & $-0.064$ \ci{-0.118}{-0.016} \\
Posterior sample $-$ separated & $-0.456$ \ci{-0.553}{-0.362} & $-0.554$ \ci{-0.656}{-0.451} & $-0.189$ \ci{-0.258}{-0.120} & $-0.208$ \ci{-0.297}{-0.122} \\
\bottomrule
\end{tabular}
\caption{\textbf{Controlled test of the separation hypothesis on CC2017.} Bits of single rendered frames in DINOv2 (primary) and CLIP space, pooled over three subjects, from noise and by SDEdit at strength 0.6 from the nearest training frame. All arms use the same frozen Stable Diffusion 1.5, adapter architecture, SigLIP~2 readouts, seeds and guidance scale 6 against their own unconditional tokens. Adapters are fitted on all training clips (first run) and scored once on every second test clip (600 per subject). Brackets are 99\% bootstrap intervals over blocks of 30 clips shared by the three subjects.}
\label{tab:septest}
\end{table*}

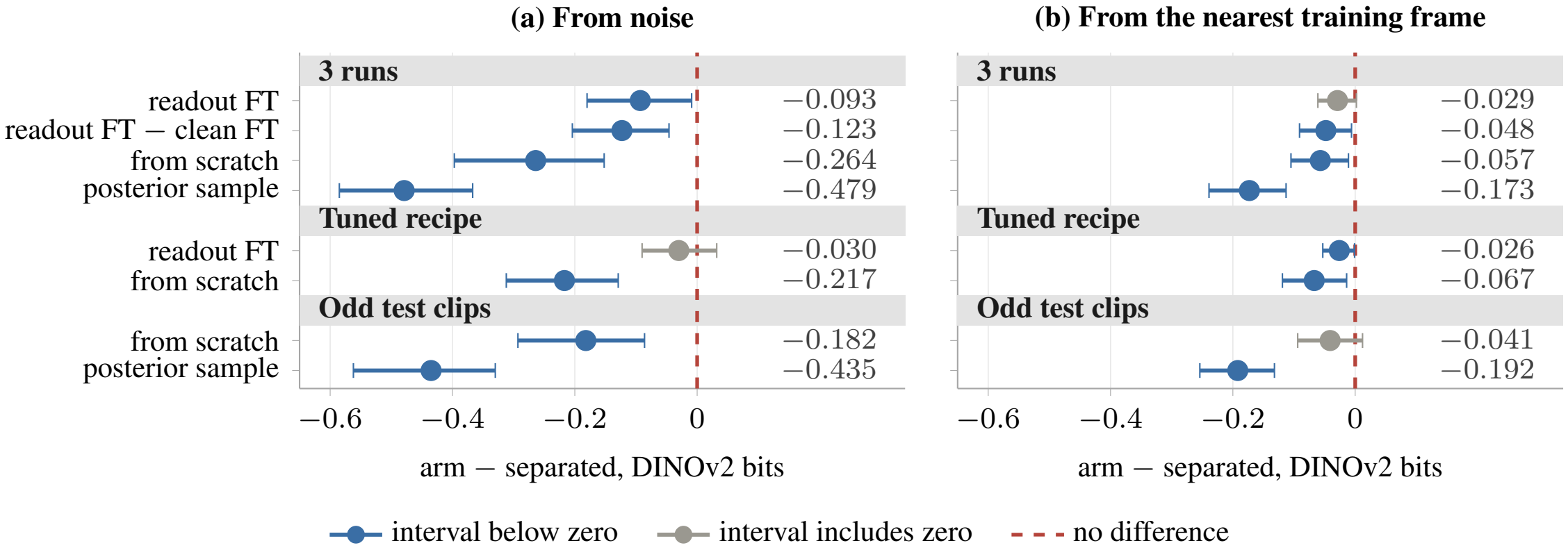
\begin{figure*}[t]
\centering
\begin{tikzpicture}
\gdef\fwdot#1#2#3#4#5{\addplot[color=#1, mark options={fill=#1, draw=#1}, supp dot] coordinates {(#2,#3) += (#4,0) -= (#5,0)}^^3b \node[anchor=west, font=\footnotesize, text=black!75, inner sep=1pt] at (axis cs:0.13,#3) {$#2$}^^3b}
\gdef\fwhead#1#2{\fill[gray!22] (axis cs:-0.65,#1-0.5) rectangle (axis cs:0.34,#1+0.5); \node[anchor=west, font=\footnotesize\bfseries, text=black!90] at (axis cs:-0.64,#1) {#2}^^3b}
\begin{groupplot}[suppstyle, scale only axis, group style={group size=2 by 1, horizontal sep=0.5cm, yticklabels at=edge left}, width=0.33\textwidth, height=3.2cm, xmin=-0.65, xmax=0.34, ymin=0.4, ymax=11.6, enlarge x limits=0, enlarge y limits=0, xlabel={arm $-$ separated, DINOv2 bits}, ytick={10,9,8,7,5,4,2,1}, yticklabels={{readout FT},{readout FT $-$ clean FT},{from scratch},{posterior sample},{readout FT},{from scratch},{from scratch},{posterior sample}}, xtick={-0.6,-0.4,-0.2,0}, ymajorgrids=false, tick label style={font=\footnotesize}, label style={font=\footnotesize}, title style={font=\footnotesize\bfseries, yshift=-2pt}]
\nextgroupplot[title={(a) From noise}]
\fwhead{11}{3 runs}\fwhead{6}{Tuned recipe}\fwhead{3}{Odd test clips}
\draw[vred, dashed, line width=1pt] (axis cs:0,0.4) -- (axis cs:0,11.6);
\fwdot{vblue}{-0.093}{10}{0.084}{0.087}
\fwdot{vblue}{-0.123}{9}{0.077}{0.081}
\fwdot{vblue}{-0.264}{8}{0.112}{0.133}
\fwdot{vblue}{-0.479}{7}{0.112}{0.106}
\fwdot{vgrey}{-0.030}{5}{0.062}{0.060}
\fwdot{vblue}{-0.217}{4}{0.088}{0.095}
\fwdot{vblue}{-0.182}{2}{0.096}{0.111}
\fwdot{vblue}{-0.435}{1}{0.105}{0.127}
\nextgroupplot[title={(b) From the nearest training frame}]
\fwhead{11}{3 runs}\fwhead{6}{Tuned recipe}\fwhead{3}{Odd test clips}
\draw[vred, dashed, line width=1pt] (axis cs:0,0.4) -- (axis cs:0,11.6);
\fwdot{vgrey}{-0.029}{10}{0.031}{0.032}
\fwdot{vblue}{-0.048}{9}{0.042}{0.043}
\fwdot{vblue}{-0.057}{8}{0.046}{0.048}
\fwdot{vblue}{-0.173}{7}{0.060}{0.066}
\fwdot{vblue}{-0.026}{5}{0.025}{0.027}
\fwdot{vblue}{-0.067}{4}{0.053}{0.052}
\fwdot{vgrey}{-0.041}{2}{0.053}{0.053}
\fwdot{vblue}{-0.192}{1}{0.060}{0.062}
\end{groupplot}
\end{tikzpicture}\\[3pt]
{\footnotesize\tikz[baseline=-0.5ex]{\draw[vblue, line width=1.1pt] (-0.25,0) -- (0.25,0); \fill[vblue] (0,0) circle (2.4pt);} interval below zero \quad \tikz[baseline=-0.5ex]{\draw[vgrey, line width=1.1pt] (-0.25,0) -- (0.25,0); \fill[vgrey] (0,0) circle (2.4pt);} interval includes zero \quad \tikz[baseline=-0.5ex]\draw[vred, dashed, line width=1pt] (0,0) -- (0.5,0); no difference\par}
\caption{\textbf{The from-scratch arm and the posterior sample carry fewer DINOv2 bits than the separated renderer, and the readout fine-tune does not beat it.} Differences in DINOv2 bits with 99\% intervals. Blue: the interval is below zero. Grey: it includes zero. Three-run rows are means over three training runs, tuned rows use the recipe tuned on validation clips, and odd-clip rows are the confirmation on test clips that no choice used. FT: fine-tune.}
\label{fig:w4forest}
\end{figure*}

\paragraph{Results.}
Over three training runs the from-scratch arm carries fewer DINOv2 bits than the separated renderer in both modes. A recipe tuned on validation clips gives the same result, so the three claims about this arm hold.
The posterior sample is below the separated renderer in both modes, and both losses are confirmed on the odd test clips (\cref{fig:w4forest}, values at the dots).
CLIP agrees, and the readout fine-tune is below its clean fine-tuning control.

\subsection{Pooling brains and decoding a start image}\label{sec:sepallows}
This section gives the results on pooling readouts and on a start image decoded from fMRI (\cref{sec:supp-seppool,sec:supp-layout}).
The three CC2017 subjects saw the same clips, so their SigLIP~2 readouts can be averaged before rendering.
On test clips, under claims fixed before the renders existed, the renders of the average beat the mean of the three single-subject renders in DINOv2 bits. The gain is $+0.178$ $[+0.086, +0.274]$ from noise and $+0.103$ $[+0.009, +0.209]$ from the nearest training frame (99\%).
A start image that a linear kernel ridge regression decodes from fMRI adds $+0.305$ $[+0.238, +0.373]$ pixel bits (the bits of \cref{eq:bits} computed on the $32 \times 32 \times 3$ pixels of a frame) to the nearest training frame. Averaging the decoded layouts of the three subjects adds $+0.137$ $[+0.093, +0.178]$ pixel bits and $+0.220$ $[+0.090, +0.374]$ DINOv2 bits.

\subsection{The separated renderer on CineBrain}\label{sec:sepcb}
This section gives the separated renderer's results on CineBrain (details in \cref{sec:supp-sepcb}).
At the documented pairing, the single frames of the separated renderer carry 0.020 $[-0.024, +0.064]$ DINOv2 bits, an interval that includes zero, and 0.070 $[+0.019, +0.120]$ CLIP bits, and $+0.065$ $[+0.015, +0.115]$ DINOv2 bits more than \CSstar{}. The videos of the nearest-clip edit (\cref{sec:sepvideo}) carry $+0.010$ $[-0.035, +0.057]$ DINOv2 bits, in line with the null of the released \CSstar{} ($-0.045$ and $-0.038$).
At the lags where ridge retrieval identifies training clips best (\cref{sec:supp-lag}), the single frames carry clip information in both spaces, $+0.074$ DINOv2 and $+0.098$ CLIP bits.

\subsection{A separated video decoder}\label{sec:sepvideo}
This section backs the main paper's claim that a separated video decoder carries more DINOv2 bits than NEURONS (main paper, Sec.~5). Apps.~P and~Q have the details, and \cref{tab:ledger} lists every claim.

\begin{figure*}[!t]
\centering
\begin{minipage}[c]{0.42\textwidth}\centering
\resizebox{\linewidth}{!}{%
\begin{tikzpicture}[wbox/.style={draw=black!45,rounded corners=1.5pt,fill=vblue!9,font=\footnotesize,align=center,inner sep=2.5pt,minimum height=0.9cm,text width=2.1cm},wboxg/.style={wbox,fill=vgrey!18},wboxo/.style={wbox,fill=vblue!28},warr/.style={-{Stealth[length=4pt]},thick,black!60}]
\node[wbox] (f) at (0,0.8) {fMRI of one subject};
\node[wbox] (r) at (2.8,0.8) {Ridge readout (SigLIP~2)};
\node[wboxg] (nn) at (5.6,0.8) {Nearest training clip, 16 frames};
\node[wbox] (ad) at (2.8,-0.8) {Adapter, 8 tokens, no brain data};
\node[wboxg] (g) at (5.6,-0.8) {Frozen Stable Diffusion~1.5 with AnimateDiff};
\node[wboxo] (v) at (8.4,-0.8) {Video, six scored frames};
\draw[warr] (f)--(r);\draw[warr] (r)--(nn);\draw[warr] (r)--(ad);
\draw[warr] (nn)--(g);\draw[warr] (ad)--(g);\draw[warr] (g)--(v);
\end{tikzpicture}}\\[2pt]{\footnotesize (a) The nearest-clip edit, strength 0.8}
\end{minipage}\hfill
\begin{minipage}[c]{0.56\textwidth}\centering
\begin{tikzpicture}
\begin{axis}[w5row,width=5.4cm,height=3.3cm,xlabel={DINOv2 bits, test clips},xmin=0,xmax=0.82,ytick={1,2,3,4,5,6},
  yticklabels={Nearest-clip edit,Fused retrieved clip,Retrieve-then-generate,Training clip it edits,NEURONS,Mind-Animator},ymin=0.4,ymax=6.6,xtick={0,0.2,0.4,0.6}]
\addplot[xbar,bar width=7pt,fill=vblue,draw=none] coordinates {(0.628,1)};
\node[w5v,font=\footnotesize\bfseries] at (axis cs:0.628,1) {0.628};
\addplot[xbar,bar width=7pt,fill=vblue!28,draw=none] coordinates {(0.476,2)};
\node[w5v] at (axis cs:0.476,2) {0.476};
\addplot[xbar,bar width=7pt,fill=vblue!28,draw=none] coordinates {(0.475,3)};
\node[w5v] at (axis cs:0.475,3) {0.475};
\addplot[xbar,bar width=7pt,fill=vblue!28,draw=none] coordinates {(0.470,4)};
\node[w5v] at (axis cs:0.470,4) {0.470};
\addplot[xbar,bar width=7pt,fill=vorange,draw=none] coordinates {(0.449,5)};
\node[w5v] at (axis cs:0.449,5) {0.449};
\addplot[xbar,bar width=7pt,fill=vorange,draw=none] coordinates {(0.095,6)};
\node[w5v] at (axis cs:0.095,6) {0.095};
\end{axis}
\end{tikzpicture}\\[-2pt]{\footnotesize (b) Bits on every second test clip: \textcolor{vblue}{$\blacksquare$} ours, \textcolor{vblue!35}{$\blacksquare$} references built from the same readouts, \textcolor{vorange}{$\blacksquare$} released decoders}
\end{minipage}
\caption{\textbf{The nearest-clip edit carries more DINOv2 bits than NEURONS, Mind-Animator and the references built from the same readouts.} (a) The adapter is trained on clean embeddings of training frames, and the generator is trained without brain data. (b) Values and intervals are in Tab.~\ref{tab:sepvideotest}. The fused retrieved clip is the training clip that the linear decoder of \cref{sec:ridge} retrieves, 0.476 DINOv2 bits on the same clips.}
\label{fig:w5-pipe}
\end{figure*}
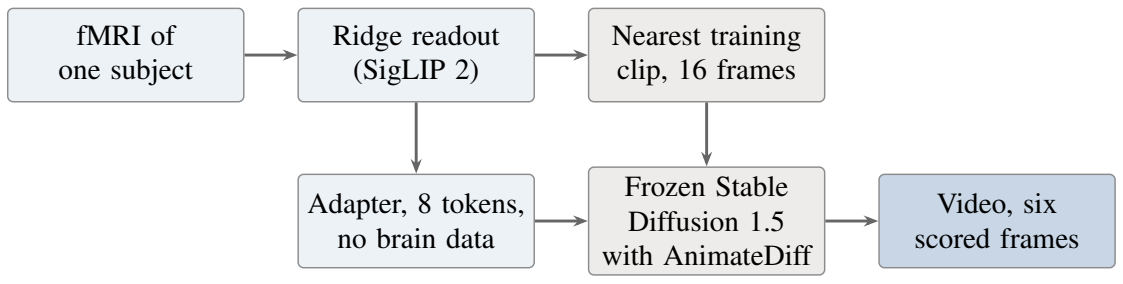

The \emph{nearest-clip edit} renders a readout through the adapter of \cref{fig:w5-pipe}a and the frozen generator of \cref{sec:generation}, Stable Diffusion 1.5 with AnimateDiff~\cite{guo2024animatediff}, which edits the nearest clip. DINOv2 bits on validation clips chose strength 0.8 over 0.6, and no choice used CLIP ViT-L/14, ResNet-18 or any other held-out space. Its three claims were fixed for the first seed before any test video existed (tier B, \cref{tab:sepvideotest}).
\emph{Claim 1, about content, holds}: 0.628 DINOv2 bits against 0.449 for NEURONS, $+0.178$ $[+0.075, +0.283]$ (99\%), positive for each subject.
\emph{Claim 3 holds}: $+0.153$ $[+0.079, +0.231]$ over retrieve-then-generate, whose generator is also trained without brain data (95\%).
\emph{Claim 2, about motion, does not hold}: 0.029 matched-motion bits, below the 0.116 required (a quarter of the linear readout's 0.465), though $+0.060$ $[+0.013, +0.111]$ above NEURONS. Matched-motion bits are those of a 29-dimensional optical-flow descriptor of the six scored frames among the clip and the 30 other-scene test clips most alike in true content (App.~P).

\pintab{10}
\begin{table*}[!t]
\centering
\scriptsize
\setlength{\tabcolsep}{3.5pt}
\fitwidth{%
\begin{tabular}{lcccc}
\toprule
Test videos, 600 clips per subject & DINOv2, subjects 1 / 2 / 3 & DINOv2, mean & CLIP & Matched motion \\
\midrule
Nearest-clip edit (primary) & 0.560 / 0.700 / 0.623 & 0.628 & 0.541 & 0.029 \\
NEURONS & 0.371 / 0.519 / 0.459 & 0.449 & 0.476 & $-0.031$ \\
Mind-Animator & 0.058 / 0.122 / 0.107 & 0.095 & 0.042 & -- \\
SemVideo (subject 2 only) & -- / 0.449 / -- & 0.449 & 0.443 & -- \\
Retrieve-then-generate videos, three seeds & 0.422 / 0.542 / 0.461 & 0.475 & 0.518 & 0.004 \\
Training clip that the nearest-clip edit edits & 0.423 / 0.540 / 0.446 & 0.470 & 0.593 & 0.035 \\
\midrule
\multicolumn{5}{l}{\emph{Nearest-clip edit minus the row, with pre-specified claims 1 to 3}} \\
NEURONS: claim 1 holds, claim 2 does not (99\%) & $+0.189$ / $+0.182$ / $+0.164$ & $+0.178$ \ci{+0.075}{+0.283} & $+0.065$ \ci{-0.050}{+0.178} & $+0.060$ \ci{+0.013}{+0.111} \\
Retrieve-then-generate: claim 3 holds (95\%) & $+0.138$ / $+0.158$ / $+0.162$ & $+0.153$ \ci{+0.079}{+0.231} & $+0.023$ \ci{-0.054}{+0.100} & $+0.025$ \ci{+0.009}{+0.041} \\
\multicolumn{5}{l}{\emph{Nearest-clip edit minus the row, by a rule fixed before these bits existed (99\%)}} \\
Mind-Animator & $+0.502$ / $+0.578$ / $+0.516$ & $+0.532$ \ci{+0.395}{+0.675} & $+0.499$ \ci{+0.370}{+0.643} & -- \\
SemVideo (subject 2 only) & -- / $+0.251$ / -- & $+0.251$ \ci{+0.082}{+0.427} & $+0.169$ \ci{+0.005}{+0.349} & -- \\
\multicolumn{5}{l}{\emph{Descriptive, the training clip that the edit edits (99\%)}} \\
Training clip minus NEURONS & -- & $+0.020$ \ci{-0.069}{+0.107} & -- & -- \\
Nearest-clip edit minus training clip & -- & $+0.158$ \ci{+0.065}{+0.250} & $-0.052$ \ci{-0.135}{+0.032} & -- \\
\bottomrule
\end{tabular}%
}
\caption{\textbf{The separated video decoder on test clips.} Identification bits of the nearest-clip edit and the references on every second test clip (600 per subject, each video from one subject's readout). Candidates are the clip and all test clips of other scenes, so these bits differ from those in \cref{tab:bits}. Brackets are bootstrap intervals over blocks of 30 clips shared by the three subjects.}
\label{tab:sepvideotest}
\end{table*}

On the odd test clips, a confirmation fixed in advance holds for claim 1, $+0.261$ $[+0.142, +0.377]$, and the DINOv2 part of claim 3, $+0.158$ $[+0.087, +0.231]$ (99\%, \cref{tab:ledger}). No decoder was rendered on these clips and no setting was chosen on them. Claim 1 is a difference of identification bounds in DINOv2, the space that chose the decoder's strength (\cref{sec:bits}).
With the fixed critic the lead is not detected in CLIP ViT-B/32, CLIP ViT-L/14 or ResNet-18. A learned critic detects it in both CLIP spaces, and a confirmation fixed in advance predicted and found it in CLIP ViT-L/14 and not in ResNet-18 (\cref{tab:t1sens}). The lead therefore does not meet recommendation~(4) of the main paper's Sec.~6.
The edit starts from a retrieved training clip~\cite{nishimoto2011reconstructing}, and adds $+0.158$ $[+0.065, +0.250]$ DINOv2 bits to it (99\%, descriptive).%

\section{Linear Reference Decoders}\label{sec:decoder}

This section backs the main paper's use of a linear decoder as a reference point for the audit.
Each part of it is known~\cite{nishimoto2011reconstructing,takagi2023high,ozcelik2023natural}.

\subsection{Linear decoding and retrieval}\label{sec:ridge}

GLANCE retrieves heard sentences from stereo-EEG recorded during movie viewing~\cite{asadi2026glance}. Here, we use fMRI to retrieve video clips.

This part backs three claims. Linear retrieval has a brain gain on CC2017. It exceeds the position-matched floor for CineBrain subjects 3 and 5. It passes the rule fixed in advance for each of four Friends subjects (\cref{sec:supp-ccridge,sec:supp-ridge}).

\textbf{CC2017.}
The brain gain of the retrieved clips is $+0.068$ to $+0.081$ on video 2-way and $+0.174$ to $+0.206$ on video 50-way.
Pooled over subjects, it exceeds the gain of NEURONS on all four metrics by $+0.019$ to $+0.046$ (\cref{sec:supp-power}).

\textbf{CineBrain.}
The readout identifies the viewed clip at 0.581 for subject 2 and 0.613 for subject 3 against 0.5, above all 231 circular shifts (\cref{sec:supp-ridge}).
Subject 3 exceeds the position-matched floor of \cref{sec:gaindef} on five of six measures, with rotation $p$-values of 0.002 to 0.013 (\cref{tab:floorapply}).
The second pipeline's decoder on subjects 3, 4 and 5 averaged finds an identification gain of $+0.109$ in CLIP space, with a Holm-adjusted $p$-value of 0.011 (\cref{sec:supp-second}).

\textbf{Friends.}
The second pipeline also tested this decoder on Friends~\cite{gifford2025algonauts,boyle2023cneuromod}, with four subjects, seasons 3 to 5 for fitting and season 6 for testing in ten stretches of 540 clips.
The decoders and the pass rule were written down before any season 6 brain data were read.
Each subject passes alone in all ten stretches (\cref{tab:friends}), and the same predictions in random order never pass, 0 of 50.

\begin{table*}[t]
\centering
\footnotesize
\begin{minipage}[t]{0.585\textwidth}
\centering
\setcounter{table}{11}%
\setlength{\tabcolsep}{3.2pt}
\begin{tabular}{@{}lcccccc@{}}
\toprule
 & \multicolumn{3}{c}{Identification gain} & & \multicolumn{2}{c}{Stretches passed} \\
\cmidrule(lr){2-4}\cmidrule(lr){6-7}
Input & CLIP & VMAE & ViT & Pos. & 540 & 135 \\
\midrule
Subject 01 & $+0.141$ & $+0.130$ & $+0.137$ & $+0.031$ & 10/10 & 9/10 \\
Subject 02 & $+0.149$ & $+0.135$ & $+0.135$ & $+0.028$ & 10/10 & 10/10 \\
Subject 03 & $+0.165$ & $+0.148$ & $+0.153$ & $+0.025$ & 10/10 & 10/10 \\
Subject 05 & $+0.144$ & $+0.131$ & $+0.137$ & $+0.023$ & 10/10 & 10/10 \\
Mean fMRI of four & $+0.179$ & $+0.162$ & $+0.165$ & $+0.030$ & 10/10 & 10/10 \\
Random order & \multicolumn{3}{c}{$-0.004$ to $+0.007$} & & 0/50 & \\
\bottomrule
\end{tabular}
\captionof{table}{\textbf{Linear retrieval on Friends, season 6, passes in all ten 540-clip stretches for every subject.} Values are those of the second pipeline, mean over ten two-episode stretches of 540 clips. Identification gain in CLIP ViT-L/14, VideoMAE (VMAE) and ViT space. Pos.: the largest gain against 33 position-matched training stretches. Pass: Holm-adjusted rotation $p$ below 0.05 and CLIP gain at or above the floor, 0.044 at 540 clips and 0.050 at 135 clips. Random order: ranges of the CLIP gain for all five decoders.}
\label{tab:friends}
\end{minipage}\hfill
\begin{minipage}[t]{0.385\textwidth}
\centering
\setcounter{table}{12}%
\setlength{\tabcolsep}{4pt}
\begin{tabular}{@{}lccc@{}}
\toprule
DINOv2 bits & Subj.\ 1 & Subj.\ 2 & Subj.\ 3 \\
\midrule
Readout (feature vector) & 1.241 & 1.546 & 1.449 \\
Ridge retrieval & 0.422 & 0.529 & 0.464 \\
Retrieve-then-gen. & 0.404 & 0.549 & 0.463 \\
NEURONS & 0.357 & 0.453 & 0.411 \\
Mind-Animator & 0.081 & 0.107 & 0.122 \\
SemVideo (subject 2) & -- & 0.398 & -- \\
\bottomrule
\end{tabular}
\captionof{table}{\textbf{Bits of stimulus information, CC2017.} The bound of the main paper's identification measure, in bits, over all 1{,}200 test clips per subject. The readout is a feature vector predicted from fMRI and not a video. Which files produced NEURONS' released videos is not documented.}
\label{tab:bits}
\end{minipage}
\end{table*}%

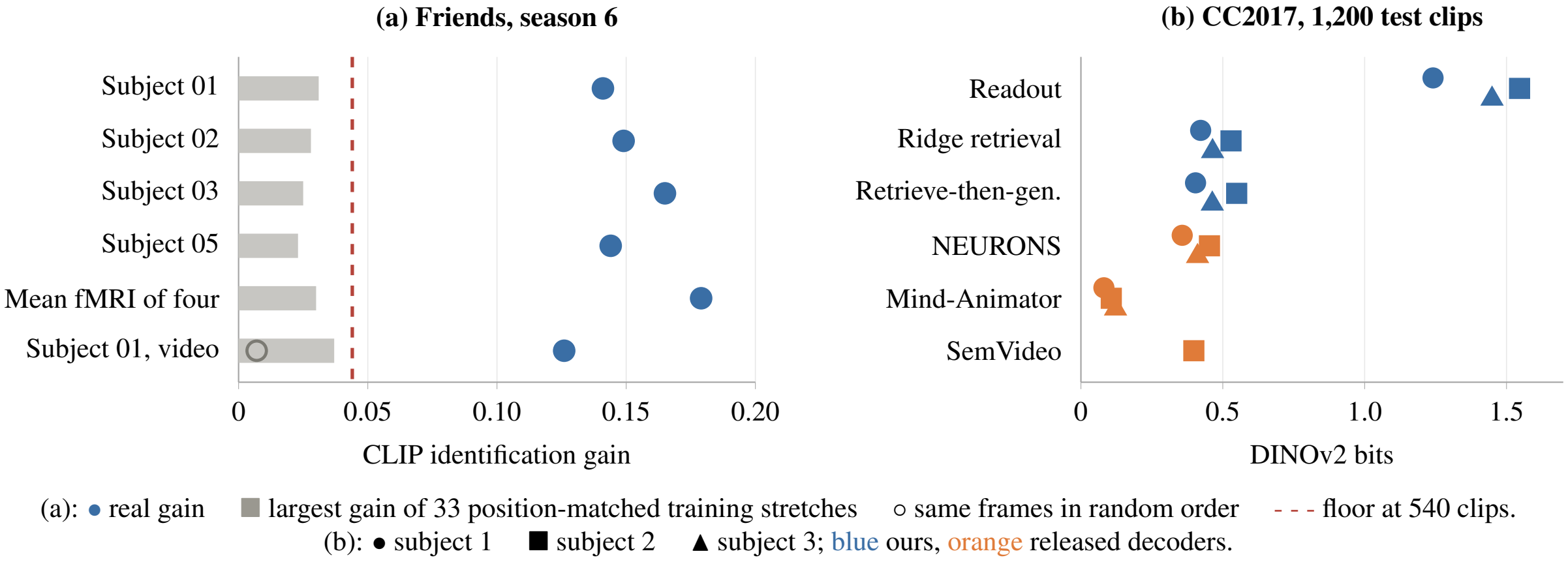
\begin{figure*}[t]
\centering
\begin{tikzpicture}
\pgfplotsset{fax/.style={suppstyle, scale only axis, enlarge x limits=false, enlarge y limits=false, y dir=reverse, ymajorgrids=false, ytick style={draw=none}, height=3.3cm}}
\begin{axis}[fax, name=a, width=0.30\textwidth, xmin=0, xmax=0.2, xtick={0,0.05,0.10,0.15,0.20}, xticklabels={0,0.05,0.10,0.15,0.20}, xlabel={CLIP identification gain}, ymin=0.4, ymax=6.6, ytick={1,...,6}, yticklabels={Subject 01,Subject 02,Subject 03,Subject 05,{Mean fMRI of four},{Subject 01, video}}, title={(a) Friends, season 6}]
\addplot[xbar, bar width=7pt, fill=vgrey!55, draw=none] coordinates {(0.031,1) (0.028,2) (0.025,3) (0.023,4) (0.030,5) (0.037,6)};
\draw[vred, dashed, line width=1pt] (axis cs:0.044,0.4) -- (axis cs:0.044,6.6);
\addplot[only marks, mark=*, mark size=2.8pt, vblue] coordinates {(0.141,1) (0.149,2) (0.165,3) (0.144,4) (0.179,5) (0.126,6)};
\addplot[only marks, mark=o, mark size=2.8pt, vgrey!80!black] coordinates {(0.007,6)};
\end{axis}
\begin{axis}[fax, name=b, at={(a.east)}, anchor=west, xshift=3.3cm, width=0.28\textwidth, xmin=0, xmax=1.7, xtick={0,0.5,1.0,1.5}, xticklabels={0,0.5,1.0,1.5}, xlabel={DINOv2 bits}, ymin=0.4, ymax=6.6, ytick={1,...,6}, yticklabels={Readout,Ridge retrieval,{Retrieve-then-gen.},NEURONS,Mind-Animator,SemVideo}, title={(b) CC2017, 1{,}200 test clips}]
\addplot[only marks, mark=*, mark size=2.6pt, vblue] coordinates {(1.241,0.8) (0.422,1.8) (0.404,2.8)};
\addplot[only marks, mark=square*, mark size=2.6pt, vblue] coordinates {(1.546,1.0) (0.529,2.0) (0.549,3.0)};
\addplot[only marks, mark=triangle*, mark size=3pt, vblue] coordinates {(1.449,1.2) (0.464,2.2) (0.463,3.2)};
\addplot[only marks, mark=*, mark size=2.6pt, vorange] coordinates {(0.357,3.8) (0.081,4.8)};
\addplot[only marks, mark=square*, mark size=2.6pt, vorange] coordinates {(0.453,4.0) (0.107,5.0) (0.398,6.0)};
\addplot[only marks, mark=triangle*, mark size=3pt, vorange] coordinates {(0.411,4.2) (0.122,5.2)};
\end{axis}
\end{tikzpicture}

\vspace{1pt}
{\footnotesize (a): \textcolor{vblue}{$\bullet$} real gain \quad \textcolor{vgrey}{$\blacksquare$} largest gain of 33 position-matched training stretches \quad $\circ$ same frames in random order \quad \textcolor{vred}{- - -} floor at 540 clips.\\ (b): $\bullet$ subject 1 \quad $\blacksquare$ subject 2 \quad $\blacktriangle$ subject 3; \textcolor{vblue}{blue} ours, \textcolor{vorange}{orange} released decoders.\par}
\caption{\textbf{Every Friends decoder exceeds every position-only gain, and the fMRI readout carries more than three times the DINOv2 bits of any released decoder.} (a) Gain of the second pipeline's linear decoder on season 6 (mean of ten stretches of 540 clips) against the largest gain of its predictions scored on 33 position-matched training stretches of seasons 3 to 5. The video row uses SANA-WM at 135 clips with its floor of 0.050. (b) Bits of stimulus information of Tab.~\ref{tab:bits}.}
\label{fig:friends}
\end{figure*}%

\subsection{From retrieval to generation}\label{sec:generation}

This part backs the main paper's retrieve-then-generate decoder. The decoder noises the retrieved clip and denoises it with a frozen generator, Stable Diffusion 1.5~\cite{rombach2022ldm} with AnimateDiff~\cite{guo2024animatediff}, in the manner of SDEdit~\cite{meng2022sdedit} (\cref{sec:supp-generation}).
The videos have a brain gain of $+0.061$ to $+0.073$ on video 2-way and $+0.153$ to $+0.173$ on video 50-way, and keep 80\% to 99\% of the gain of the retrieved clip.
A second generator, SANA-WM~\cite{zhu2026sanawm}, is also trained without brain data.
With it the second pipeline finds a CLIP gain of $+0.131$ with $[+0.082,+0.174]$ on CineBrain, above the floor of 0.068, with a Holm-adjusted $p$-value of 0.022.
On Friends, for one subject, it finds $+0.126$ against a floor of 0.050 (\cref{tab:sanawm}).

\subsection{What limits the decoder}\label{sec:headroom}

This part backs the main paper's reading of the bits.
The large gap to an oracle opens in the first step, the regression from fMRI into features, and neither a larger gallery nor generation closes it (\cref{sec:supp-oracle}).

The regression from fMRI into DINOv2 space carries 1.24 to 1.55 identification bits, and the retrieved clips carry 0.42 to 0.53.
So choosing one training clip lowers the bound by 0.82 to 1.02 bits, and generation from that clip changes it by $-0.018$ to $+0.020$ bits.
NEURONS has a lower-bound ratio of 0.284 to 0.293 to the readout's DINOv2 bits, SemVideo 0.257 and Mind-Animator 0.065 to 0.084 (\cref{fig:friends}b). These are ratios of two lower bounds, not shares of the true information.
The candidate set changes no value by more than 0.037 bits (\cref{tab:bitssens}).
An oracle that retrieves the clip nearest to the true clip's own features reaches a video 50-way gain of $+0.538$ against $+0.174$ to $+0.206$ for the fitted decoder.%

\section{Recommendations}\label{sec:recs}\label{sec:limits}
This section backs the main paper's seven recommendations and repeats the limits it states.
The recommendations are the chance level, brain gain with its interval, rotation $p$-value and floor, and brain-free baselines (\cref{sec:chance,sec:gaindef,sec:baselines}). They also include identification bits in two feature spaces, a linear retrieval decoder, and outputs released as videos in viewing order (\cref{sec:supp-bits,sec:decoder,sec:supp-cc}). The last is to choose settings without test clips and to fix claims before testing (\cref{tab:ledger}).

\textbf{Limitations.}
On CineBrain, the pairing is reconstructed, and the normalisation and training configurations differ from the paper's.
Our results do not test CineSync as trained by its authors, and we do not claim that the model ignores its brain input.
The controlled test uses one generator, adapter design, dataset and recipe per arm, single frames and bits, without human observers (\cref{sec:supp-limits}).

\textbf{Human data.}
We analyse only public, de-identified datasets (CineBrain, CC2017 and Friends), released by their authors under the approvals of those studies, together with the outputs that other groups released; we collected no new data from human subjects.
Decoding perceived content from brain activity raises mental-privacy concerns, and the controls we propose make overstated decoding claims easier to detect.%

\section{Conclusion}\label{sec:conclusion}

Controls computed from released outputs and data show how much of a reconstruction comes from the brain, which the raw scores do not.
They show a modest brain effect on CC2017 and no measurable brain gain in four of six released \CSstar{} checkpoints under the documented pairing. On Friends, a linear retrieval decoder passes its rule for each of four subjects.
Generators trained on weak readouts can lose information, most clearly from noise. As a proof of concept and not a better decoder, a decoder whose generator was trained without brain data exceeds NEURONS in DINOv2 bits, its tuning measure.

\appendix
\small
\makeatletter
\renewcommand{\thesection}{\ifnum\value{section}>26 A\@Alph{\numexpr\value{section}-26\relax}\else\@Alph{\value{section}}\fi}
\renewcommand{\theHsection}{supp.\arabic{section}}
\makeatother
\section{Protocol details}
\label{sec:supp-protocol}
This appendix backs two claims of the main paper: block intervals hold their level on no-signal footage, and an episodic show needs a position-matched floor. It also shows that the gains are not explained by movie identity or time in the run.

\paragraph{Partners and calibration.}
We recompute the 40 CC2017 gains with partners from the same movie only, from the other four movies only, and from the same position in the other four movies.
They change by at most 0.008, and every interval over blocks of 30 clips stays above zero.
On CineBrain, excluding partners within 15 or 45 clips changes the gain of the released \CSstar{} by at most 0.001 on every $N$-way metric.
With a random start the block interval gives at most 3.8\% false alarms on every measure (\cref{tab:calibration}); with a position-matched start it needs the floor in the last column of each group.

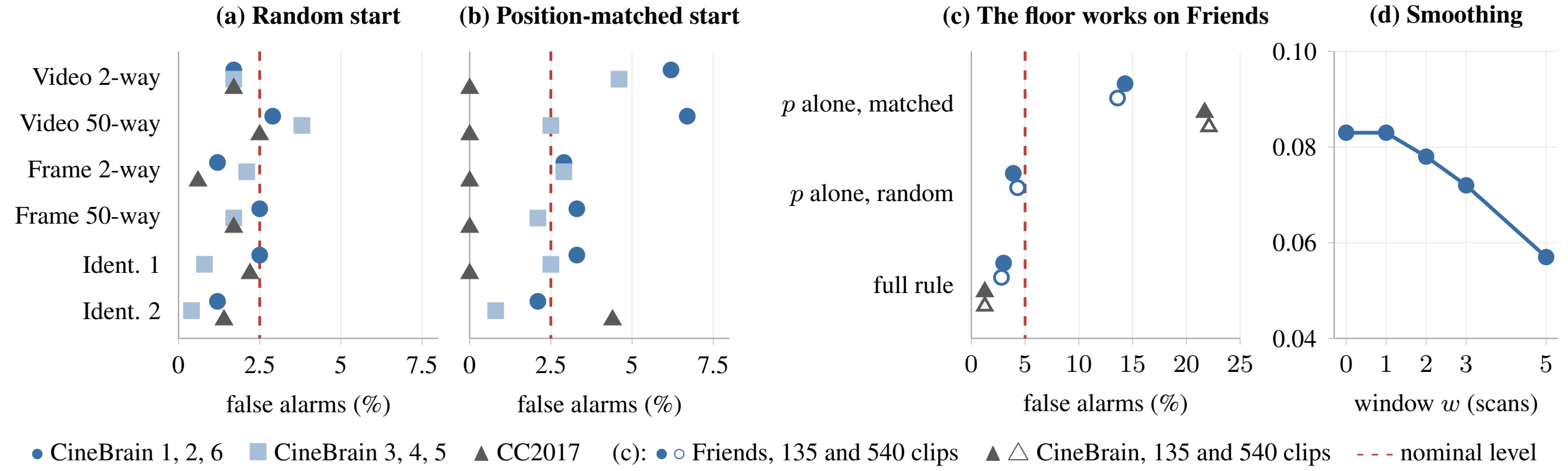
\begin{figure*}[t]
\centering
\begin{tikzpicture}
\pgfplotsset{calax/.style={suppstyle, scale only axis, enlarge x limits=false, enlarge y limits=false, y dir=reverse, ymajorgrids=false, ytick style={draw=none}, height=3.2cm, ymin=0.4, ymax=6.6, ytick={1,...,6}}}
\pgfplotsset{caldot/.style={only marks, mark size=2.2pt}}
\begin{axis}[calax, name=a, width=2.9cm, xmin=0, xmax=8, xtick={0,2.5,5,7.5}, xticklabels={0,2.5,5,7.5}, xlabel={false alarms (\%)}, title={(a) Random start}, yticklabels={Video 2-way,Video 50-way,Frame 2-way,Frame 50-way,Ident. 1,Ident. 2}]
\draw[vred, dashed, line width=0.9pt] (axis cs:2.5,0.4) -- (axis cs:2.5,6.6);
\addplot[caldot, vblue, mark=*] coordinates {(1.7,0.8) (2.9,1.8) (1.2,2.8) (2.5,3.8) (2.5,4.8) (1.2,5.8)};
\addplot[caldot, vblue!45, mark=square*] coordinates {(1.7,1.0) (3.8,2.0) (2.1,3.0) (1.7,4.0) (0.8,5.0) (0.4,6.0)};
\addplot[caldot, black!65, mark=triangle*, mark size=2.6pt] coordinates {(1.7,1.2) (2.5,2.2) (0.6,3.2) (1.7,4.2) (2.2,5.2) (1.4,6.2)};
\end{axis}
\begin{axis}[calax, name=b, at={(a.east)}, anchor=west, xshift=0.35cm, width=2.9cm, xmin=0, xmax=8, xtick={0,2.5,5,7.5}, xticklabels={0,2.5,5,7.5}, xlabel={false alarms (\%)}, title={(b) Position-matched start}, yticklabels={}]
\draw[vred, dashed, line width=0.9pt] (axis cs:2.5,0.4) -- (axis cs:2.5,6.6);
\addplot[caldot, vblue, mark=*] coordinates {(6.2,0.8) (6.7,1.8) (2.9,2.8) (3.3,3.8) (3.3,4.8) (2.1,5.8)};
\addplot[caldot, vblue!45, mark=square*] coordinates {(4.6,1.0) (2.5,2.0) (2.9,3.0) (2.1,4.0) (2.5,5.0) (0.8,6.0)};
\addplot[caldot, black!65, mark=triangle*, mark size=2.6pt] coordinates {(0.0,1.2) (0.0,2.2) (0.0,3.2) (0.0,4.2) (0.0,5.2) (4.4,6.2)};
\end{axis}
\begin{axis}[calax, name=c, at={(b.east)}, anchor=west, xshift=2.7cm, width=3.0cm, ymax=3.6, ytick={1,2,3}, yticklabels={{$p$ alone, matched},{$p$ alone, random},{full rule}}, xmin=0, xmax=25, xtick={0,5,10,15,20,25}, xlabel={false alarms (\%)}, title={(c) The floor works on Friends}]
\draw[vred, dashed, line width=0.9pt] (axis cs:5,0.4) -- (axis cs:5,3.6);
\addplot[caldot, vblue, mark=*] coordinates {(14.3,0.76) (3.9,1.76) (3.0,2.76)};
\addplot[caldot, vblue, mark=o, mark options={fill=white}] coordinates {(13.6,0.92) (4.3,1.92) (2.8,2.92)};
\addplot[caldot, black!65, mark=triangle*, mark size=2.6pt] coordinates {(21.7,1.08) (1.25,3.08)};
\addplot[caldot, black!65, mark=triangle, mark size=2.6pt] coordinates {(22.1,1.24) (1.25,3.24)};
\end{axis}
\begin{axis}[calax, name=d, at={(c.east)}, anchor=west, xshift=1.05cm, width=2.5cm, y dir=normal, ymin=0.04, ymax=0.1, ytick={0.04,0.06,0.08,0.10}, yticklabels={0.04,0.06,0.08,0.10}, xmin=-0.3, xmax=5.3, xtick={0,1,2,3,5}, xlabel={window $w$ (scans)}, title={(d) Smoothing}, ymajorgrids=true, ytick style={draw=gray!70}]
\addplot[vblue, mark=*, mark size=2pt, line width=1.2pt] coordinates {(0,0.083) (1,0.083) (2,0.078) (3,0.072) (5,0.057)};
\end{axis}
\end{tikzpicture}

\vspace{1pt}
{\footnotesize \textcolor{vblue}{$\bullet$} CineBrain 1, 2, 6\quad \textcolor{vblue!45}{$\blacksquare$} CineBrain 3, 4, 5\quad \textcolor{black!65}{$\blacktriangle$} CC2017 \quad (c): \textcolor{vblue}{$\bullet$}\,\textcolor{vblue}{$\circ$} Friends, 135 and 540 clips\quad \textcolor{black!65}{$\blacktriangle$}\,\textcolor{black!65}{$\triangle$} CineBrain, 135 and 540 clips\quad \textcolor{vred}{- - -} nominal level\par}
\caption{\textbf{With a random start the block intervals stay near their nominal level, and the full rule with the position-matched floor gives at most 3.0\% false alarms on no-signal pairs.} (a, b) False alarms of the 95\% block interval of the brain gain on pairs of training stretches without a shared signal (Tab.~\ref{tab:calibration}, nominal 2.5\%). Ident. 1 and 2 are VideoMAE and ViT for CineBrain and DINOv2 and CLIP for CC2017. (c) The same pairs scored with the full rule, each pair held out of its own floor, in the second pipeline (nominal 5\%). On episodic footage the rotation $p$ needs the floor. (d) CineBrain, three-subject ridge retrieval: the mean CLIP identification gain over nine held-out episode pairs falls when a prediction is averaged over $\pm w$ scans, which is what clip-level content predicts.}
\label{fig:calib}
\end{figure*}%

\pintab{18}
\begin{table*}[t]
\centering
\footnotesize
\setlength{\tabcolsep}{4.5pt}
\begin{tabular}{l cccc cccc cccc}
\toprule
 & \multicolumn{4}{c}{CineBrain, subjects 1, 2, 6} & \multicolumn{4}{c}{CineBrain, subjects 3, 4, 5} & \multicolumn{4}{c}{CC2017} \\
\cmidrule(lr){2-5}\cmidrule(lr){6-9}\cmidrule(lr){10-13}
 & \multicolumn{2}{c}{Random} & Pos. & & \multicolumn{2}{c}{Random} & Pos. & & \multicolumn{2}{c}{Random} & Pos. & \\
\cmidrule(lr){2-3}\cmidrule(lr){6-7}\cmidrule(lr){10-11}
Measure & Block & Clip & Block & Floor & Block & Clip & Block & Floor & Block & Clip & Block & Floor \\
\midrule
Video 2-way & 1.7 & 5.4 & 6.2 & 0.013 & 1.7 & 4.2 & 4.6 & 0.013 & 1.7 & 6.1 & 0.0 & 0.014 \\
Video 50-way & 2.9 & 6.7 & 6.7 & 0.048 & 3.8 & 8.8 & 2.5 & 0.046 & 2.5 & 14.2 & 0.0 & 0.022 \\
Frame 2-way & 1.2 & 10.0 & 2.9 & 0.014 & 2.1 & 7.9 & 2.9 & 0.009 & 0.6 & 10.8 & 0.0 & 0.018 \\
Frame 50-way & 2.5 & 13.8 & 3.3 & 0.042 & 1.7 & 10.4 & 2.1 & 0.040 & 1.7 & 12.2 & 0.0 & 0.028 \\
Ident., VideoMAE / DINOv2 & 2.5 & 11.7 & 3.3 & 0.062 & 0.8 & 6.7 & 2.5 & 0.063 & 2.2 & 15.6 & 0.0 & 0.028 \\
Ident., ViT / CLIP & 1.2 & 10.0 & 2.1 & 0.061 & 0.4 & 8.8 & 0.8 & 0.051 & 1.4 & 13.3 & 4.4 & 0.037 \\
\bottomrule
\end{tabular}
\caption{\textbf{False alarms on no-signal pairs.} The ground truth is a stretch of training clips in viewing order with the size of the test set (540 clips for CineBrain, 1{,}200 for CC2017). The output is another stretch that shares no episode or movie with it, started at a random point or at the same point (position-matched, Pos.). Rates are in percent of 240 ordered pairs per CineBrain split and start (CC2017: 360 random-start and 90 position-matched pairs). Block and Clip: the 95\% bootstrap interval of the gain over blocks of 10 (CineBrain) or 30 (CC2017) clips, or over single clips, has its lower end above zero (nominal 2.5\%). The two identification rows are VideoMAE and ViT for CineBrain and DINOv2 and CLIP for CC2017. Floor: the 95th percentile of the position-matched gains, at the 97.5th percentile of its bootstrap over stretches.}
\label{tab:calibration}
\end{table*}

\paragraph{The floor applied to decoders.}
\Cref{tab:floorapply} compares each CineBrain decoder with the rotation test and the floor of its split.
The gains of the released \CSstar{} have absolute values below a quarter of the floor on all six measures.
Ridge retrieval is at or above the floor on 5 of 6 measures for subject 3 and on 0 of 6 for subject 2.
On CC2017 every gain of the decoders in NEURONS' format and of Mind-Animator is above its measure's floor.%

\section{CineBrain: setup and brain-free baselines}
\label{sec:supp-cbsetup}
This appendix backs the main paper's Sec.~4.1. It gives what is needed to rerun our CineBrain audit.

\paragraph{Metric code and pairing.}
We replicate the released metric script (MinD-Video's functions, VideoMAE on all 33 frames) for the four $N$-way metrics and SSIM. PSNR, FVD, DTC and CTC use standard implementations; DTC and CTC are the mean cosine similarity of consecutive output frames in DINOv2 and CLIP features. The configuration stored with the checkpoints~\cite{cinesync_weights_m8} names list files that are not released, so we use the documented pairing, samples $5j$ to $5j+4$ for clip $j$. Subject 2 has 539 usable test clips and subject 3 has 540.

\paragraph{Shared signal between subjects, without a decoder.}
Subjects 2 and 3 both watched Season 7. A kernel ridge regression maps subject 2's clip vector to subject 3's at lag $d$, and each test clip is identified pairwise against the clips of its fold. With each vertex standardised within its run, identification peaks at lag 0, at 0.845 $[0.829, 0.861]$. A null that rotates subject 3's episodes by one gives 0.626. On the released values it is 0.570 $[0.524, 0.617]$ against the null's 0.607 (\cref{tab:cbxsub}). So the two subjects share stimulus-locked signal once each vertex is standardised within its run.

\pintab{19}
\begin{table*}[t]
\centering
\footnotesize\renewcommand{\arraystretch}{1.25}
\setlength{\tabcolsep}{4pt}
\begin{tabular}{lccccc|ccccc}
\toprule
 & \multicolumn{5}{c|}{Subject 2, 538 outputs} & \multicolumn{5}{c}{Subject 3, 540 outputs} \\
Measure & Floor & \CSstar{} gain & Ridge gain & Rot. $p$ & $\ge$ floor & Floor & \CSstar{} gain & Ridge gain & Rot. $p$ & $\ge$ floor \\
\midrule
Video 2-way & 0.013 & $+0.001$ & $+0.009$ & 0.043 & no & 0.013 & $+0.002$ & $+0.011$ & 0.013 & no \\
Video 50-way & 0.048 & $-0.006$ & $+0.022$ & 0.128 & no & 0.046 & $-0.008$ & $+0.075$ & 0.002 & yes \\
Frame 2-way & 0.014 & $+0.003$ & $+0.007$ & 0.043 & no & 0.009 & $+0.001$ & $+0.011$ & 0.004 & yes \\
Frame 50-way & 0.042 & $+0.006$ & $+0.023$ & 0.052 & no & 0.040 & $-0.001$ & $+0.055$ & 0.002 & yes \\
Ident., VideoMAE & 0.062 & $-0.004$ & $+0.042$ & 0.011 & no & 0.063 & $+0.005$ & $+0.085$ & 0.002 & yes \\
Ident., ViT & 0.061 & $+0.004$ & $+0.027$ & 0.065 & no & 0.051 & $+0.003$ & $+0.075$ & 0.004 & yes \\
\bottomrule
\end{tabular}
\caption{\textbf{CineBrain decoders against the position-matched floor.} Gain: the alignment gain of \cref{sec:gaindef}. Rot.\ $p$: one-sided rotation $p$ of the ridge decoder. $\ge$ floor: whether the ridge gain reaches the floor. Subject 2 without its one all-black output.}
\label{tab:floorapply}
\end{table*}%

\paragraph{Subjects 1 and 5.}
The archives labelled subjects 1 and 5 hold the same files. They correlate with subject 3 ($+0.036$, $z$ 8.8) and not with subject 2, so they are subject 5's; the second pipeline of \cref{sec:supp-second} used them as such.

\pintab{21}
\begin{table}[t]
\centering
\scriptsize
\setlength{\tabcolsep}{5pt}
\begin{tabular}{rcc}
\toprule
Lag (samples) & Standardised within run & Released values \\
\midrule
$-10$ & 0.655 & 0.531 \\
0 & 0.845 & 0.570 \\
$+10$ & 0.655 & 0.527 \\
Rotated, lag 0 & 0.626 & 0.607 \\
\bottomrule
\end{tabular}
\caption{\textbf{Cross-subject identification on CineBrain, no decoder.} Pairwise identification (chance 0.5) of a Season 7 clip from subject 2's fMRI to subject 3's, shifted by the lag (one sample is 0.8 s). 2{,}660 clips, five folds of two episodes. Last row: each episode of subject 2 paired with the next episode of subject 3.}
\label{tab:cbxsub}
\end{table}

\section{CineBrain: the released \CSstar{} in detail}
\label{sec:supp-cinesync}
This appendix backs the main paper's Sec.~4.1 claim that the released \CSstar{} checkpoints show no measurable brain gain. It also compares our run with the published scores.

\paragraph{The second pipeline.}
The second pipeline (\cref{sec:supp-second}) ran the released code and the checkpoints of subjects 5, 3 and 4. Its patches change file paths, memory and VAE decoding. No model weight or sampler setting changed. On the same 540 clips of subject 5, its one-subject ridge decoder exceeds the run by $+0.077$ with $[+0.045, +0.110]$ in CLIP identification (\cref{tab:cs2nd}).

\pintab{23}
\begin{table*}[t]
\centering
\footnotesize\renewcommand{\arraystretch}{1.25}
\setlength{\tabcolsep}{2.2pt}
\fitwidth{%
\begin{tabular}{lccccc}
\toprule
Subject (clips) & Ident. & Gain & Rot.\ $p$ & Video 50-way & Frame 50-way \\
\midrule
5 (540) & 0.484 & $-0.016$ & 0.996 & 0.318 & 0.312 \\
3 (135) & 0.488 & $-0.012$ & 0.704 & 0.350 & 0.344 \\
4 (135) & 0.514 & $+0.014$ & 0.215 & 0.351 & 0.379 \\
Ridge, 5 (540) & 0.561 & $+0.062$ \ci{+0.033}{+0.087} & 0.004 & 0.417 & 0.404 \\
Published \CSstar{} & -- & -- & -- & 0.336 & 0.423 \\
\bottomrule
\end{tabular}%
}
\caption{\textbf{The released \CSstar{} checkpoints show no measurable gain in the second pipeline, while a ridge decoder does.} Real input, pairwise identification of the mean CLIP ViT-L/14 embedding of 16 frames, and its gain (\cref{sec:supp-second}). Subjects 3 and 4 use every fourth test clip. The bracket is the second pipeline's 95\% band of the ridge gain. The ridge decoder meets its rule (Holm-adjusted $p$ 0.011, gain above the floor of 0.059).}
\label{tab:cs2nd}
\end{table*}

\paragraph{Comparison with the published scores.}
\Cref{tab:repro} gives our real-pairing scores of the released \CSstar{} with 95\% intervals beside the published per-subject values. The gap is smaller on the video metrics than on the rest: subject 2 is below on both, and subject 3 is above on video 2-way and matches on video 50-way. The frame metrics, SSIM and PSNR are below the published ones. The released fMRI is z-scored per vertex over the whole recording, which matches neither reading of the paper's ``across vertices within each run''~\cite{gao2026cinebrain}.

\pintab{24}
\begin{table*}[t]
\centering
\footnotesize\renewcommand{\arraystretch}{1.25}
\setlength{\tabcolsep}{2.5pt}
\fitwidth{%
\begin{tabular}{lcccc}
\toprule
 & \multicolumn{2}{c}{Subject 2, 539 clips} & \multicolumn{2}{c}{Subject 3, 540 clips} \\
\cmidrule(lr){2-3}\cmidrule(lr){4-5}
Metric & Ours [95\% CI] & Published & Ours [95\% CI] & Published \\
\midrule
Video 2-way & 0.914 \ci{0.905}{0.923} & \textbf{0.928} & 0.933 \ci{0.924}{0.941} & \textbf{0.923} \\
Video 50-way & 0.260 \ci{0.233}{0.288} & \textbf{0.337} & 0.343 \ci{0.313}{0.373} & 0.334 \\
Frame 2-way & 0.917 \ci{0.910}{0.924} & \textbf{0.956} & 0.940 \ci{0.935}{0.944} & \textbf{0.952} \\
Frame 50-way & 0.325 \ci{0.306}{0.344} & \textbf{0.426} & 0.336 \ci{0.317}{0.356} & \textbf{0.421} \\
SSIM & 0.242 \ci{0.238}{0.246} & \textbf{0.298} & 0.273 \ci{0.268}{0.277} & \textbf{0.295} \\
PSNR & 12.10 \ci{12.01}{12.18} & \textbf{12.20} & 11.05 \ci{10.95}{11.14} & \textbf{12.14} \\
\bottomrule
\end{tabular}%
}
\caption{\textbf{Our scores of the released \CSstar{} and the published per-subject scores.} 95\% bootstrap intervals of our mean, all test clips. Bold: a published value outside our interval. Published values from the supplement of~\cite{gao2026cinebrain}, 540 clips.}
\label{tab:repro}
\end{table*}%

\section{The nine metrics of CineBrain's Table 3}
\label{sec:supp-blind}
This appendix backs the main paper's statement in Sec.~6 that FVD, DTC and CTC ignore the pairing. Six of CineBrain's nine metrics compare an output with its own clip. FVD compares sets, and DTC and CTC use the output alone, so none of the three can tell a correct pairing from a wrong one. Random training clips reach an FVD of 1106 against 1801 for \CSstar{}, and the pixel-mean clip has a CTC of 0.994 against 0.975 for the ground truth. On subject 2's 100 clips, some brain-free baseline matches or exceeds the released \CSstar{} on each of the nine metrics.

\section{What the generator receives}
\label{sec:supp-mechanism}
This appendix describes what the released \CSstar{} generator receives from its brain input. It also gives the positive control of the main paper's Sec.~4.1.

\paragraph{The conditioning.}
Zeroing the EEG input changes the 226-token conditioning embedding by 7.6 on average, compared with 756 for zeroing fMRI and 251 between clips. A linear probe identifies the 539 test clips at 0.491 \ci{0.436}{0.547} from the conditioning tokens and 0.581 \ci{0.539}{0.622} from fMRI standardised within each run.

The checkpoint's weak sensitivity to EEG leaves open whether the EEG itself carries a visual response. Independent visual stimulation runs could test for evoked responses in both EEG~\cite{razmara2026feasibility} and fMRI~\cite{razmara2025taskfmri}.

\paragraph{A positive control in the second pipeline.}
The second pipeline fed the subject-5 checkpoint the fMRI and EEG of 351 training clips. Scored against that stretch, the videos have a CLIP identification gain of $+0.119$, and the test-input videos at the same positions gain $-0.009$. The difference is $+0.128$ with $[+0.065, +0.162]$. The model was trained on these clips, and episode identifications of 0.55 to 0.84 on subject 2's training outputs would give a gain of $+0.02$ to $+0.17$. These videos therefore show that the test detects alignment through this generator, but not that the model decodes.

\section{Does zeroing the brain input change the output?}
\label{sec:supp-seed}
This appendix shows that the released model does not ignore its brain input; the main paper makes no claim that it does (Sec.~6). On 20 test clips per subject, the SSIM between the outputs for the real and the null input with the same seed is 0.345 and 0.340. Between two null-input outputs with different seeds it is 0.336 and 0.290. So zeroing the brain input changes the output about as much as a new seed does.

\section{Brain swap}
\label{sec:supp-swap}
This appendix shows that the output follows the fMRI input. On 20 subject-2 training clips, another episode's brain input with the same seed gives an SSIM of 0.370 with the original output. An exact repeat gives 0.980, and a new seed with a new brain input gives 0.258.

\section{Similarity of fMRI inputs}
\label{sec:supp-insim}
This appendix shows that the released fMRI input is dominated by a slowly varying pattern of each run. Within a run, the Pearson correlation between the fMRI inputs of two clips of subject 2 is 0.871 one clip apart and 0.614 two hundred clips apart. Between runs it is $-0.030$ on average.

\section{\CSstar{} with shifted fMRI}
\label{sec:supp-shift}
This appendix backs the main paper's Sec.~4.1 statement that, with the fMRI taken 7 samples (5.6~s) earlier, subject 2's checkpoint shows no measurable gain either. This is the lag at which ridge retrieval works best for subject 2 (\cref{sec:supp-lag}). We regenerate the 50 training clips of \cref{tab:stage2full} with the same seeds. The video 2-way gain is $-0.005$ with $[-0.035, +0.022]$, and every interval for the brain gain includes zero. Identification of the true clip among the 4{,}860 training clips is at chance.

\section{Proofs of the propositions}
\label{sec:supp-proofs}
This appendix proves the propositions of the main paper's Sec.~5. Every proof is a short calculation in canonical coordinates.

\paragraph{Setting.}
Let $x$ and $d$ be jointly Gaussian. Canonical correlation analysis gives invertible maps to coordinates $u$ of $x$ and $v$ of $d$ such that the pairs $(u_i, v_i)$ are independent across $i$ and the following holds. Mutual information does not change under invertible maps, so it is enough to work with $(u, v)$.
\begin{equation*}\begin{gathered}
\operatorname{Cov}(u_i, v_j) = \rho_i\,\delta_{ij}, \\
\mathbb{E}[u_i \mid v_i] = \rho_i v_i, \qquad \operatorname{Var}(u_i \mid v_i) = 1 - \rho_i^2 .
\end{gathered}\end{equation*}

\paragraph{Proposition 1.}
A posterior sample $u_{s,i} = \rho_i v_i + \sqrt{1 - \rho_i^2}\, z_i$ has variance 1 and covariance $\rho_i^2$ with $u_i$. Each pair is Gaussian with correlation $\rho_i^2$, which gives \cref{eq:prop1}. For the bound let $r = \rho_i^2$ and define the following function, which is zero at $r = 0$ and does not decrease.
\begin{equation*}\begin{gathered}
g(r) = (1 - r)\log(1 - r) + \log(1 + r), \\
g'(r) = -\log(1 - r) - \frac{r}{1 + r} \ge 0 .
\end{gathered}\end{equation*}
Hence $-\log(1 - r^2) \le r\bigl(-\log(1 - r)\bigr)$, and each coordinate keeps at most the share $\rho_i^2$.

\paragraph{Proposition 1$'$.}
The tilted distribution is Gaussian with mean $a_i v_i$ and precision $P_i$, and a sample has the squared correlation $c_i^2$ with $u_i$ given below.
\begin{equation*}\begin{gathered}
P_i = 1 + \frac{w\rho_i^2}{1 - \rho_i^2}, \qquad a_i = \frac{w\rho_i}{(1 - \rho_i^2)\,P_i}, \\
c_i^2 = \frac{a_i^2 \rho_i^2}{a_i^2 + 1/P_i} = \frac{w^2 \rho_i^4}{w^2 \rho_i^2 + (1 - \rho_i^2)\bigl(1 + (w - 1)\rho_i^2\bigr)}.
\end{gathered}\end{equation*}
The coordinates are independent, which gives \cref{eq:prop1g}. At weight 1, $c_i^2 = \rho_i^4$ is Proposition 1, and $c_i^2$ rises toward $\rho_i^2$ as $w$ grows. For the 25-step DDIM sampler of our renderers, guidance acts on the exact Gaussian predictions. The output is linear in $v_i$ and the initial noise, so its correlation is exact (\cref{tab:theorynumg}).

\paragraph{Proposition 2.}
The posterior covariance does not depend on $d$, so the posterior mean keeps all the information, $I\bigl(x; \mathbb{E}[x \mid d]\bigr) = I(x; d)$. With $\Sigma_m$ and $\Sigma_x$ the covariances of the posterior mean and of $x$, the following linear invertible map satisfies $T \Sigma_m T^\top = \Sigma_x$.
\begin{equation*}
T = \Sigma_m^{-\frac12}\bigl(\Sigma_m^{\frac12}\,\Sigma_x\,\Sigma_m^{\frac12}\bigr)^{\frac12}\,\Sigma_m^{-\frac12}.
\end{equation*}
If every canonical correlation is positive, $\Sigma_m$ is non-singular, so the transported mean has the distribution of the prior and keeps the full information.

\paragraph{Proposition 3.}
The vector $(\epsilon, x_t, c)$ is Gaussian with unit variances and covariances $b$ for $(\epsilon, x_t)$, 0 for $(\epsilon, c)$ and $a\rho$ for $(x_t, c)$. The two conditional variances are as follows.
\begin{equation*}\begin{gathered}
\operatorname{Var}(\epsilon \mid x_t) = a^2, \\ \operatorname{Var}(\epsilon \mid x_t, c) = a^2 - \frac{a^2 b^2 \rho^2}{1 - a^2\rho^2}.
\end{gathered}\end{equation*}
So the condition removes the share \cref{eq:prop3} of $a^2$. With $a_t^2 = \bar\alpha_t$ for a scaled-linear $\beta$ from 0.00085 to 0.012, the average over the 1{,}000 noise levels is the following.
\begin{equation*}
\frac{\sum_t a_t^2 b_t^2 \rho^2 / (1 - a_t^2\rho^2)}{\sum_t a_t^2}.
\end{equation*}

\paragraph{Numbers.}
A guided sample keeps the share $\log(1 - c^2)/\log(1 - \rho^2)$ of one coordinate's information, listed in \cref{tab:theorynumg}. Monte Carlo shares agree with the closed forms to within 0.3 points for Proposition 1 and 0.4 for Proposition 3 up to $\rho^2$ of 0.8.

\pintab{33}
\begin{table}[tb]
\centering
\small
\setlength{\tabcolsep}{3pt}
\fitwidth{%
\begin{tabular}{rccccc}
\toprule
 & \multicolumn{5}{c}{Guidance weight $w$} \\
\cmidrule(lr){2-6}
$\rho^2$ & 1 & 3 & 6 & 9 & 12 \\
\midrule
0.02 & 2.0 / 1.9 & 14.9 / 15.4 & 39.8 / 42.7 & 58.5 / 63.2 & 70.5 / 75.7 \\
0.05 & 4.9 / 4.8 & 29.6 / 32.2 & 59.6 / 66.9 & 74.8 / 82.9 & 82.7 / 90.2 \\
0.1 & 9.5 / 9.5 & 44.2 / 50.6 & 71.7 / 82.4 & 82.6 / 92.4 & 87.8 / 96.1 \\
0.2 & 18.3 / 18.3 & 59.0 / 70.9 & 80.1 / 93.0 & 87.4 / 97.7 & 90.9 / 99.1 \\
\midrule
Readouts & 18--30 / 18--30 & 50--64 / 59--78 & 70--81 / 80--92 & 80--88 / 88--96 & 86--91 / 92--98 \\
\bottomrule
\end{tabular}%
}
\caption{\textbf{Proposition 1$'$ in numbers.} The share of a canonical coordinate's information that a guided sample keeps, in percent. The first number is for a sample from the tilted distribution $p(x \mid d)^{w}\, p(x)^{1-w}$ of Proposition~1$'$, the second for the 25-step DDIM sampler of our renderers with exact Gaussian scores. Weight 1 is unguided sampling. The last row gives the range over the nine readout profiles (three subjects, top $k = 20$, 50 and 100 directions).}
\label{tab:theorynumg}
\end{table}%

\section{The controlled test in detail}
\label{sec:supp-septest}
This appendix backs the main paper's controlled test (\cref{sec:septest}). It gives the readouts, the recipe of every arm and the rendering and scoring rules, so that each arm can be rerun. Each stage was rendered only after its claims were written down.

\paragraph{Readouts.}
The readout is a kernel ridge regression (linear kernel, strength 1.0) from the fMRI of a clip to its z-scored SigLIP~2 embedding. On validation it is fitted on training movies 1 to 15 without near-copies of movies 16 to 18. On test it is fitted on all 4{,}320 training clips and applied to the mean of ten repeats of the test fMRI.
Out-of-fold readouts of the fitting clips train the readout fine-tune and the from-scratch arm and form the posterior samples. They come from folds of three movies, five folds on validation and six on test, each fitted without the clips whose DINOv2 or CLIP z-cosine to a held-out clip exceeds 0.6.

\paragraph{Renderer and arms.}
The unit-norm readout passes through a two-layer network to 8 tokens, which are appended to the cross-attention states of the empty prompt of a frozen Stable Diffusion 1.5. \Cref{tab:w4recipe} gives each arm's recipe. The arms trained on readouts use the out-of-fold readouts of all three subjects, 2{,}159 clips per subject on validation and 4{,}320 on test. Each arm was trained once, then twice more with new random streams.

\pintab{37}
\begin{table}[t]
\centering
\scriptsize
\setlength{\tabcolsep}{3pt}
\begin{tabular}{@{}llcccc@{}}
\toprule
Arm & Start & Steps & LR & EMA & Noise \\
\midrule
Separated (base) & scratch & 3{,}500 & $10^{-4}$ & 0.999 & 0.3 \\
Clean fine-tune & base & 1{,}500 & $10^{-5}$ & 0.99 & 0.3 \\
Readout fine-tune & base & 1{,}500 & $10^{-5}$ & 0.99 & none \\
From scratch & scratch & 3{,}500 & $10^{-4}$ & 0.999 & none \\
Posterior sample & base & \multicolumn{4}{c}{not trained further} \\
\bottomrule
\end{tabular}
\caption{\textbf{Recipe of each arm.} The separated renderer and the clean fine-tune train on clean embeddings of the fitting frames, the other trained arms on out-of-fold readouts. All arms: AdamW, weight decay 0.01, batch 8, condition dropout 0.1 to a zero vector. LR: learning rate. EMA: exponential moving average. Noise: added to the condition.}
\label{tab:w4recipe}
\end{table}

\paragraph{Rendering and scoring.}
Renders use 25 DDIM steps and classifier-free guidance~\cite{ho2022classifier} at scale 6. Each clip is rendered from noise and by SDEdit at strength 0.6 from frame 2 of the training clip nearest to the readout in SigLIP~2 space. Seeds are 5000 plus the row on validation and 7000 plus the clip on test, the same in every arm.
Each trained arm learns its own unconditional tokens through condition dropout, and every arm is rendered against its own tokens. Bits follow the main paper's definition on single frames, with a temperature cross-fitted between movies. Intervals resample blocks of 30 consecutive clips shared by the three subjects, with 10{,}000 replicates.

\paragraph{Claims.}
A claim needs a 99\% interval below zero in DINOv2 bits in both rendering modes. The comparisons are from scratch minus separated, posterior sample minus separated, and readout fine-tune minus both separated and clean fine-tune. Over three runs a claim needs a two-level 99\% interval below zero and every run below zero (\cref{tab:ledger}).

\paragraph{Two differences that favour the separated renderer.}
The separated renderer is trained on clean embeddings with noise added. The arms trained on readouts use readouts of two repeats in training but of ten repeats at test, which are about 1.4 times smaller in norm. A posterior sample built on a test readout would then carry about half the signal share of the training and validation ones, 0.079 to 0.088 against 0.144 to 0.156. We therefore calibrate the posterior arm without any test label, by rescaling the test prediction to the out-of-fold scale. Its loss against the separated renderer is then nearly the same from noise, $-0.456$ against $-0.496$ DINOv2 bits, and smaller from the nearest frame, $-0.189$ against $-0.244$.
The two arms trained on readouts were tuned on validation clips over three learning rates and three training lengths. The setting was chosen by DINOv2 bits from noise, which can only favour them. The tuned from-scratch arm still stays below the separated renderer from noise and from the nearest frame. The tuned readout fine-tune stays below it from the nearest frame but not from noise.%

\section{Where the separated renderer loses information}
\label{sec:supp-seploss}
This appendix supports the controlled test (\cref{sec:septest}) by showing that the separated renderer is a fair reference. On the 720 validation clips, one render carries 31\% as many SigLIP~2 bits as the readout (95\% interval 27\% to 36\%). The mean of four renders carries 0.736 against the readout's 1.72 bits.

\section{One renderer for several brains}
\label{sec:supp-seppool}
Averaging across subjects in a shared feature space can reduce subject-specific noise~\cite{chen2015reduced}. In \cref{sec:sepallows}, all three subjects' readouts predict the same SigLIP~2 features. We give the three unit-norm readouts equal weight and normalise their sum to unit length.
The pooled readout carries more validation bits than any single subject's. The three-subject video carries 0.763 DINOv2 bits against 0.628 for single subjects, $+0.136$ $[+0.065, +0.211]$ (99\%), confirmed on the odd clips.

Our comparison leaves open how to weight the subjects. One alternative is to downweight a readout that disagrees with the other two, adapting SAFE-TTA's use of agreement across image views~\cite{razmara2026safettaselectiveagreementawarefusion}.%

\section{A start image decoded from fMRI}
\label{sec:supp-layout}
This appendix backs \cref{sec:sepallows}. A kernel ridge regression maps a clip's fMRI to the $32 \times 32 \times 3$ pixels of its third scored frame. The renders at SDEdit strength 0.8 keep 91\% of the 0.425 pixel bits of that start image and carry $+0.349$ $[+0.279, +0.422]$ pixel bits more than the outputs of NEURONS. %

\section{The separated renderer on CineBrain}
\label{sec:supp-sepcb}
This appendix gives the details of \cref{sec:sepcb}. The separated renderer of \cref{sec:septest} is trained only on clean SigLIP~2 embeddings of the CineBrain training clips. Its single frames are above the released \CSstar{} by $+0.065$ $[+0.015, +0.115]$ DINOv2 bits and $+0.108$ $[+0.055, +0.162]$ CLIP bits. %
At the lag chosen on the training clips, fixed before any CineBrain render was scored, DINOv2 bits rise by $+0.054$ $[+0.018, +0.091]$. %

\section{The separated video decoder on validation and test clips}
\label{sec:supp-sepvideo}
This appendix backs \cref{sec:sepvideo}. It describes how the decoder renders and how it was scored.

\paragraph{Rendering.}
The renderer is Stable Diffusion 1.5 with the AnimateDiff motion module, both frozen. It is conditioned on the 8 tokens that the base adapter of \cref{sec:septest} makes from the unit-norm SigLIP~2 readout, with guidance scale 6 and 25 DDIM steps.
It edits the 16 frames of the training clip nearest to the readout in SigLIP~2 space, 8 per second over the clip's 2 seconds. It keeps the 6 frames at the times of the NEURONS ground truth.
Each video is scored with the DINOv2 and CLIP bits of the mean of its six frame embeddings. \emph{Matched-motion bits} are the bits of its motion descriptor among the clip and the 30 other-scene clips most alike in true content.

\paragraph{Choices and test.}
Strength 0.8 was chosen over 0.6 on every sixth deduplicated validation clip, 360 pooled, by DINOv2 bits (0.584 against 0.496). Every second test clip was rendered once, 600 per subject, each from one subject's readout. The adapter was fitted on all training clips, the gallery is all 4{,}320 training clips, and the seed is 7000 plus the clip. On the protocol's $N$-way metrics the edit is above NEURONS on frame 2-way, $+0.017$ $[+0.009, +0.025]$, and on the other three metrics the intervals of the difference include zero.
Every output, including the references, is scored with all test clips of other scenes as candidates and a temperature cross-fitted between test movies 1 and 2 and movies 3 to 5.%

\begin{figure*}[tp]
\centering
\scriptsize
\begin{tabular}{@{}r@{\hspace{6pt}}l@{}}
Viewed clip & \raisebox{-0.5\height}{\includegraphics[width=0.74\linewidth]{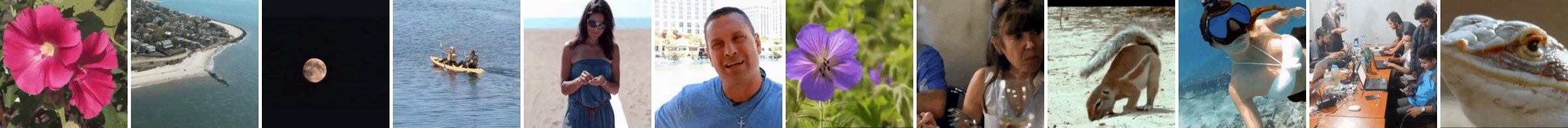}} \\[2pt]
NEURONS, subject 1 & \raisebox{-0.5\height}{\includegraphics[width=0.74\linewidth]{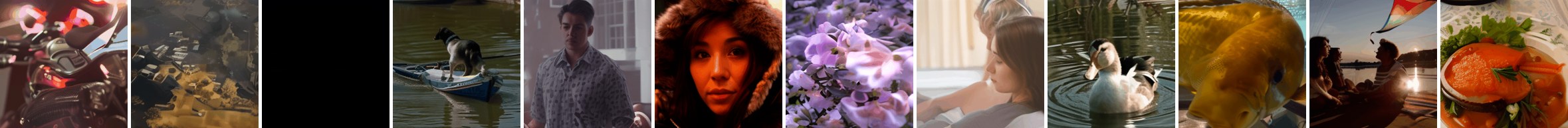}} \\[2pt]
Retrieve-then-generate, subject 1 & \raisebox{-0.5\height}{\includegraphics[width=0.74\linewidth]{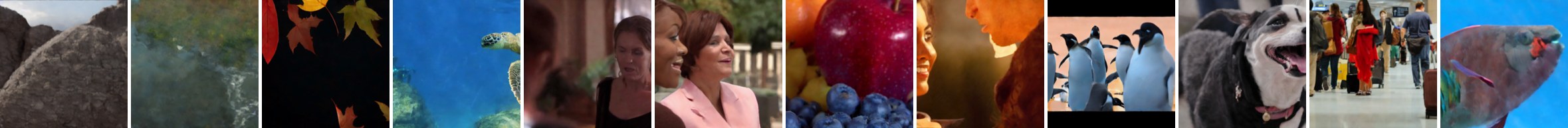}} \\[2pt]
Subject 1, from noise & \raisebox{-0.5\height}{\includegraphics[width=0.74\linewidth]{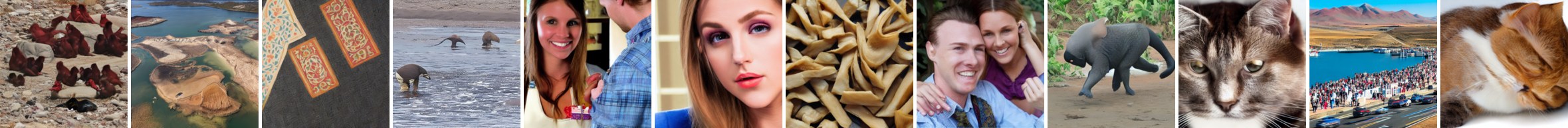}} \\[2pt]
Subject 1, from nearest frame & \raisebox{-0.5\height}{\includegraphics[width=0.74\linewidth]{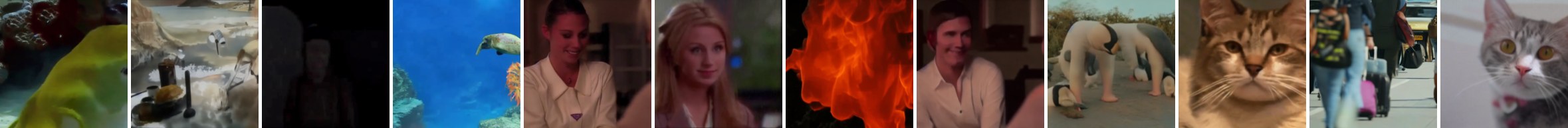}} \\[2pt]
Subject 1, nearest-clip edit & \raisebox{-0.5\height}{\includegraphics[width=0.74\linewidth]{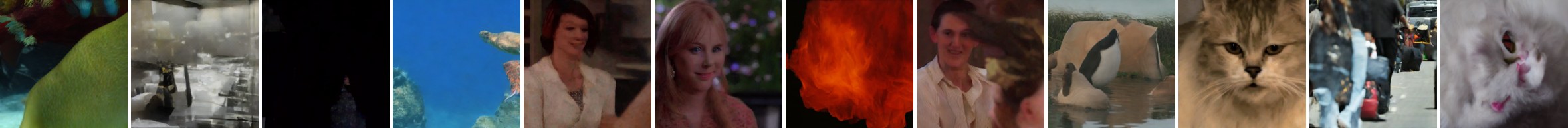}} \\[2pt]
3 brains, from noise & \raisebox{-0.5\height}{\includegraphics[width=0.74\linewidth]{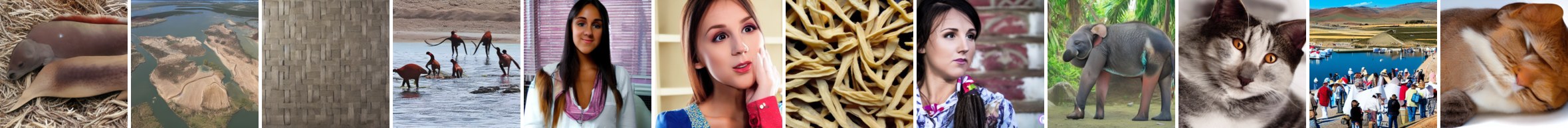}} \\[2pt]
3 brains, from nearest frame & \raisebox{-0.5\height}{\includegraphics[width=0.74\linewidth]{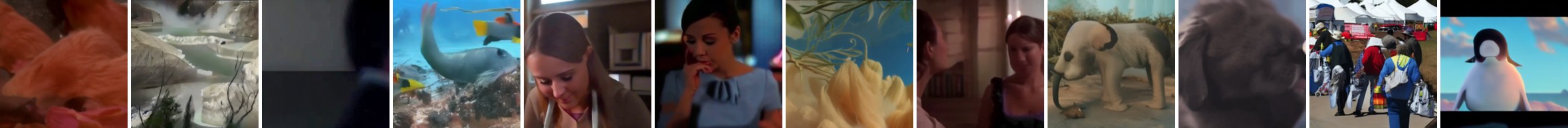}} \\[2pt]
Subject 1, decoded layout & \raisebox{-0.5\height}{\includegraphics[width=0.74\linewidth]{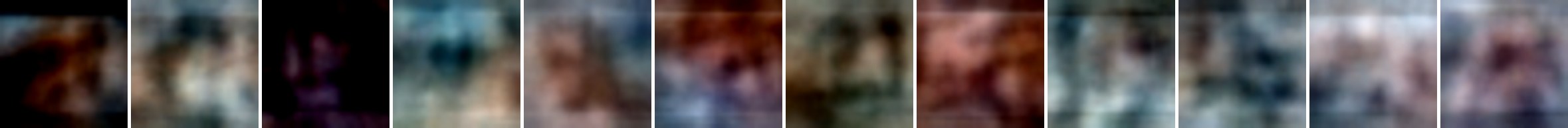}} \\[2pt]
3 brains, decoded layout & \raisebox{-0.5\height}{\includegraphics[width=0.74\linewidth]{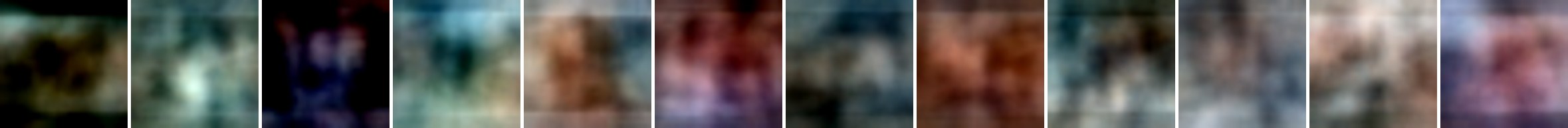}} \\[2pt]
3 brains, from the layout & \raisebox{-0.5\height}{\includegraphics[width=0.74\linewidth]{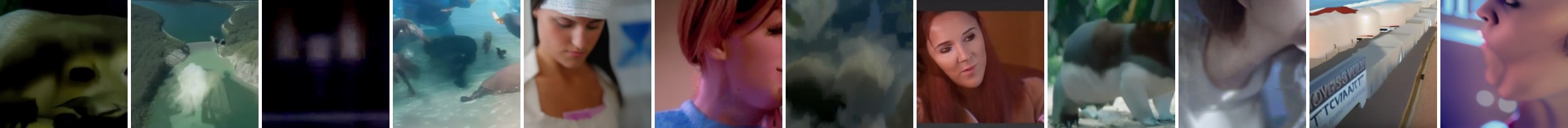}} \\[2pt]
3 brains, nearest-clip edit & \raisebox{-0.5\height}{\includegraphics[width=0.74\linewidth]{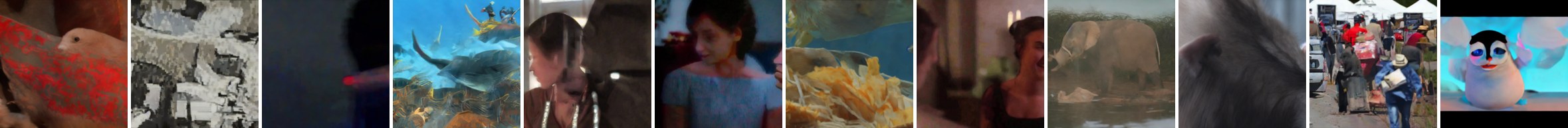}} \\
\end{tabular}
\caption{\textbf{Test frames of every decoder, CC2017, clips 0 to 550.} Each column is one test clip: clips 0, 50, \ldots, 550, the first twelve of every 50th test clip, chosen by rule and not by appearance (the main paper's Fig.~4 shows every 200th). Rows, the third of the six scored frames: the viewed clip; NEURONS, subject 1; the retrieve-then-generate decoder of \cref{sec:generation}, subject 1, first seed; the separated renderer given subject 1's readout, from noise and from the nearest training frame (\cref{sec:septest}); the nearest-clip edit of subject 1 (\cref{sec:sepvideo}); the separated renderer given the three subjects' averaged readout, from noise and from the nearest training frame (\cref{sec:supp-seppool}); the start images decoded from subject 1's fMRI and from the three subjects' fMRI (\cref{sec:supp-layout}); the render from the averaged start image with the averaged readout; and the nearest-clip edit of the averaged readout. Rows that start from a training clip edit the clip nearest to the readout, so the renders from the nearest frame and the video of the same readout often show the same scene.}
\label{fig:qualtestsupp1}
\end{figure*}

\begin{figure*}[tp]
\centering
\scriptsize
\begin{tabular}{@{}r@{\hspace{6pt}}l@{}}
Viewed clip & \raisebox{-0.5\height}{\includegraphics[width=0.74\linewidth]{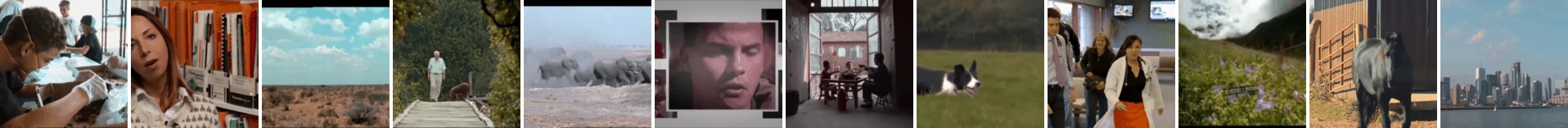}} \\[2pt]
NEURONS, subject 1 & \raisebox{-0.5\height}{\includegraphics[width=0.74\linewidth]{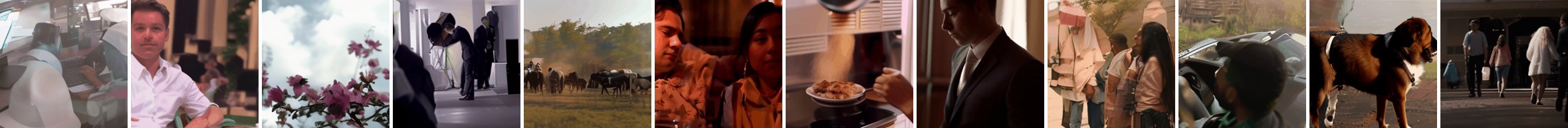}} \\[2pt]
Retrieve-then-generate, subject 1 & \raisebox{-0.5\height}{\includegraphics[width=0.74\linewidth]{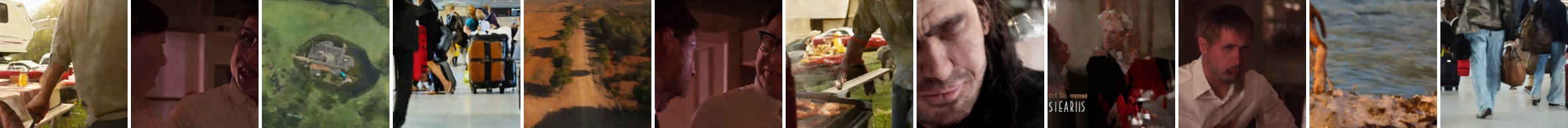}} \\[2pt]
Subject 1, from noise & \raisebox{-0.5\height}{\includegraphics[width=0.74\linewidth]{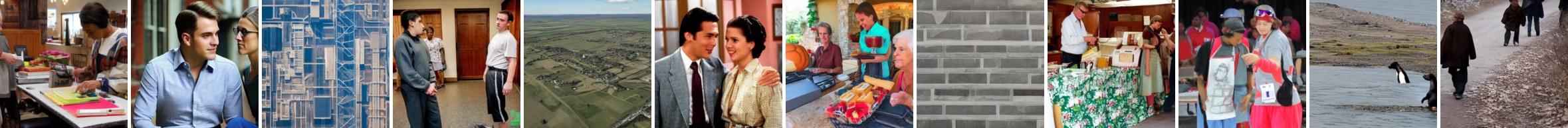}} \\[2pt]
Subject 1, from nearest frame & \raisebox{-0.5\height}{\includegraphics[width=0.74\linewidth]{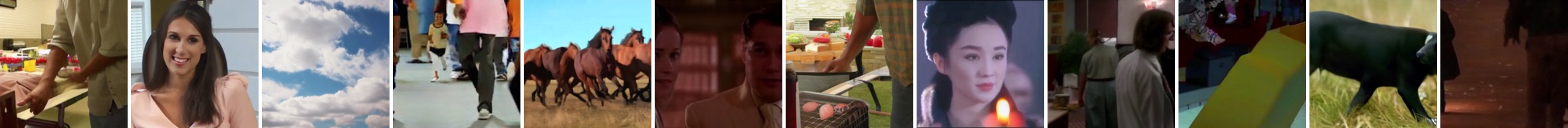}} \\[2pt]
Subject 1, nearest-clip edit & \raisebox{-0.5\height}{\includegraphics[width=0.74\linewidth]{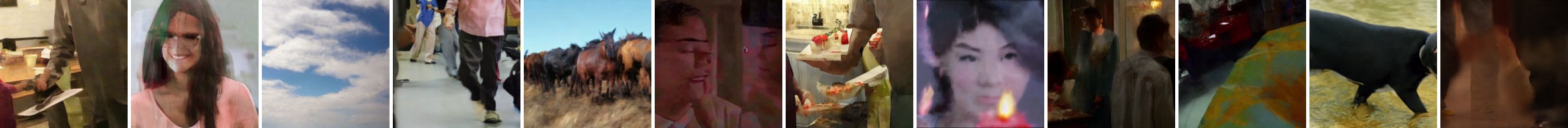}} \\[2pt]
3 brains, from noise & \raisebox{-0.5\height}{\includegraphics[width=0.74\linewidth]{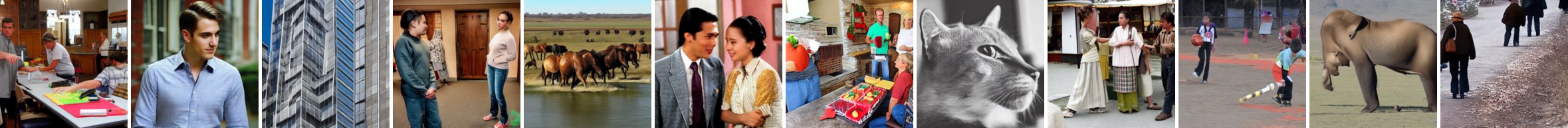}} \\[2pt]
3 brains, from nearest frame & \raisebox{-0.5\height}{\includegraphics[width=0.74\linewidth]{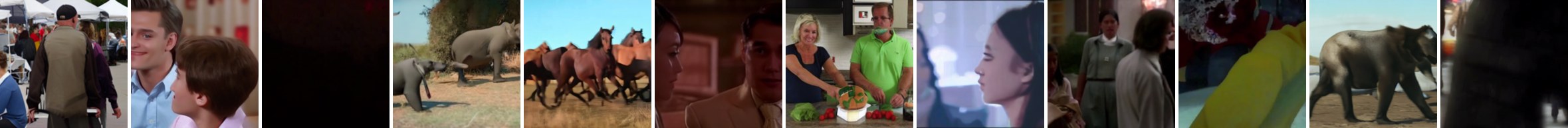}} \\[2pt]
Subject 1, decoded layout & \raisebox{-0.5\height}{\includegraphics[width=0.74\linewidth]{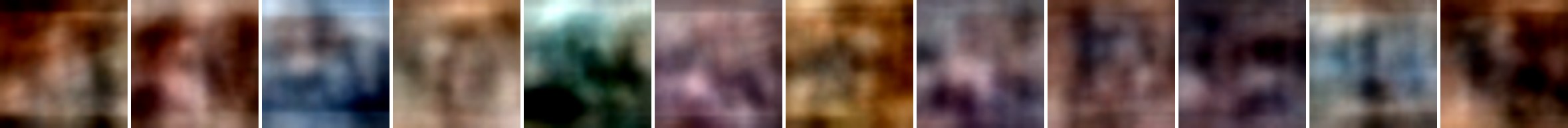}} \\[2pt]
3 brains, decoded layout & \raisebox{-0.5\height}{\includegraphics[width=0.74\linewidth]{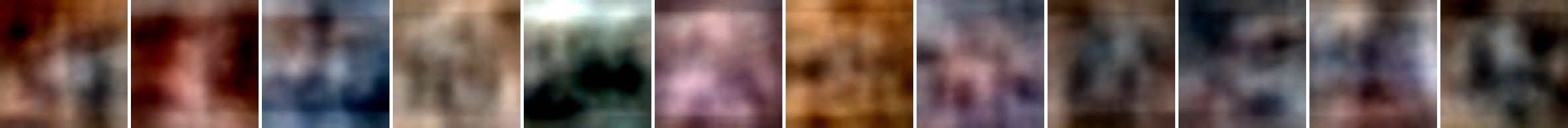}} \\[2pt]
3 brains, from the layout & \raisebox{-0.5\height}{\includegraphics[width=0.74\linewidth]{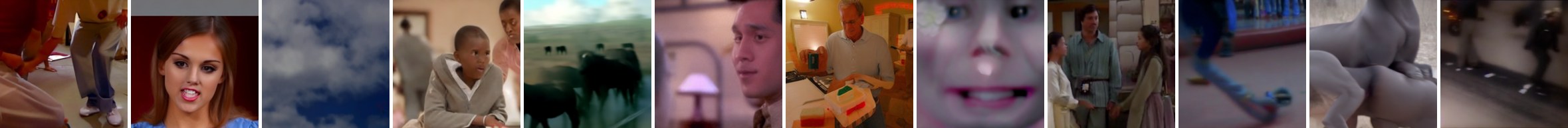}} \\[2pt]
3 brains, nearest-clip edit & \raisebox{-0.5\height}{\includegraphics[width=0.74\linewidth]{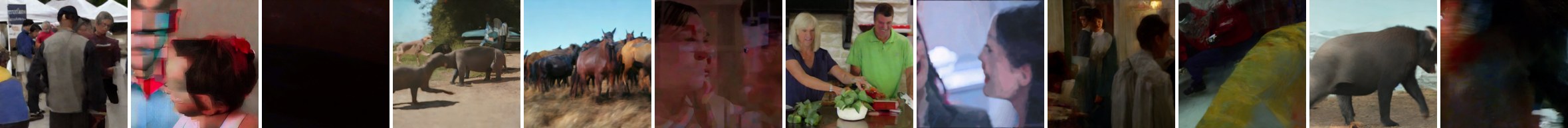}} \\
\end{tabular}
\caption{\textbf{Test frames of every decoder, CC2017, clips 600 to 1150.} As \cref{fig:qualtestsupp1}, for clips 600, 650, \ldots, 1150, the other twelve clips of the sheet.}
\label{fig:qualtestsupp2}
\end{figure*}

\begin{figure*}[tp]
\centering
\scriptsize
\begin{tabular}{@{}r@{\hspace{5pt}}c@{\hspace{6pt}}c@{}}
 & Clip 0, test movie 1 & Clip 300, test movie 2 \\[1pt]
Viewed clip & \raisebox{-0.5\height}{\includegraphics[width=0.425\linewidth]{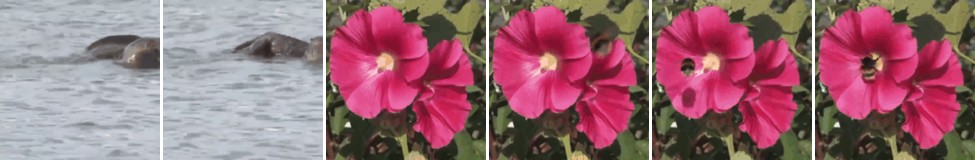}} & \raisebox{-0.5\height}{\includegraphics[width=0.425\linewidth]{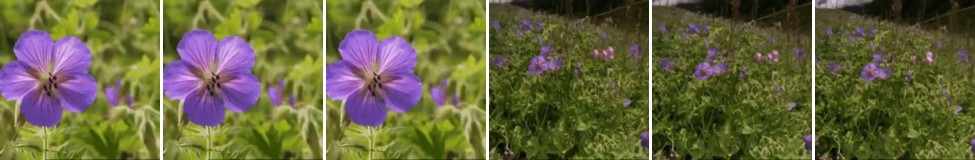}} \\[1pt]
NEURONS & \raisebox{-0.5\height}{\includegraphics[width=0.425\linewidth]{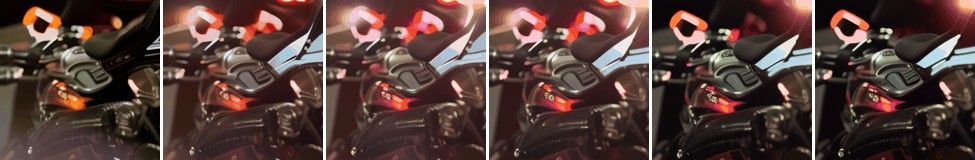}} & \raisebox{-0.5\height}{\includegraphics[width=0.425\linewidth]{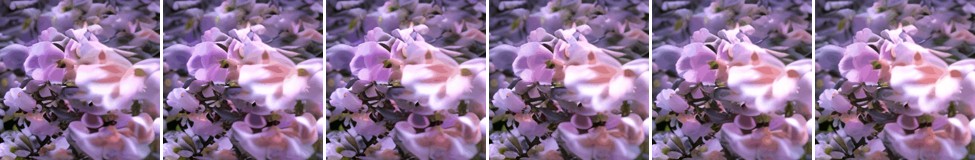}} \\[1pt]
Nearest-clip edit & \raisebox{-0.5\height}{\includegraphics[width=0.425\linewidth]{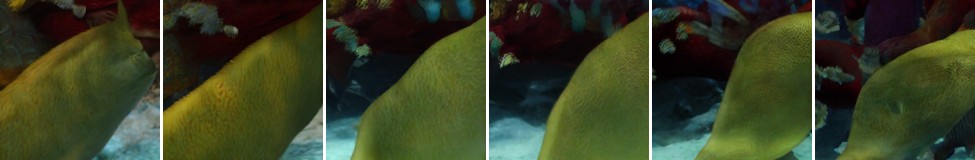}} & \raisebox{-0.5\height}{\includegraphics[width=0.425\linewidth]{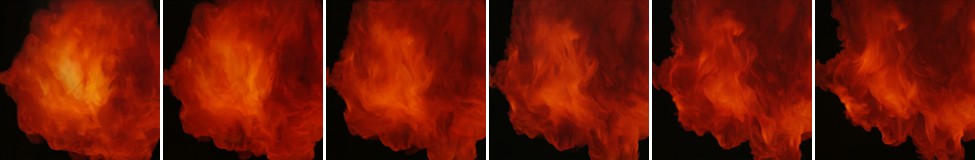}} \\[1pt]
Its training clip & \raisebox{-0.5\height}{\includegraphics[width=0.425\linewidth]{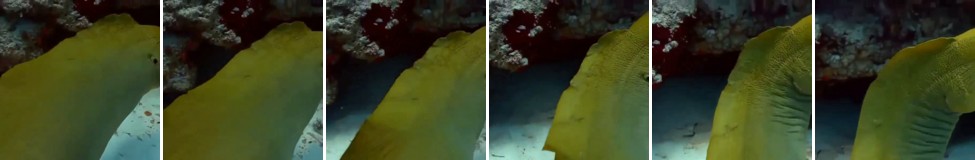}} & \raisebox{-0.5\height}{\includegraphics[width=0.425\linewidth]{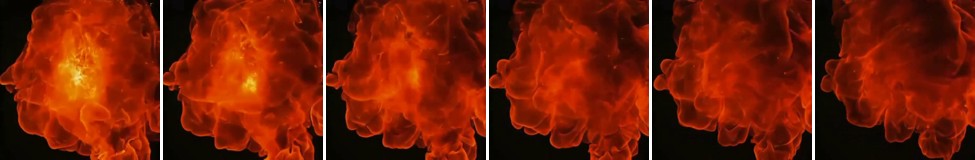}} \\[1pt]
Retrieve-then-generate & \raisebox{-0.5\height}{\includegraphics[width=0.425\linewidth]{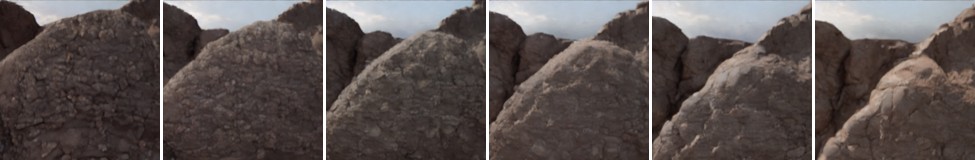}} & \raisebox{-0.5\height}{\includegraphics[width=0.425\linewidth]{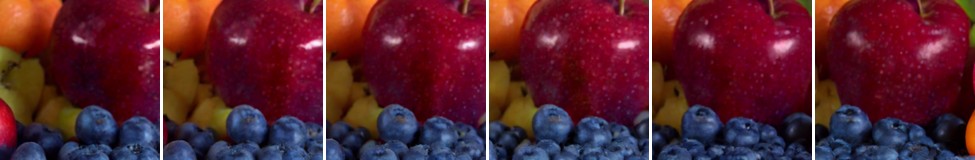}} \\[5pt]
 & Clip 600, test movie 3 & Clip 900, test movie 4 \\[1pt]
Viewed clip & \raisebox{-0.5\height}{\includegraphics[width=0.425\linewidth]{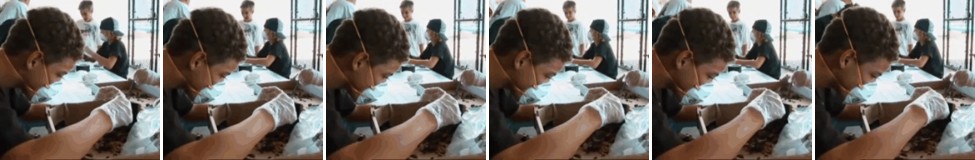}} & \raisebox{-0.5\height}{\includegraphics[width=0.425\linewidth]{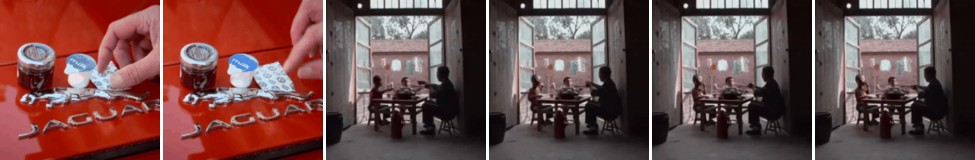}} \\[1pt]
NEURONS & \raisebox{-0.5\height}{\includegraphics[width=0.425\linewidth]{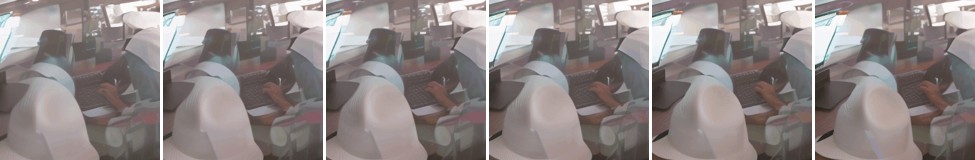}} & \raisebox{-0.5\height}{\includegraphics[width=0.425\linewidth]{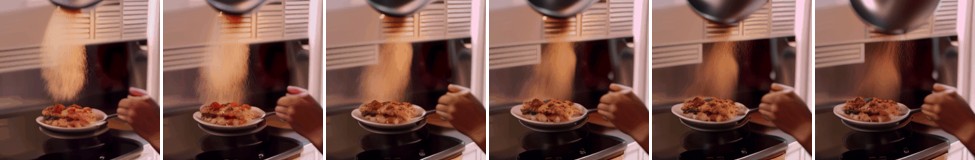}} \\[1pt]
Nearest-clip edit & \raisebox{-0.5\height}{\includegraphics[width=0.425\linewidth]{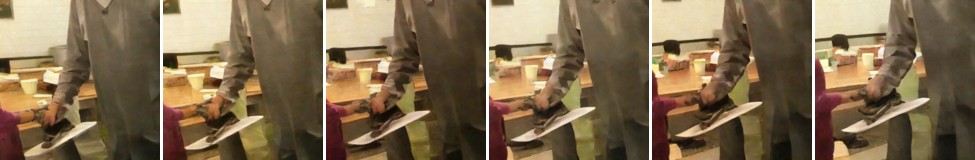}} & \raisebox{-0.5\height}{\includegraphics[width=0.425\linewidth]{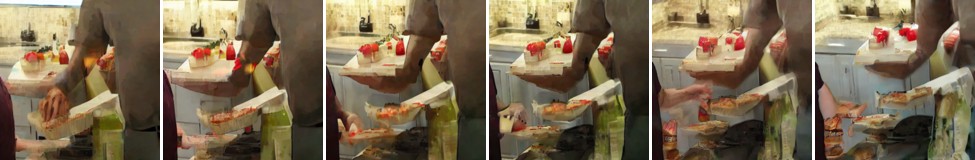}} \\[1pt]
Its training clip & \raisebox{-0.5\height}{\includegraphics[width=0.425\linewidth]{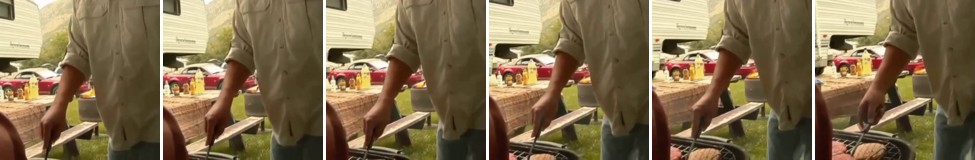}} & \raisebox{-0.5\height}{\includegraphics[width=0.425\linewidth]{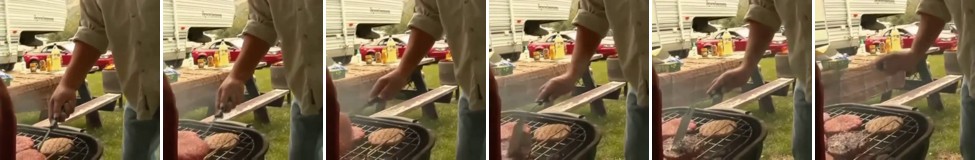}} \\[1pt]
Retrieve-then-generate & \raisebox{-0.5\height}{\includegraphics[width=0.425\linewidth]{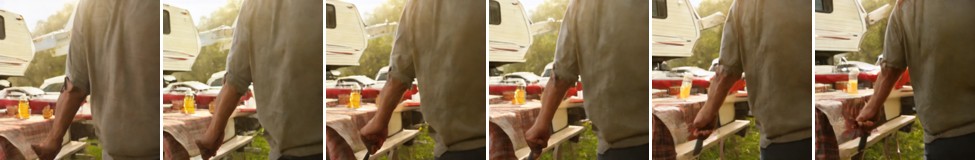}} & \raisebox{-0.5\height}{\includegraphics[width=0.425\linewidth]{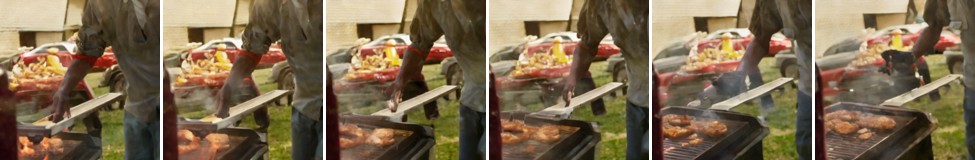}} \\[1pt]
\end{tabular}
\caption{\textbf{Test videos over time, subject 1.} Each strip shows the six scored frames of one output, left to right over the two seconds of a clip, at the times of the ground-truth frames. The clips are 0, 300, 600 and 900, every 300th test clip, one from each of test movies 1 to 4, fixed by rule before any frame was looked at. Rows: the viewed clip (NEURONS' subject-1 ground-truth panel); NEURONS, subject 1; the nearest-clip edit of \cref{sec:sepvideo}; the training clip that it edits; retrieve-then-generate, first seed (\cref{sec:generation}). Three of the four viewed clips contain a cut, 0, 300 and 900; no output shows a cut, and each output stays in one scene for the two seconds, with NEURONS' frames changing little in clips 300 and 600. In clip 300, a purple flower and then a field of purple flowers, NEURONS shows purple flowers, the edit and its training clip show fire, and retrieve-then-generate shows fruit. In clip 0, water with rocks and then a pink flower, no output shows water or a flower: NEURONS shows machine parts, the edit and its training clip a green eel underwater, retrieve-then-generate rocks. In clip 600, a person in a mask and gloves working at a table with others behind, the edit shows a man at an indoor table, its training clip and retrieve-then-generate a man at an outdoor grill, and NEURONS a pale scene of people at desks. In clip 900, small objects placed on a red car and then people at a table by a window, NEURONS shows food being seasoned, the edit food on a kitchen counter, and its training clip and retrieve-then-generate a man grilling outdoors; the training clips edited for clips 600 and 900 are neighbouring clips of one training movie. The edit follows the layout and motion of the clip it edits and changes its setting, as in clips 600 and 900, where the outdoor grill becomes an indoor table and a kitchen counter.}
\label{fig:strips}
\end{figure*}

\paragraph{Test frames.}
\Cref{fig:qualtestsupp1,fig:qualtestsupp2} show the third scored frame of every decoder for every 50th test clip of subject 1, and \cref{fig:strips} all six frames of four test videos. The clips are fixed by rule, not chosen by appearance: every 50th test clip, and every 300th test clip for the strips.

The edits in \cref{fig:strips} can inherit motion from the retrieved clip. When an object appears in all three clips, we could track it with ReSight~\cite{aryashad2026resightagentictrackingreferring} and compare trajectories frame by frame~\cite{zhang2025motionpro}. Does the object in the reconstruction follow the path seen by the subject or the one in the retrieved clip?

\section{How robust are the separated decoder's test comparisons?}
\label{sec:supp-robust}
\renewcommand{\dbltopfraction}{0.95}
This appendix backs the main paper's statements on the separated decoder's test comparisons (Sec.~5). It recomputes claim 1 in other feature spaces, under variants of the bits measure and over blocks shared by the subjects. Two of the spaces, CLIP ViT-L/14 and ResNet-18, are used by no decoder, metric or setting. Each analysis and its reading were written before its numbers existed, and none changes a rule or a claim.

\pintab{66}
\begin{table*}[t]
\centering
\scriptsize
\setlength{\tabcolsep}{4pt}
\begin{tabular}{@{}llccl@{}}
\toprule
Space & Critic & Even clips & Odd clips & Odd-clip decision \\
\midrule
DINOv2 & fixed (claim 1) & $+0.178$ \ci{+0.075}{+0.283} & $+0.261$ \ci{+0.142}{+0.377} & \confirmed \\
CLIP B/32 & fixed & $+0.065$ \ci{-0.050}{+0.178} & $+0.064$ \ci{-0.057}{+0.182} & descriptive \\
CLIP B/32 & learned (LI) & $+0.155$ \ci{+0.047}{+0.261} & $+0.127$ \ci{+0.005}{+0.242} & descriptive \\
CLIP L/14 & fixed & $+0.052$ \ci{-0.065}{+0.167} & $+0.084$ \ci{-0.035}{+0.195} & descriptive \\
CLIP L/14 & learned (LI) & $+0.181$ \ci{+0.076}{+0.299} & $+0.202$ \ci{+0.087}{+0.312} & \confirmed, as predicted \\
ResNet-18 & fixed & $+0.064$ \ci{-0.081}{+0.206} & $+0.088$ \ci{-0.059}{+0.229} & descriptive \\
ResNet-18 & learned (LI) & $+0.072$ \ci{-0.071}{+0.213} & $+0.096$ \ci{-0.042}{+0.221} & \textcolor{vgrey}{$\times$\,not confirmed}, as predicted \\
\bottomrule
\end{tabular}
\caption{\textbf{Claim 1 in other feature spaces and under other critics, CC2017 test clips.} Nearest-clip edit minus NEURONS in identification bits, 99\% intervals over blocks of 30 clips shared by the three subjects. The learned critic LI (a linear map shrunk toward the identity) is cross-fitted between test movies 1 and 2 and movies 3 to 5 (\cref{sec:bits}). CLIP ViT-L/14 and ResNet-18 are used by no decoder, metric or choice of settings. The two odd-clip confirmations were fixed before any odd-clip render (Holm within five and within two claims), with the recorded prediction that the lead is confirmed in CLIP L/14 and not in ResNet-18. The prediction held.}
\label{tab:t1sens}
\end{table*}

\pintab{68}
\begin{table*}[t]
\centering
\scriptsize
\setlength{\tabcolsep}{2.5pt}
\fitwidth{%
\begin{tabular}{lcccccc}
\toprule
 &  & Each subject's & \multicolumn{3}{c}{Blocks shared by the three subjects} & Leave one \\
\cmidrule(lr){4-6}
Comparison & Mean & blocks of 30 & 30 clips & 120 clips & Automatic & movie out \\
\midrule
\multicolumn{7}{l}{\emph{Controlled test, renders against own unconditional tokens, DINOv2 bits, from noise}} \\
From scratch $-$ separated (C17b) & $-0.197$ & \ci{-0.268}{-0.125} & \ci{-0.279}{-0.118} & \ci{-0.282}{-0.116} & \ci{-0.280}{-0.115} & \ci{-0.393}{+0.000} \\
Posterior sample (uncalibrated) $-$ separated & $-0.496$ & \ci{-0.574}{-0.418} & \ci{-0.599}{-0.400} & \ci{-0.621}{-0.399} & \ci{-0.596}{-0.398} & \ci{-0.730}{-0.263} \\
\multicolumn{7}{l}{\emph{Controlled test, renders against own unconditional tokens, DINOv2 bits, from the nearest frame}} \\
From scratch $-$ separated (C17b) & $-0.071$ & \ci{-0.115}{-0.026} & \ci{-0.119}{-0.017} & \ci{-0.107}{-0.034} & \ci{-0.119}{-0.017} & \ci{-0.144}{+0.002} \\
Posterior sample (uncalibrated) $-$ separated & $-0.244$ & \ci{-0.308}{-0.177} & \ci{-0.321}{-0.168} & \ci{-0.299}{-0.171} & \ci{-0.321}{-0.167} & \ci{-0.369}{-0.120} \\
\multicolumn{7}{l}{\emph{Nearest-clip edit minus the row, CC2017 test videos}} \\
NEURONS, DINOv2 bits (T1) & $+0.178$ & \ci{+0.091}{+0.269} & \ci{+0.075}{+0.283} & \ci{+0.092}{+0.286} & \ci{+0.075}{+0.280} & \ci{+0.045}{+0.311} \\
NEURONS, matched-motion bits (T2, first condition) & $+0.060$ & \ci{+0.028}{+0.093} & \ci{+0.013}{+0.111} & \ci{+0.008}{+0.132} & \ci{+0.014}{+0.113} & \ci{-0.036}{+0.156} \\
Retrieve-then-generate, DINOv2 bits (T3), 95\% & $+0.153$ & \ci{+0.090}{+0.214} & \ci{+0.079}{+0.231} & \ci{+0.075}{+0.229} & \ci{+0.079}{+0.230} & \ci{+0.002}{+0.303} \\
Mind-Animator, DINOv2 bits & $+0.532$ & \ci{+0.433}{+0.636} & \ci{+0.395}{+0.675} & \ci{+0.449}{+0.610} & \ci{+0.397}{+0.671} & \ci{+0.327}{+0.738} \\
Decoded layout minus the nearest training frame, pixel bits (claim) & $+0.305$ & \ci{+0.237}{+0.373} & \ci{+0.210}{+0.400} & \ci{+0.210}{+0.404} & \ci{+0.212}{+0.398} & \ci{+0.088}{+0.523} \\
\bottomrule
\end{tabular}%
}
\caption{\textbf{Dependence between subjects: pooled test comparisons under other resampling schemes, CC2017.} Every second test clip, 600 per subject, pooled over the three subjects who saw the same clips, 99\% intervals unless a row names 95\%. The first column resamples each subject's blocks of 30 clips separately, the scheme fixed with the claims of the video decoder and the decoded layout. The claims of the controlled test were fixed with shared blocks of 30 clips. The next columns resample shared blocks of 30 and 120 clips and of the automatic length, and the last leaves out one test movie at a time. Each column is a new draw, so bounds differ from those reported elsewhere by Monte Carlo error.}
\label{tab:depcheck}
\end{table*}

In DINOv2, claim 1 holds under temperatures twice and three times the cross-fitted ones and under NEURONS' temperatures. It also holds for the cosine of raw features, with all test clips and with the other four movies as candidates. It also holds under three other estimators, with 99\% intervals of $+0.208$ $[+0.101, +0.311]$ for an output-centred critic, $+0.042$ $[+0.020, +0.064]$ in pairwise identification, and $+0.403$ $[+0.113, +0.638]$ and $+0.267$ $[+0.068, +0.529]$ for a held-out Gaussian estimate from canonical correlations on 20 and 50 principal directions.
The three CC2017 subjects saw the same clips, so \cref{tab:depcheck} recomputes the pooled intervals over blocks shared by the subjects and with a jackknife over the five test movies. Claim 1, claim 3, the pixel-bit claim of the decoded layout and the comparison with Mind-Animator keep their side of zero under every shared-block scheme. So does the posterior sample in the controlled test.
\Cref{tab:ledger} lists the claims of the separation experiments that bear on the main paper, each fixed before its test data were scored. Of the 27 tested claims, 21 hold.
\renewcommand{\dbltopfraction}{0.7}

\pintab{72}
\begin{table*}[!t]
\centering
\scriptsize
\setlength{\tabcolsep}{3pt}\renewcommand{\arraystretch}{0.92}
\begin{tabular}{@{}L{0.15\textwidth}L{0.03\textwidth}L{0.46\textwidth}L{0.31\textwidth}@{}}
\toprule
Rule and date & Tier & Claim about test clips & Outcome \\
\midrule
\raggedright Single-frame test, Oct 18 & A & \raggedright Single frames edited from the nearest training frame carry more DINOv2 bits than that frame and NEURONS (95\%) & \raggedright Both hold \tabularnewline
\raggedright Part 1, Oct 24 & B & \raggedright Readout FT, from scratch and posterior sample each below the separated renderer, from noise and from the nearest frame & \raggedright All three hold. Readout-FT and from-scratch claims superseded by part 17 \tabularnewline
\raggedright Part 2, Oct 24 & B & \raggedright T1: nearest-clip edit videos carry more DINOv2 bits than NEURONS & \raggedright Holds \tabularnewline
\raggedright Part 2 & B & \raggedright T2: more matched-motion bits than NEURONS, and at least 0.116 of them & \raggedright Does not hold on the second condition, 0.029 \tabularnewline
\raggedright Part 2 & B & \raggedright T3: more bits than retrieve-then-generate videos (95\%) & \raggedright Holds \tabularnewline
\raggedright Part 4, Oct 24 & B & \raggedright Averaged readout of three subjects above the mean single-subject render & \raggedright Holds \tabularnewline
\raggedright Part 7, Oct 24 & B & \raggedright Videos from the averaged readout above the mean single-subject video & \raggedright Holds \tabularnewline
\raggedright Part 10, Oct 24 & A & \raggedright Renders from the decoded start image carry more pixel bits than the nearest training frame & \raggedright Holds \tabularnewline
\raggedright Part 11, Oct 25 & B & \raggedright Averaged layouts and readouts above the mean single-subject render & \raggedright Both hold \tabularnewline
\raggedright Part 16, Oct 25 & B & \raggedright From-scratch renders keep at least half of the separated renders' correlation on the five strongest directions (95\%) & \raggedright Holds \tabularnewline
\raggedright Part 17, Oct 26 & B & \raggedright C17a: readout FT $-$ separated and $-$ clean FT below zero. C17b: from scratch $-$ separated below zero. Both modes & \raggedright C17a does not hold on readout FT $-$ separated (at the boundary from noise) and holds on readout FT $-$ clean FT. C17b holds \tabularnewline
\raggedright Part 18, Oct 26 & C & \raggedright Validation only: the averaged readout raises readout FT and from scratch over single-subject renders (95\%) & \raggedright Holds for both \tabularnewline
\raggedright Part 19, Oct 26 & B & \raggedright Three runs per arm, both modes: C19b from scratch, C19a readout FT, C19p calibrated posterior, each below base. C19a$'$ readout FT below clean FT & \raggedright C19b, C19a$'$ and C19p hold. C19a does not hold from the nearest frame \tabularnewline
\raggedright Part 20, Oct 26 & B & \raggedright Odd test clips, Holm within five: O1 T1, O2 T3, O3 from scratch below separated, O4 calibrated posterior below separated, both modes, O5 part 7 & \raggedright O1, O2, O4, O5 confirmed. O3 holds from noise only \tabularnewline
\raggedright Part 21, Oct 26 & B & \raggedright Tuned on validation clips, each below base in both modes: C21b from scratch, C21a readout FT & \raggedright C21b holds. C21a does not hold from noise \tabularnewline
\raggedright Part 22, Oct 27 & B & \raggedright Odd test clips, critic LI, Holm within two: H1 T1 in CLIP ViT-L/14, H2 T1 in ResNet-18 & \raggedright H1 confirmed. H2 not confirmed, as predicted \tabularnewline
\midrule
\raggedright Released decoders, Oct 25 & B & \raggedright The nearest-clip edit videos carry more DINOv2 bits than those of Mind-Animator and of SemVideo & \raggedright Both hold \tabularnewline
\raggedright CineBrain, Oct 24 & B & \raggedright Single frames and videos carry clip information and more than \CSstar{} (95\%), also at the preferred lag & \raggedright First part does not hold at the documented pairing, the second holds (the video at the boundary). At the preferred lag, holds \tabularnewline
\raggedright Robustness of claim 1, Oct 26 & B & \raggedright T1 in other spaces, under variants of the bits measure and under three other estimators & \raggedright Holds in neither space with the fixed critic. Holds under all three other estimators in DINOv2. The variants of the bits measure do not all keep the lead. Every claim keeps its outcome over shared blocks \tabularnewline
\midrule
\multicolumn{4}{@{}l}{\emph{The audit and the bits measure}} \tabularnewline
\raggedright \CSstar{} on all test clips, Oct 11, after the first 100 clips per subject and before the rest were scored & B & \raggedright No measurable brain gain on a metric only if its interval includes zero; a share of the gain ceiling as large as NEURONS' ruled out only if the share's upper end lies below NEURONS' smallest; the linear decoder ahead only if the paired interval excludes zero; a published value outside our interval not reproduced & \raggedright No measurable gain on any of six metrics, per subject and pooled (\cref{tab:stage2full}); a share like NEURONS' ruled out on all four $N$-way metrics; the linear decoder ahead, pooled, on video 50-way, both frame metrics and identification; published scores not reproduced except subject 3's video 50-way (\cref{tab:repro}) \tabularnewline
\raggedright Normalisation mismatch, Oct 16 & B & \raggedright A normalisation mismatch alone erases the linear decoder's clip information; raw scores do not register it (95\%) & \raggedright The first holds (\cref{sec:supp-ridge}); the second fails \tabularnewline
\raggedright CineBrain power, Oct 16 & B & \raggedright All test clips detect NEURONS' smallest share of the gain ceiling with 80\% power & \raggedright Holds on all four $N$-way metrics (\cref{sec:supp-power}) \tabularnewline
\raggedright Bits measure, Oct 15 & B & \raggedright The bits measure is usable in a space if the fixed training clip has bits within 0.02 of zero and the ground truth the most & \raggedright Usable in DINOv2, CLIP and ViT space, not in VideoMAE space \tabularnewline
\raggedright Bits validation, Oct 15 & A & \raggedright On synthetic decoders the estimate stays below the true information and rises with it & \raggedright The first holds in four spaces; the second in DINOv2 and CLIP space, not in VideoMAE and ViT space (\cref{sec:supp-bits}) \tabularnewline
\midrule
\multicolumn{4}{@{}l}{\emph{The second pipeline, in its protocol file; its rules, not rerun by us}} \tabularnewline
\raggedright Friends retrieval, before any script read season 6 brain data & A & \raggedright Per stretch of season 6, Holm-adjusted rotation $p$ below 0.05 over three spaces and CLIP identification gain at or above the floor, for four one-subject decoders and their mean & \raggedright Pass in 50 of 50 stretches at 540 clips and 49 of 50 at 135 (\cref{tab:friends}) \tabularnewline
\raggedright Friends videos, before rendering, after the retrieval results & B & \raggedright The same rule for one subject's SANA-WM videos on 135 clips, and not for the same frames in random order & \raggedright Pass; the control fails (\cref{tab:sanawm}) \tabularnewline
\bottomrule
\end{tabular}
\caption{\textbf{Claims about test clips fixed before their test data were scored.} Each rule was recorded with its date before the test data it concerns were scored. First two parts: the separation experiments. Last two parts: the audit and the bits measure, and the second pipeline, with the interval level of the rule, 99\% where none is named. In the first two parts, claims concern DINOv2 bits pooled over the three CC2017 subjects with 99\% intervals over each subject's blocks of 30 clips, unless a level is named. T1 to T3 are claims 1 to 3 of \cref{sec:sepvideo}: T1 content (nearest-clip edit against NEURONS in DINOv2 bits), T2 motion, T3 against retrieve-then-generate. C17a and C17b are the readout fine-tune and the from-scratch arm of the controlled test (\cref{sec:septest}). FT is fine-tune. On CineBrain the claims concern the two subjects, with blocks of ten clips. The Holm family fixed before part 19 leaves that part out. Its 14 claims all survive at 1\%. Parts 20 and 22 have their own Holm families, of five and of two. Of the 27 tested claims of the separation experiments, 21 hold. The headline claim T1 (content) holds and is confirmed on the odd clips, and the motion claim T2 does not hold.}
\label{tab:ledger}
\end{table*}%

\section{The linear decoder on CineBrain in detail}
\label{sec:supp-ridge}

This appendix backs the main paper's statement (Sec.~4.1) that the released CineBrain fMRI carries stimulus-locked signal after standardisation within each run.
A kernel ridge regression on fMRI standardised within each run identifies the viewed clip at 0.581 with $[0.557,0.605]$ for subject 2 and 0.613 with $[0.587,0.637]$ for subject 3 (95\% intervals over single clips).
Both are above all 231 circular shifts, with a rotation $p$-value of 0.004.
Pooled over the two subjects it identifies at 0.597 with $[0.567,0.627]$. Fitted the same way and tested on the released values instead, it falls to 0.530 with $[0.498,0.562]$, a paired change of $-0.067$ with $[-0.101,-0.032]$.%

\section{A second, independently written pipeline}
\label{sec:supp-second}
This appendix backs three statements of the main paper. A second pipeline, written independently of ours, ran the released checkpoints and decoders. Its rule gave 1.25\% false alarms on held-out pairs. The pipeline agrees with ours where both measure the same quantity.

\paragraph{The pipeline and its rule.}
The second pipeline has its own code, video reader and scorer. Its measure is pairwise identification of the mean CLIP ViT-L/14 embedding of 16 frames, with VideoMAE and ViT logits as two further spaces (\cref{sec:supp-protocol}). A positive claim needs a Holm-adjusted rotation $p$-value below 0.05 over the three spaces and a CLIP gain at or above the position-matched floor. All 27 quantities that both pipelines measure agree to within 0.011.

\paragraph{Calibration.}
On pairs of footage that carry no signal, the full rule gives 1.25\% false alarms on CineBrain (3 of 240 pairs, 95\% interval 0.3\% to 3.6\%). On Friends it gives 3.0\% and 2.8\% at 135 and 540 clips. The floors are 0.068 and 0.059 on CineBrain at 135 and 540 clips, and 0.050 and 0.044 on Friends. They agree with our calibration in other feature spaces (\cref{tab:calibration}).

\paragraph{Decoders on three CineBrain subjects, and Friends.}
The decoder maps fMRI to an embedding by ridge and retrieves the nearest training clip. The 48 settings cross four choices. The input is the mean of a clip's five volumes or the five side by side. The subjects are subject 5 or the average of subjects 3, 4 and 5. The target is the caption embedding, the CLIP ViT-H video embedding or both. The penalty is one of four values. One setting is chosen by holding out each of the nine training episode pairs in turn. Run once on the 540 test clips, the averaged fMRI of three subjects gains $+0.109$ in CLIP identification (Holm-adjusted $p$ 0.011). The largest position-matched gain is $+0.043$. The decoders and the pass rule were fixed before any season 6 brain data were read, and season 6 was run once (\cref{tab:friends}). On Friends, the video run passes for the one subject tried, and the same frames in random order do not (\cref{tab:sanawm}).

\pintab{79}
\begin{table}[t]
\centering
\scriptsize
\setlength{\tabcolsep}{3pt}
\fitwidth{\begin{tabular}{@{}llccl@{}}
\toprule
Decoder & Input & CLIP gain ($p$) & Holm $p$ & Result \\
\midrule
\multicolumn{5}{@{}l}{\emph{CineBrain, retrieved first frame and its caption}} \\
3 subjects averaged & Real & $+0.131$ (0.007) & 0.022 & Passes \\
3 subjects averaged & Another clip's & $+0.022$ (0.089) & 0.267 & Fails \\
\multicolumn{5}{@{}l}{\emph{Friends, season 6, retrieved first frame, blank caption}} \\
Subject 01 & Real & $+0.126$ (0.0074) & 0.022 & Passes \\
Subject 01 & Random order & $+0.007$ & 0.44 & Fails \\
\bottomrule
\end{tabular}}
\caption{\textbf{A frozen video generator fed a brain-chosen frame, in the second pipeline.} SANA-WM~\cite{zhu2026sanawm}, trained without brain data, starts from the first frame of the clip retrieved by a ridge decoder. Every row uses 135 test clips. Identification gain in CLIP ViT-L/14 space with the one-sided rotation $p$-value (smallest possible 0.007 at 135 clips). Pass: Holm-adjusted $p$ below 0.05 over three spaces and a CLIP gain at or above the floor, 0.068 for CineBrain and 0.050 for Friends. The largest position-matched gain is $+0.046$ on CineBrain and $+0.037$ on Friends. On Friends, retrieval alone gains $+0.179$ on the same clips.}
\label{tab:sanawm}
\end{table}%

\section{Lag curves of the linear decoder}
\label{sec:supp-lag}
This appendix backs the main paper's Sec.~4.1 statement about the best fMRI lag. Cross-validated identification of the ridge retrieval decoder peaks with the fMRI 7 samples (5.6~s) earlier for subject 2, at 0.634 against 0.590 at lag 0. For subject 3 it peaks 6 samples (4.8~s) earlier, at 0.662 against 0.628. On the test clips the chosen lag beats lag 0 by $+0.041$ and $+0.064$.

\section{Ridge decoder and \CSstar{} on the same clips}
\label{sec:supp-same}
This appendix compares \CSstar{} with the ridge decoder on the same clips. On input standardised within each run, ridge retrieval is ahead of \CSstar{} by $+0.055$ with $[+0.011, +0.101]$ on video 50-way. On frame 50-way it is ahead by $+0.036$ with $[+0.001, +0.071]$ (99\% intervals over blocks of ten clips). Subject 3's ridge gains exceed the position-matched floor on five of six measures (\cref{tab:floorapply}).

\section{CC2017: setup and raw scores}
\label{sec:supp-cc}

This appendix backs the main paper's Sec. 4.2.
Our scoring reproduces the NEURONS log to within 0.002, and the brain gain is positive for all seven decoder-subject pairs on all six metrics.
CC2017~\cite{wen2018neural} has 18 training movies and 5 test movies, cut into 2-second clips, which gives 1{,}200 test clips.
NEURONS~\cite{wang2025neurons} releases 6 frames of $256^2$ pixels for subjects 1 to 3, Mind-Animator~\cite{lu2024mindanimator} 8 frames of $512^2$ for subjects 1 to 3, and SemVideo~\cite{yang2026semvideo} 12 frames of $256^2$ for subject 2.
One metric code, our reimplementation of the NEURONS script, scores them all with the $N$-way function of \cref{sec:protocol}, VideoMAE on the clip, ViT on each frame, and its own SSIM and PSNR. NEURONS and Mind-Animator are scored in their own formats, and SemVideo is subsampled to the six frames that match the times of NEURONS' ground-truth frames.
For NEURONS subject 1 we use the released Monte Carlo version of the function. Our scoring then matches the evaluation log of the release to within 0.002 on every metric.

Scoring subject 1 with our code gives 0.856, 0.256, 0.807 and 0.206 on video 2-way, video 50-way, frame 2-way and frame 50-way, and 0.376 SSIM and 9.60 dB PSNR. The evaluation log of the NEURONS release has 0.858, 0.257, 0.806, 0.205, 0.376 and 9.60. The largest difference is 0.002.

\pintab{82}
\begin{table*}[!t]
\centering
\scriptsize
\setlength{\tabcolsep}{2pt}
\fitwidth{%
\begin{tabular}{lcccccc}
\toprule
 & Video 2-way & Video 50-way & Frame 2-way & Frame 50-way & SSIM & PSNR \\
\midrule
NEURONS 1 & $+0.050$ \ci{+0.040}{+0.060} & $+0.135$ \ci{+0.116}{+0.155} & $+0.089$ \ci{+0.079}{+0.099} & $+0.123$ \ci{+0.109}{+0.138} & $+0.018$ \ci{+0.012}{+0.024} & $+0.41$ \ci{+0.32}{+0.51} \\
NEURONS 2 & $+0.062$ \ci{+0.053}{+0.071} & $+0.142$ \ci{+0.122}{+0.162} & $+0.096$ \ci{+0.086}{+0.106} & $+0.138$ \ci{+0.122}{+0.154} & $+0.022$ \ci{+0.016}{+0.029} & $+0.46$ \ci{+0.36}{+0.56} \\
NEURONS 3 & $+0.060$ \ci{+0.051}{+0.069} & $+0.156$ \ci{+0.135}{+0.176} & $+0.102$ \ci{+0.093}{+0.112} & $+0.131$ \ci{+0.116}{+0.147} & $+0.017$ \ci{+0.010}{+0.023} & $+0.37$ \ci{+0.27}{+0.47} \\
\midrule
SemVideo 2 & $+0.059$ \ci{+0.050}{+0.068} & $+0.136$ \ci{+0.117}{+0.155} & $+0.103$ \ci{+0.094}{+0.111} & $+0.140$ \ci{+0.125}{+0.156} & $+0.006$ \ci{+0.002}{+0.010} & $+0.23$ \ci{+0.16}{+0.29} \\
\midrule
Mind-Animator 1 & $+0.031$ \ci{+0.022}{+0.040} & $+0.046$ \ci{+0.030}{+0.063} & $+0.058$ \ci{+0.049}{+0.067} & $+0.077$ \ci{+0.063}{+0.090} & $+0.005$ \ci{+0.001}{+0.009} & $+0.23$ \ci{+0.17}{+0.28} \\
Mind-Animator 2 & $+0.027$ \ci{+0.018}{+0.037} & $+0.053$ \ci{+0.037}{+0.070} & $+0.067$ \ci{+0.059}{+0.076} & $+0.082$ \ci{+0.070}{+0.095} & $+0.007$ \ci{+0.003}{+0.012} & $+0.23$ \ci{+0.17}{+0.29} \\
Mind-Animator 3 & $+0.029$ \ci{+0.020}{+0.039} & $+0.054$ \ci{+0.039}{+0.070} & $+0.078$ \ci{+0.070}{+0.086} & $+0.077$ \ci{+0.066}{+0.089} & $+0.011$ \ci{+0.006}{+0.017} & $+0.27$ \ci{+0.20}{+0.33} \\
\bottomrule
\end{tabular}%
}
\caption{\textbf{Brain gain of the released CC2017 decoders with its interval, all six metrics.} Brackets are 95\% bootstrap intervals over single test clips, 1{,}200 per subject. Mind-Animator is scored in its own format.}
\label{tab:allci}
\end{table*}%

\section{MinD-Video's released sample on CC2017}
\label{sec:supp-mindvideo}

This appendix explains why MinD-Video is left out of the CC2017 comparison.
MinD-Video's repository links only 111, 85 and 168 usable clips of the 1{,}200 test clips for subjects 1 to 3 and does not document how they were chosen.
So we do not rank it against decoders that release every test clip (\cref{sec:audit-cc}).%

\section{The ridge retrieval decoder on CC2017}
\label{sec:supp-ccridge}

A kernel ridge regression maps the NeuroClips~\cite{gong2024neuroclips} fMRI to three target spaces, with each penalty chosen by 6-fold cross-validation over the 18 training movies.
The decoder retrieves the nearest of 4{,}320 training clips.
Pooled over the three subjects, its brain gain exceeds that of NEURONS on the same clips on all four $N$-way metrics, by $+0.019$ to $+0.046$, with intervals above zero also at 99\% over blocks of 30 clips.%

\section{Generating from the retrieved clip: details and ablations}
\label{sec:supp-generation}

The generator is Stable Diffusion 1.5~\cite{rombach2022ldm} with the AnimateDiff adapter v1-5-3~\cite{guo2024animatediff}. It runs in the video-to-video pipeline of the diffusers library (version 0.32.2) in half precision, and nothing is trained or fine-tuned.
The retrieved clip, sampled at 16 frames over its 2~s and resized to $512\times512$, is noised at strength 0.7. Sampling uses DDIM~\cite{song2021ddim} with 20 steps, guidance 7.5 and one fixed negative prompt. The prompt is the caption of the retrieved clip in the NeuroClips release~\cite{gong2024neuroclips}, and the seed is a fixed function of the test clip index.
From the 16 output frames we keep the six nearest to the ground-truth times of NEURONS and resize them to $256\times256$. They are scored with the same code and other-scene shuffle as the brain-free baselines (\cref{sec:supp-cc}).
Over three seeds per test clip, a subject's mean gain has a standard deviation of at most 0.005 on every measure, single seeds differ by less than 0.01, and the video keeps 80\% to 99\% of the gain of its exemplar.%

\section{Feature spaces the retrieval does not use}
\label{sec:supp-neutral}

No decoder or $N$-way metric uses DINOv2 ViT-B/14~\cite{oquab2024dinov2}. CLIP ViT-B/32~\cite{radford2021clip} is not neutral: NEURONS and the fused retrieval use it in part. In pairwise identification, pooled over subjects, the fused retrieval and the retrieve-then-generate videos lead NEURONS in both spaces; for subject 1 the intervals include zero.%

\section{A perfect decoder and the size of the gallery}
\label{sec:supp-oracle}

An oracle that uses the true clip's own features identifies the true clip at 0.924 in DINOv2 space. The fitted decoder gets 0.700 to 0.727.
With one sixteenth of the gallery, the ridge retrieval keeps 90\% to 97\% of its video 50-way gain.
So the limit lies in the decoding and not in the gallery.%

\section{Bits of stimulus information}
\label{sec:supp-bits}
This appendix gives the estimator of identification bits and the checks behind its use. The estimate stays below the true information, orders decoders of one family, and changes little with the candidates, temperature or critic.

\paragraph{Estimator and sensitivity.}
\Cref{eq:bits} uses the mean of the L2-normalised embeddings of six frames from DINOv2 ViT-B/14 or CLIP ViT-B/32, each feature standardised over the training clips.
The candidates of a clip are the clip and the test clips that share no scene with it, 1{,}196 on average, so the ground truth as output has 10.22 bits.
The temperature grid has 60 values spaced evenly on a log scale from 0.002 to 100. For each output, subject and space, the temperature that maximises the mean bits on test movies 1 and 2 is used on movies 3 to 5, and the reverse.
An output without information can therefore fall slightly below zero (the fixed training clip, $-0.002$).
Intervals resample blocks of 30 consecutive test clips 10{,}000 times, and generated videos use the per-clip mean over three seeds.
The reference readout is a kernel ridge regression from the same fMRI to the embeddings of the training clips.
A circular shift of the pairing keeps each decoder's outputs and their order but breaks their link to the viewed clip. This gives each output a null of the bound, from 100 shifts on CC2017 that never pair two clips of one scene.
Every CC2017 output of \cref{tab:bits} lies above its null, whose means are $-0.039$ to $0.000$ bits.
\Cref{tab:bitssens} changes one choice at a time.
The candidate set changes no bound by more than 0.037 bits, and a doubled temperature keeps the order of the outputs.

\pintab{97}
\begin{table*}[t]
\centering
\footnotesize
\setlength{\tabcolsep}{4pt}
\begin{tabular*}{\textwidth}{@{}l@{\extracolsep{\fill}}ccccc@{}}
\toprule
 & \multicolumn{5}{c}{DINOv2 bits, subject 1} \\
\cmidrule(lr){2-6}
Variant & Readout & Ridge retrieval & Retrieve-then-gen. & NEURONS & Fixed clip \\
\midrule
Main estimator & 1.241 & 0.422 & 0.404 & 0.357 & $-0.002$  \\
Temperature $\times 2$ & 0.936 & 0.305 & 0.289 & 0.253 & $-0.001$  \\
Candidates: all other test clips & 1.225 & 0.427 & 0.399 & 0.354 & $-0.002$  \\
Candidates: other movies only & 1.247 & 0.422 & 0.405 & 0.359 & $-0.003$  \\
\bottomrule
\end{tabular*}
\caption{\textbf{Sensitivity of the bits measure, CC2017.} One choice changed at a time, point estimates for subject 1, the others alike. The factor multiplies the cross-fitted temperature. The candidate-set rows differ from the main estimator by at most 0.037 bits over subjects.}
\label{tab:bitssens}
\end{table*}
\begin{figure*}[t]
\centering
\begin{tikzpicture}
\begin{groupplot}[suppbig, enlarge x limits=false, enlarge y limits=false, group style={group size=2 by 1, horizontal sep=3.4cm}, height=4.0cm, width=0.25\textwidth]
\nextgroupplot[title={(a) Twelve decoders $D(p,q)$},xlabel={true information (bits)},ylabel={estimate (bits)},xmin=0,xmax=4,ymin=0,ymax=4,xtick={0,1,2,3,4},ytick={0,1,2,3,4}]
\addplot[vgrey,densely dashed,no marks] coordinates {(0,0) (4,4)};
\addplot[only marks,mark=*,mark size=3pt,vblue] coordinates {(0.001,-0) (0.064,0.027) (0.226,0.106) (0.554,0.363) (1.324,1.118) (3.119,2.6) (0.001,-0.001) (0.084,0.026) (0.277,0.147) (0.662,0.431) (1.56,1.337) (3.729,3.586)};
\addplot[only marks,mark=o,mark size=3pt,vblue!70!black] coordinates {(0.001,-0) (0.064,0.014) (0.226,0.068) (0.554,0.293) (1.324,0.969) (3.119,2.414) (0.001,-0) (0.084,0.004) (0.277,0.119) (0.662,0.365) (1.56,1.229) (3.729,3.451)};
\nextgroupplot[width=0.32\textwidth,title={(b) Share of the readout's bits},ymajorgrids=false,ytick style={draw=none},y dir=reverse,ymin=0.4,ymax=5.6,ytick={1,2,3,4,5},yticklabels={{Ridge retrieval},{Retrieve-then-generate},{NEURONS},{SemVideo},{Mind-Animator}},xlabel={bits as a share of the readout's},xmin=0,xmax=0.6,xtick={0,0.2,0.4,0.6}]
\addplot[vgrey, supp dot, /tikz/mark=square*, /tikz/mark size=3.2pt] coordinates {(0.334,0.68) +- (0.042,0.00) (0.334,1.68) +- (0.040,0.00) (0.289,2.68) +- (0.057,0.00) (0.257,3.68) +- (0.075,0.00) (0.073,4.68) +- (0.044,0.00)};
\addplot[vblue, supp dot, /tikz/mark=*, /tikz/mark size=3.2pt] coordinates {(0.326,1.11) +- (0.043,0.00) (0.317,2.11) +- (0.043,0.00) (0.276,3.11) +- (0.060,0.00) (0.256,4.11) +- (0.073,0.00) (0.094,5.11) +- (0.030,0.00)};
\addplot[vred,dashed,line width=1.6pt,no marks] coordinates {(0.5,0.4) (0.5,5.6)};
\node[vred,font=\footnotesize\bfseries,anchor=north west,inner sep=1pt] at (axis cs:0.51,0.45) {half};
\end{groupplot}
\end{tikzpicture}

\vspace{2pt}
{\footnotesize (a):\ \textcolor{vblue}{$\bullet$} DINOv2\quad \textcolor{vblue!70!black}{$\circ$} CLIP\qquad (b):\ \textcolor{vgrey}{$\blacksquare$} fixed critic\quad \textcolor{vblue}{$\bullet$} LI}
\caption{\textbf{The estimate stays below the true information and orders decoders of one family, and every video output keeps less than half of the readout's bits under every critic, CC2017.} (a) The estimate is below the true information for all twelve synthetic decoders, with Spearman correlation 0.993 in DINOv2 and CLIP space. Across three families of decoders (40 in all) it is 0.885 in DINOv2 and 0.920 in CLIP space. (b) Pooled ratio to the readout under the fixed critic and LI, with 99\% intervals over blocks of 30 clips. Two other critics also give less than half: the learned critic shrunk toward zero, L0, and the best of three, the highest of the fixed, L0 and LI bounds for each output. Under L0, NEURONS and SemVideo keep 0.38 and 0.35. NEURONS and SemVideo keep 26\% to 29\% under the fixed critic and under LI.}
\label{fig:bitsvalid}
\end{figure*}
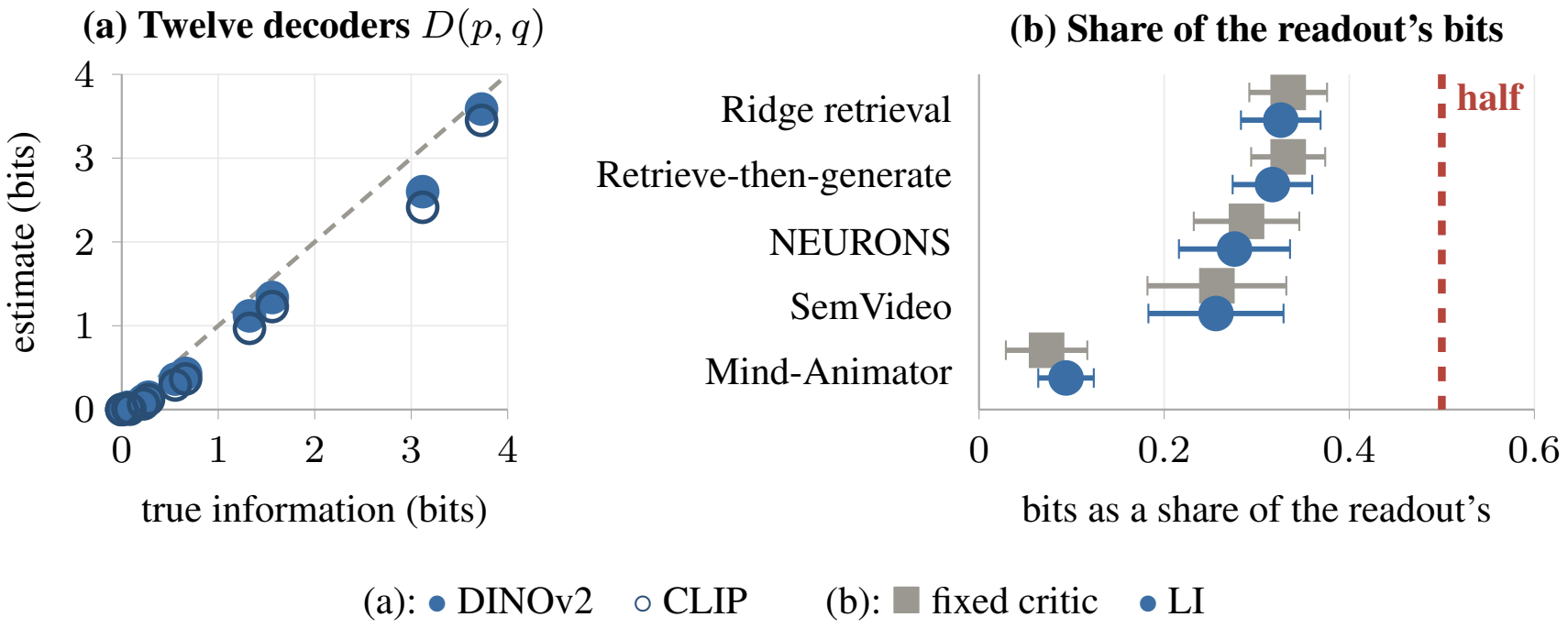%

\paragraph{Validation and critics.}
The synthetic decoder $D(p,q)$ works on each test clip independently.
With probability $p$ it outputs the ground truth of that clip, with probability $q$ the fixed training clip, and otherwise the ground truth of a random test clip from another scene.
With the viewed clip uniform over the candidates, its true information has a closed form, which we evaluate at the mean candidate count, 1{,}196 clips.
We drew each of twelve such decoders once and scored it with the estimator.
Two further families share coarse content with the viewed clip. Cluster-only decoders output a random training clip of its k-means cluster, with 2 to 128 clusters. Near-neighbour decoders output a random training clip among the $k$ most similar to it, with $k$ from 1 to 1{,}000.
The estimate is a lower bound and rises with the true information, as fixed before the runs. Its Spearman correlation with the true information is 0.993 over the twelve $D(p,q)$ decoders, and 0.885 in DINOv2 and 0.920 in CLIP space over all 40 decoders of the three families (\cref{fig:bitsvalid}).
A learned critic replaces the cosine by a linear map fitted on the other half of the test movies, and LI shrinks it toward the identity.
The main claim of the main paper's Sec.~5 for the separated video decoder (T1 in \cref{tab:ledger}) holds under every critic in DINOv2 space, $+0.209$ with $[+0.101, +0.313]$ under LI.

\paragraph{CineBrain.}
The candidates are all test clips of a subject, 9.08 bits for the ground truth.
The pooled DINOv2 bound of the released \CSstar{}, $-0.045$, lies within its null under circular shifts of the pairing (mean $-0.035$, SD 0.010, one-sided $p$ 0.14).
The bound of ridge retrieval is higher (\cref{tab:bitscb}).
\Cref{tab:bitscb} adds the within-episode rows, where eight critics that cannot use the run find no bits for \CSstar{}; on all clips, a critic that may use the run detects the episode.
\pintab{110}
\begin{table*}[t]
\centering
\footnotesize
\setlength{\tabcolsep}{4pt}
\fitwidth{%
\begin{tabular}{@{}lcccccc@{}}
\toprule
 & \multicolumn{3}{c}{DINOv2} & \multicolumn{3}{c}{CLIP} \\
\cmidrule(lr){2-4}\cmidrule(lr){5-7}
Output & Subject 2 & Subject 3 & Pooled & Subject 2 & Subject 3 & Pooled \\
\midrule
\CSstar{} (released) & \stk{$-0.078$ \ci{-0.133}{-0.020}} & \stk{$-0.013$ \ci{-0.031}{+0.007}} & \stk{$-0.045$ \ci{-0.076}{-0.015}} & \stk{$-0.074$ \ci{-0.118}{-0.032}} & \stk{$-0.002$ \ci{-0.006}{+0.002}} & \stk{$-0.038$ \ci{-0.061}{-0.016}} \\
Ridge retrieval, same clips & \stk{$0.015$ \ci{-0.048}{+0.088}} & \stk{0.109 \ci{0.029}{0.194}} & \stk{0.062 \ci{0.009}{0.119}} & \stk{$0.026$ \ci{-0.029}{+0.092}} & \stk{$0.063$ \ci{-0.001}{+0.132}} & \stk{0.044 \ci{0.001}{0.092}} \\
Ridge retrieval $-$ \CSstar{} & \stk{$+0.093$ \ci{+0.032}{+0.164}} & \stk{$+0.121$ \ci{+0.039}{+0.208}} & \stk{$+0.107$ \ci{+0.055}{+0.162}} & \stk{$+0.100$ \ci{+0.045}{+0.162}} & \stk{$+0.065$ \ci{+0.003}{+0.134}} & \stk{$+0.083$ \ci{+0.040}{+0.129}} \\
\midrule
\midrule
\multicolumn{7}{@{}l}{\emph{All clips, a critic that depends only on the candidate's episode (at most 1 bit), DINOv2 bits}} \\
\CSstar{} (detects the episode) & \multicolumn{6}{c}{$+0.197$ \ci{+0.134}{+0.260}, all from subject 3} \\
\midrule
\multicolumn{7}{@{}l}{\emph{Within an episode (270 candidates), so a critic cannot use the run}} \\
\CSstar{}, eight critics, DINOv2 and CLIP & \multicolumn{6}{c}{$-0.008$ to $+0.004$} \\
Ridge retrieval, fixed critic, DINOv2 & \multicolumn{6}{c}{$+0.062$ \ci{+0.015}{+0.114}} \\
\bottomrule
\end{tabular}%
}
\caption{\textbf{Bits of stimulus information, CineBrain, all test clips.} 539 outputs for subject 2, including the black one, 540 for subject 3 and 1{,}079 pooled. The ground truth as output has 9.08 bits. Brackets are 95\% bootstrap intervals over blocks of ten clips. For \CSstar{} the pooled DINOv2 bound lies within a null of circular shifts of the pairing (\cref{sec:supp-bits}).}
\label{tab:bitscb}
\end{table*}%

\section{An automated observer}
\label{sec:supp-observer}

Qwen2-VL-2B-Instruct~\cite{wang2024qwen2vl} describes the setting and main objects in each image. Given the description of a reconstructed frame, Qwen2.5-7B-Instruct~\cite{yang2024qwen25} chooses the closer of two descriptions, one from the viewed clip and one from another scene (the foil).
The fraction of trials favouring the viewed clip is 0.569 $[0.546,0.593]$ for NEURONS and 0.577 $[0.556,0.597]$ for our retrieve-then-generate decoder. The observer shows no preference for \CSstar{}, 0.502 $[0.463,0.541]$.

The observer could favour the viewed clip because its setting matches the reconstruction, even when the objects differ. To test the influence of location cues~\cite{razmara2026diagnosing}, we could remove location phrases from the descriptions of the reconstruction, the viewed clip and the foil, then repeat the comparison. Editing the descriptions afterwards keeps the other words fixed. Constraining word choice during generation can also change how much detail a model provides~\cite{potraghloo2026one}.

Even a correct choice can mask an object hallucination~\cite{li2023pope}. A complementary test would check which objects visible in the reconstruction are absent from the viewed frame, drawing on absent-target tests in visual grounding~\cite{azizi2026pointing} and medical segmentation~\cite{khezresmaeilzadeh2026segmentingisnttherelocal}.%

\section{V-JEPA 2 latents as a fourth target space}
\label{sec:supp-vjepa}

A fourth target, frozen V-JEPA 2 ViT-L latents~\cite{assran2025vjepa2}, changes the brain gain by at most 0.011 on every $N$-way metric.
So the decoder keeps the three-space fusion.%

\section{What did not improve the decoder}
\label{sec:supp-noimprove}

For each change, a rule was fixed before its run on each subject's 1{,}200 test clips. A temporal window of up to five consecutive clips and a contrastive fine-tune of the ridge map were not better than the decoder.%

\section{Published scores against the brain-free reference points}
\label{sec:supp-literature}

This appendix backs the main paper's statements about published scores and gives the source of every published value in Fig.~3 of the main paper.
We read the CC2017 result tables of eleven papers, in their arXiv versions except CortexVideo, which we read in its ECCV 2026 version.

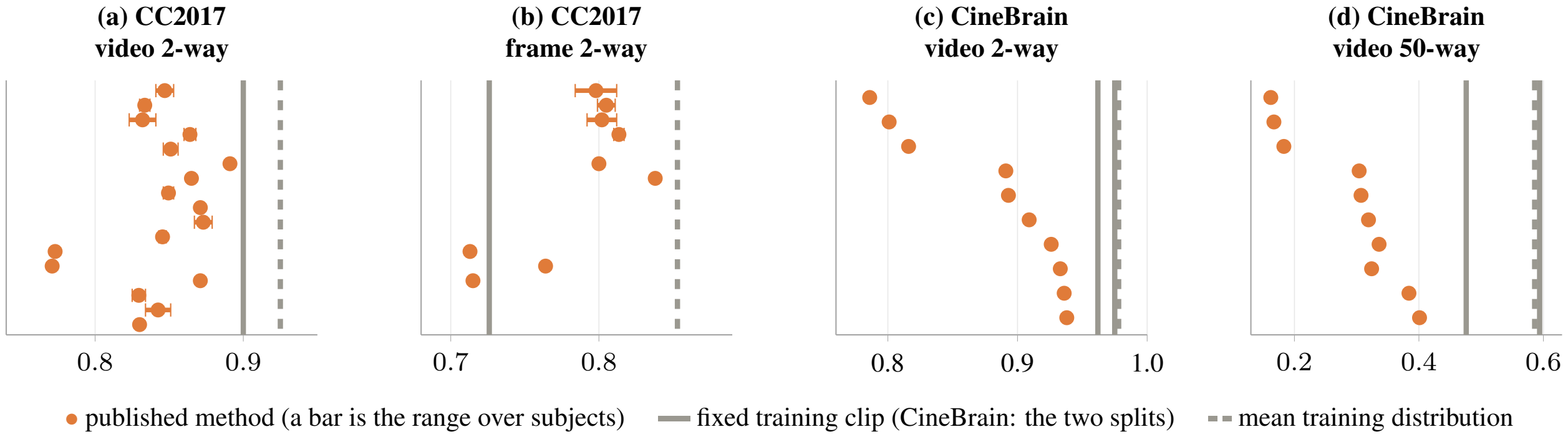
\begin{figure*}[t]
\centering
\begin{tikzpicture}
\begin{groupplot}[suppstyle,scaled x ticks=false,ymajorgrids=false,enlarge x limits=false,enlarge y limits=false,y dir=reverse,ytick=\empty,yticklabels={},ytick style={draw=none},axis x line*=bottom,axis y line*=left,
  group style={group size=4 by 1,horizontal sep=1.1cm},scale only axis,width=3.3cm,height=2.7cm,ymin=0.3,title style={font=\footnotesize\bfseries,align=center,yshift=-2pt},xticklabel style={/pgf/number format/fixed}]
\nextgroupplot[title={(a) CC2017\\video 2-way},ymax=17.7,xmin=0.74,xmax=0.95,xtick={0.8,0.9}]
\addplot[vgrey,line width=1.6pt,no marks] coordinates {(0.900,0.3) (0.900,17.7)};
\addplot[vgrey,dashed,line width=1.6pt,no marks] coordinates {(0.925,0.3) (0.925,17.7)};
\addplot[vorange,supp dot,/tikz/mark size=1.8pt,error bar style={line width=1.4pt}] coordinates {(0.847,1) +=(0.006,0) -=(0.006,0) (0.8335,2) +=(0.0035,0) -=(0.0035,0) (0.832,3) +=(0.009,0) -=(0.009,0) (0.864,4) +=(0.004,0) -=(0.004,0) (0.851,5) +=(0.005,0) -=(0.005,0) (0.891,6) (0.865,7) (0.8495,8) +=(0.0035,0) -=(0.0035,0) (0.871,9) (0.873,10) +=(0.006,0) -=(0.006,0) (0.8455,11) +=(0.0025,0) -=(0.0025,0) (0.773,12) (0.771,13) (0.871,14) (0.8295,15) +=(0.0045,0) -=(0.0045,0) (0.8425,16) +=(0.0085,0) -=(0.0085,0) (0.830,17)};

\nextgroupplot[title={(b) CC2017\\frame 2-way},ymax=17.7,xmin=0.68,xmax=0.89,xtick={0.7,0.8}]
\addplot[vgrey,line width=1.6pt,no marks] coordinates {(0.726,0.3) (0.726,17.7)};
\addplot[vgrey,dashed,line width=1.6pt,no marks] coordinates {(0.853,0.3) (0.853,17.7)};
\addplot[vorange,supp dot,/tikz/mark size=1.8pt,error bar style={line width=1.4pt}] coordinates {(0.798,1) +=(0.014,0) -=(0.014,0) (0.805,2) +=(0.006,0) -=(0.006,0) (0.802,3) +=(0.010,0) -=(0.010,0) (0.8135,4) +=(0.0035,0) -=(0.0035,0) (0.800,6) (0.838,7) (0.713,12) (0.764,13) (0.715,14)};
\nextgroupplot[title={(c) CineBrain\\video 2-way},ymax=10.7,xmin=0.76,xmax=1.0,xtick={0.8,0.9,1.0},xticklabels={0.8,0.9,1.0}]
\addplot[vgrey,line width=1.6pt,no marks] coordinates {(0.962,0.3) (0.962,10.7)};
\addplot[vgrey,line width=1.6pt,no marks] coordinates {(0.975,0.3) (0.975,10.7)};
\addplot[vgrey,dashed,line width=1.6pt,no marks] coordinates {(0.978,0.3) (0.978,10.7)};
\addplot[vorange,supp dot,/tikz/mark size=1.8pt] coordinates {(0.786,1) (0.801,2) (0.816,3) (0.891,4) (0.893,5) (0.909,6) (0.926,7) (0.933,8) (0.936,9) (0.938,10)};
\nextgroupplot[title={(d) CineBrain\\video 50-way},ymax=10.7,xmin=0.13,xmax=0.63,xtick={0.2,0.4,0.6}]
\addplot[vgrey,line width=1.6pt,no marks] coordinates {(0.476,0.3) (0.476,10.7)};
\addplot[vgrey,line width=1.6pt,no marks] coordinates {(0.594,0.3) (0.594,10.7)};
\addplot[vgrey,dashed,line width=1.6pt,no marks] coordinates {(0.586,0.3) (0.586,10.7)};
\addplot[vorange,supp dot,/tikz/mark size=1.8pt] coordinates {(0.162,1) (0.167,2) (0.183,3) (0.304,4) (0.307,5) (0.319,6) (0.336,7) (0.324,8) (0.384,9) (0.401,10)};
\end{groupplot}
\end{tikzpicture}

\vspace{1pt}
{\footnotesize \textcolor{vorange}{$\bullet$} published method (a bar is the range over subjects) \quad \textcolor{vgrey}{\rule[0.4ex]{1.2em}{1.6pt}} fixed training clip (CineBrain: the two splits) \quad \textcolor{vgrey}{\rule[0.4ex]{0.35em}{1.6pt}\hspace{0.2em}\rule[0.4ex]{0.35em}{1.6pt}} mean training distribution}
\caption{\textbf{Brain-free reference points sit above the published scores.} Each orange mark is one published method, from \cref{tab:literature,tab:literaturecb}. On CC2017 the fixed training clip and the mean training distribution are above all 37 published video 2-way values and the mean training distribution above all frame 2-way values. On CineBrain the fixed clip is above all ten published rows. The highest published video 2-way values are MindShot 0.891, CortexVideo 0.867 to 0.879, and GLFA and Neurons++ 0.871. The comparison is exact for NEURONS, scored with the same script, and for the others it is against published scores.}
\label{fig:lit}
\end{figure*}%

\pintab{117}
\begin{table*}[!t]
\centering
\scriptsize
\setlength{\tabcolsep}{3.2pt}\renewcommand{\arraystretch}{0.86}
\begin{tabular}{llcccccc}
\toprule
Method & Source table & Video 2-way & Video 50-way & Frame 2-way & Frame 50-way & SSIM & PSNR \\
\midrule
MinD-Video & \cite{chen2023mindvideo}, Tab.~1 & 0.841--0.853 & 0.173--0.216 & 0.784--0.812 & 0.158--0.193 & 0.171--0.187 & -- \\
NeuroClips & \cite{gong2024neuroclips}, Tab.~1 & 0.830--0.837 & 0.208--0.230 & 0.799--0.811 & 0.187--0.213 & 0.387--0.392 & 9.07--9.34 \\
Mind-Animator & \cite{lu2024mindanimator}, Tab.~22 & 0.823--0.841 & -- & 0.792--0.812 & -- & 0.292--0.349 & 9.12--9.29 \\
NEURONS & \cite{wang2025neurons}, Tab.~1 and a & 0.860--0.868 & 0.252--0.278 & 0.810--0.817 & 0.206--0.214 & 0.353--0.373 & 9.49--9.59 \\
DecoFuse & \cite{li2025decofuse}, Tab.~3 & 0.846--0.856 & 0.193--0.219 & -- & -- & 0.306--0.339 & -- \\
MindShot & \cite{zeng2025mindshot}, Tab.~1 & 0.891 & 0.235 & 0.800 & 0.206 & 0.244 & -- \\
SemVideo & \cite{yang2026semvideo}, Tab.~1 & 0.865 & 0.264 & 0.838 & 0.225 & 0.321 & 9.45 \\
CineNeuron & \cite{wei2026cineneuron}, Tab.~1 and S1 & 0.846--0.853 & 0.237--0.242 & -- & -- & 0.375 & 9.48 \\
Neurons++ & \cite{wang2026neuronspp}, Tab.~I & 0.871 & 0.279 & -- & -- & -- & -- \\
CortexVideo & \cite{shen2026cortexvideo}, Tab.~2 & 0.867--0.879 & -- & -- & -- & -- & -- \\
VCFlow, cross-subject & \cite{lu2026vcflow}, Tab.~1 & 0.843--0.848 & -- & -- & -- & -- & -- \\
\midrule
\multicolumn{8}{l}{\textsc{Baselines as quoted in those tables}} \\
f-CVGAN~\cite{wang2022fcvgan} & in \cite{gong2024neuroclips}, Tab.~1 & 0.773 & -- & 0.713 & -- & 0.118 & 11.43 \\
Kupershmidt \etal~\cite{kupershmidt2022penny} & in \cite{gong2024neuroclips}, Tab.~1 & 0.771 & -- & 0.764 & 0.179 & 0.135 & 8.76 \\
GLFA~\cite{li2024glfa} & in \cite{zeng2025mindshot}, Tab.~1 & 0.871 & 0.219 & 0.715 & 0.096 & 0.083 & -- \\
LEA$^\dagger$ & in \cite{li2025decofuse}, Tab.~3 & 0.825--0.834 & 0.148--0.160 & -- & -- & 0.137--0.145 & -- \\
fMRI-PTE-video$^\dagger$ & in \cite{li2025decofuse}, Tab.~3 & 0.834--0.851 & 0.192--0.225 & -- & -- & 0.176--0.193 & -- \\
MindCross~\cite{liu2026mindcross} & in \cite{wang2026neuronspp}, Tab.~I & 0.830 & 0.210 & -- & -- & -- & -- \\
\midrule
\multicolumn{8}{l}{\textsc{Brain-free reference points, NEURONS script and format (ours)}} \\
Fixed training clip & \cref{sec:audit-cc} & 0.900 & 0.193 & 0.726 & 0.084 & 0.414 & 8.81 \\
Pixel-mean clip & \cref{sec:baselines} & -- & -- & -- & -- & 0.586 & 12.02 \\
Mean training distribution (not a video) & \cref{sec:audit-cc} & 0.925 & 0.237 & 0.853 & 0.200 & -- & -- \\
\bottomrule
\end{tabular}
\caption{\textbf{Published CC2017 scores and brain-free reference points.} Each cell is the range of the source table's values (one per subject or one mean). Published values use each paper's own script and frame format, the reference points the NEURONS script and format, so the comparison is exact only for NEURONS. $^\dagger$Baselines that GLFA~\cite{li2024glfa} built for CC2017 video, repeated by DecoFuse.}
\label{tab:literature}
\end{table*}

All 37 video 2-way values of the 17 methods (0.771 to 0.891) are below the 0.900 of one fixed training clip.
The mean training distribution scores 0.925 on video 2-way, above all 37 values, and 0.853 on frame 2-way, above all 17 published values (at most 0.838).

\Cref{tab:literaturecb} repeats the comparison on CineBrain with ten published rows from the CineBrain paper~\cite{gao2026cinebrain} and from CineNeuron~\cite{wei2026cineneuron}.
All ten are below the fixed training clip on video 2-way (0.786 to 0.938 against 0.962 to 0.975) and video 50-way (0.162 to 0.401 against 0.476 to 0.594).
They are also below the pixel-mean clip on SSIM (0.087 to 0.297 against 0.419 to 0.446), and below the mean training distribution on all four $N$-way metrics.

\pintab{118}
\begin{table*}[!t]
\centering
\scriptsize
\setlength{\tabcolsep}{3.2pt}\renewcommand{\arraystretch}{0.86}
\fitwidth{%
\begin{tabular}{lllcccccc}
\toprule
Method & Source table & Reference & Video 2-way & Video 50-way & Frame 2-way & Frame 50-way & SSIM & PSNR \\
\midrule
EEG2Video & in \cite{gao2026cinebrain}, Tab.~3 & average & 0.786 & 0.162 & 0.815 & 0.134 & 0.109 & 6.22 \\
GLFA & in \cite{gao2026cinebrain}, Tab.~3 & average & 0.801 & 0.167 & 0.847 & 0.225 & 0.123 & 7.53 \\
NeuroClips & in \cite{gao2026cinebrain}, Tab.~3 & average & 0.816 & 0.183 & 0.833 & 0.142 & 0.087 & 6.85 \\
CineSync-EEG & \cite{gao2026cinebrain}, Tab.~3 & average & 0.891 & 0.304 & 0.918 & 0.349 & 0.231 & 11.75 \\
CineSync-fMRI & \cite{gao2026cinebrain}, Tab.~3 & average & 0.893 & 0.307 & 0.926 & \textbf{0.358} & 0.240 & 11.92 \\
CineSync & \cite{gao2026cinebrain}, Tab.~3 & average & 0.909 & 0.319 & \textbf{0.937} & \textbf{0.398} & 0.262 & 11.99 \\
\CSstar{} & \cite{gao2026cinebrain}, Tab.~3 & average & 0.926 & 0.336 & \textbf{0.954} & \textbf{0.423} & 0.297 & 12.18 \\
CineSync baseline rebuilt in \cite{wei2026cineneuron} & \cite{wei2026cineneuron}, Tab.~1 and S2 & average & 0.933 & 0.324 & 0.926 & 0.293 & 0.267 & \textbf{16.04} \\
CineNeuron, subject 1 & \cite{wei2026cineneuron}, Tab.~S1 and S2 & first split & 0.936 & 0.384 & \textbf{0.946} & \textbf{0.425} & 0.272 & \textbf{16.11} \\
CineNeuron, subject 5 & \cite{wei2026cineneuron}, Tab.~S1 and S2 & second split & 0.938 & 0.401 & 0.951 & \textbf{0.451} & 0.269 & \textbf{15.92} \\
\midrule
\multicolumn{9}{l}{\textsc{Brain-free reference points (ours)}: fixed training clip on the four $N$-way metrics, pixel-mean clip on SSIM and PSNR, and the mean training distribution} \\
First split & subjects 1, 2 and 6 & -- & 0.962 & 0.476 & 0.912 & 0.258 & 0.419 & 14.98 \\
Second split & subjects 3, 4 and 5 & -- & 0.975 & 0.594 & 0.958 & 0.447 & 0.446 & 14.86 \\
Average of the two splits & \cref{sec:audit-cb} & -- & 0.969 & 0.535 & 0.935 & 0.353 & 0.433 & 14.92 \\
Mean training distribution, average of the two splits & \cref{sec:audit-cb} & -- & 0.978 & 0.586 & 0.976 & 0.641 & -- & -- \\
\bottomrule
\end{tabular}%
}
\caption{\textbf{Published CineBrain scores and brain-free reference points.} The rows from the CineBrain paper are averages over six subjects. The CineSync baseline of the CineNeuron paper averages subjects 1 and 5 and is not the \CSstar{} of the CineBrain paper. ``Reference'' names the row each published row is compared with. Bold values are above that row.}
\label{tab:literaturecb}
\end{table*}%

\section{How special is the fixed training clip?}
\label{sec:supp-constant}

This appendix backs Sec. 4.2 of the main paper on the fixed training clip.
We score every training clip in turn as the output for all test clips with the released function, as an exact expectation (\cref{sec:chance}), with no brain data (\cref{fig:constfig}).
On CC2017 video 2-way the scores have a mean of 0.804, a 95th percentile of 0.861 and a maximum of 0.900, from the fixed training clip, the best of all 4{,}320.
The same rule on half of the training movies picks clips with a median of 0.893, a 5th percentile of 0.871 and a minimum of 0.834. In 64\% of 500 draws the picked clip is above every published video 2-way value that we read (highest 0.891).
\begin{figure}[t]
\centering
\begin{tikzpicture}
\begin{axis}[suppstyle, scale only axis, enlarge x limits=false, enlarge y limits=false, y dir=reverse, ymajorgrids=false, ytick style={draw=none}, width=0.5\columnwidth, height=1.5cm, xmin=0.74, xmax=0.92, ymin=0.4, ymax=2.6, xtick={0.75,0.80,0.85,0.90}, xticklabels={0.75,0.80,0.85,0.90}, ytick={1,2}, yticklabels={{All 4,320 clips},{Half of the movies}}, xlabel={video 2-way score, CC2017}, scaled x ticks=false]
\draw[vgrey, line width=1.0pt] (axis cs:0.75,0.4) -- (axis cs:0.75,2.6);
\draw[vorange, line width=1.6pt] (axis cs:0.891,0.4) -- (axis cs:0.891,2.6);
\draw[vblue!50, line width=1.2pt] (axis cs:0.804,1) -- (axis cs:0.900,1);
\draw[vblue!50, line width=1.2pt] (axis cs:0.834,2) -- (axis cs:0.893,2);
\addplot[only marks, mark=o, mark size=2.2pt, vblue, line width=0.9pt] coordinates {(0.804,1) (0.834,2)};
\addplot[only marks, mark=*, mark size=2.2pt, vblue] coordinates {(0.861,1) (0.871,2)};
\addplot[only marks, mark=square*, mark size=2.4pt, vgreen] coordinates {(0.900,1) (0.893,2)};
\end{axis}
\end{tikzpicture}

{\footnotesize \textcolor{vblue}{$\circ$} mean or minimum \ \ \textcolor{vblue}{$\bullet$} 95th or 5th percentile \ \ \textcolor{vgreen}{$\blacksquare$} maximum or median \ \ \textcolor{vorange}{\rule[0.4ex]{1.0em}{1.6pt}} highest published, 0.891\par}
\caption{\textbf{The fixed training clip is the best of 4,320, and the same rule on half of the training movies has a median above the highest published score.} Bottom: 500 draws, above every published value in 64\% of them. Grey: chance.}
\label{fig:constfig}
\end{figure}
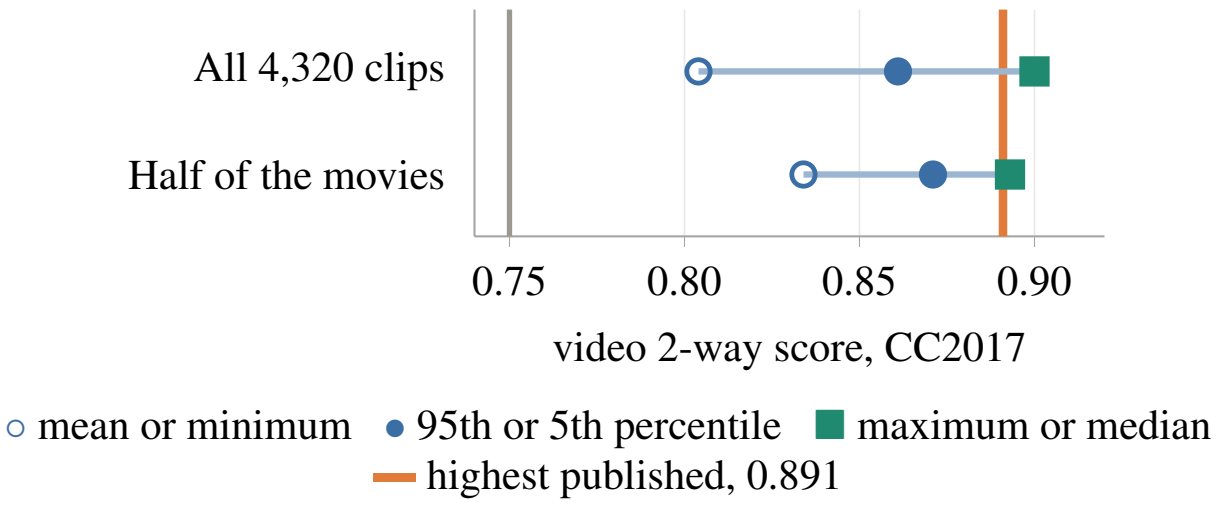%
\begin{figure*}[t]
\centering
\fitwidth{%
\begin{tikzpicture}
\begin{groupplot}[suppbig, enlarge x limits=false, enlarge y limits=false, scale only axis, height=3.1cm, width=0.25\textwidth, group style={group size=3 by 1, horizontal sep=1.9cm}, xlabel={test clips}]
\nextgroupplot[xmode=log, xmin=90, xmax=2400, xtick={100,300,1200}, xticklabels={100,300,1200}, minor tick num=0, title={(a) Video 2-way}, ymin=0, ymax=0.11, ytick={0,0.05,0.10}, yticklabels={0,0.05,0.10}, ylabel={brain gain}]
\fill[vred, opacity=0.3] plot[domain=100:1200, samples=30] (axis cs:\x, {2.80*0.143/sqrt(\x)}) -- plot[domain=1200:100, samples=30] (axis cs:\x, {2.80*0.170/sqrt(\x)}) -- cycle;
\draw[vred, line width=0.9pt] plot[domain=100:1200, samples=30] (axis cs:\x, {2.80*0.143/sqrt(\x)});
\draw[vred, line width=0.9pt] plot[domain=100:1200, samples=30] (axis cs:\x, {2.80*0.170/sqrt(\x)});
\fill[vblue] (axis cs:700,0.068) rectangle (axis cs:1200,0.081);
\fill[vorange] (axis cs:1200,0.050) rectangle (axis cs:2000,0.062);
\node[font=\footnotesize\bfseries, vblue, anchor=south east, inner sep=1pt] at (axis cs:1200,0.082) {ridge retrieval};
\node[font=\footnotesize\bfseries, vorange!85!black, anchor=north east, inner sep=1pt] at (axis cs:2000,0.049) {NEURONS};
\nextgroupplot[xmode=log, xmin=90, xmax=2400, xtick={100,300,1200}, xticklabels={100,300,1200}, minor tick num=0, title={(b) Video 50-way}, ymin=0, ymax=0.24, ytick={0,0.1,0.2}, yticklabels={0,0.1,0.2}]
\fill[vred, opacity=0.3] plot[domain=100:1200, samples=30] (axis cs:\x, {2.80*0.271/sqrt(\x)}) -- plot[domain=1200:100, samples=30] (axis cs:\x, {2.80*0.367/sqrt(\x)}) -- cycle;
\draw[vred, line width=0.9pt] plot[domain=100:1200, samples=30] (axis cs:\x, {2.80*0.271/sqrt(\x)});
\draw[vred, line width=0.9pt] plot[domain=100:1200, samples=30] (axis cs:\x, {2.80*0.367/sqrt(\x)});
\fill[vblue] (axis cs:700,0.174) rectangle (axis cs:1200,0.206);
\fill[vorange] (axis cs:1200,0.135) rectangle (axis cs:2000,0.156);
\node[font=\footnotesize\bfseries, vblue, anchor=south east, inner sep=1pt] at (axis cs:1200,0.207) {ridge retrieval};
\node[font=\footnotesize\bfseries, vorange!85!black, anchor=north east, inner sep=1pt] at (axis cs:2000,0.134) {NEURONS};
\nextgroupplot[xmin=0.03, xmax=0.27, ymin=0, ymax=108, ytick={0,20,40,60,80,100}, xtick={0.05,0.10,0.15,0.20,0.25}, xticklabels={0.05,0.10,0.15,0.20,0.25}, xlabel={brain gain of the stretch}, ylabel={stretches that pass (\%)}, title={(c) Full rule, CineBrain}]
\addplot[vred, dashed, line width=1.2pt, no marks] coordinates {(0.03,80) (0.27,80)};
\addplot[vblue, mark=o, mark size=2.6pt, line width=1.2pt] coordinates {(0.048,18.3) (0.069,50.0) (0.102,90.0) (0.125,100) (0.185,100) (0.248,100)};
\addplot[vgreen, mark=square*, mark size=2.6pt, line width=1.2pt] coordinates {(0.046,20.0) (0.067,61.7) (0.100,96.7) (0.123,100) (0.183,100) (0.246,100)};
\node[font=\footnotesize\bfseries, vred, anchor=south east] at (axis cs:0.27,81) {80\% power};
\node[font=\footnotesize, vblue, anchor=south east] at (axis cs:0.262,6) {135 clips};
\node[font=\footnotesize, vgreen!70!black, anchor=south east] at (axis cs:0.262,26) {540 clips};
\end{groupplot}
\end{tikzpicture}%
}

\vspace{4pt}

\vspace{1pt}
\fitwidth{%
\begin{tikzpicture}
\pgfplotsset{bax/.style={suppstyle, scale only axis, scaled x ticks=false, ymajorgrids=false, enlarge x limits=false, enlarge y limits=false, y dir=reverse, ytick style={draw=none}, height=2.2cm, width=0.27\textwidth}}
\begin{axis}[bax, name=a, title={(d) CC2017, pooled paired differences}, xmin=-0.06, xmax=0.09, xtick={-0.05,0,0.05}, xticklabels={$-0.05$,0,0.05}, xlabel={difference in brain gain}, ymin=0.4, ymax=5.6, ytick={1,2,3,4,5}, yticklabels={Video 2-way,Video 50-way,Frame 2-way,Frame 50-way,DINOv2 ident.}]
\draw[black!70, line width=0.8pt] (axis cs:0,0.4) -- (axis cs:0,5.6);
\addplot[vblue!55, supp dot, /tikz/mark size=2.4pt] coordinates {(0.008,0.8) += (0.007,0) -= (0.006,0) (0.019,1.8) += (0.017,0) -= (0.017,0) (0.018,2.8) += (0.008,0) -= (0.008,0) (0.009,3.8) += (0.018,0) -= (0.016,0) (0.021,4.8) += (0.014,0) -= (0.014,0)};
\addplot[vblue, supp dot, /tikz/mark size=2.4pt] coordinates {(0.019,1.0) += (0.008,0) -= (0.008,0) (0.046,2.0) += (0.022,0) -= (0.020,0) (0.020,3.0) += (0.008,0) -= (0.008,0) (0.021,4.0) += (0.019,0) -= (0.016,0) (0.021,5.0) += (0.016,0) -= (0.015,0)};
\addplot[vgrey, supp dot, /tikz/mark size=2.4pt] coordinates {(-0.011,1.2) += (0.005,0) -= (0.005,0) (-0.028,2.2) += (0.013,0) -= (0.013,0) (-0.002,3.2) += (0.003,0) -= (0.003,0) (-0.012,4.2) += (0.006,0) -= (0.006,0) (0.000,5.2) += (0.007,0) -= (0.008,0)};
\end{axis}
\begin{axis}[bax, name=b, at={(a.east)}, anchor=west, xshift=2.7cm, title={(e) CineBrain, ridge retrieval gain}, xmin=-0.04, xmax=0.13, xtick={0,0.05,0.10}, xticklabels={0,0.05,0.10}, xlabel={brain gain}, ymin=0.4, ymax=4.6, ytick={1,2,3,4}, yticklabels={Video 2-way,Video 50-way,Frame 2-way,Frame 50-way}]
\draw[black!70, line width=0.8pt] (axis cs:0,0.4) -- (axis cs:0,4.6);
\addplot[vgrey, supp dot, /tikz/mark size=2.4pt] coordinates {(0.009,0.8) += (0.010,0) -= (0.010,0) (0.022,1.8) += (0.038,0) -= (0.037,0) (0.007,2.8) += (0.016,0) -= (0.018,0) (0.023,3.8) += (0.034,0) -= (0.034,0)};
\addplot[vgreen, supp dot, /tikz/mark size=2.4pt] coordinates {(0.011,1.0) += (0.010,0) -= (0.011,0) (0.075,2.0) += (0.042,0) -= (0.038,0) (0.011,3.0) += (0.005,0) -= (0.005,0) (0.055,4.0) += (0.024,0) -= (0.024,0)};
\addplot[vblue, supp dot, /tikz/mark size=2.4pt] coordinates {(0.010,1.2) += (0.007,0) -= (0.007,0) (0.048,2.2) += (0.029,0) -= (0.027,0) (0.009,3.2) += (0.008,0) -= (0.009,0) (0.039,4.2) += (0.021,0) -= (0.021,0)};
\end{axis}
\node[anchor=west, font=\footnotesize, align=left, inner sep=0] at ([xshift=1.0cm]b.east) {\textcolor{vblue!55}{$\bullet$} retrieve-then-generate $-$ NEURONS\\[2pt]\textcolor{vblue}{$\bullet$} ridge retrieval $-$ NEURONS\\[2pt]\textcolor{vgrey}{$\bullet$} retrieve-then-generate $-$ ridge retrieval\\[6pt]\textcolor{vgrey}{$\bullet$} subject 2\\[2pt]\textcolor{vgreen}{$\bullet$} subject 3\\[2pt]\textcolor{vblue}{$\bullet$} subjects 2 and 3};
\end{tikzpicture}%
}

\caption{\textbf{CC2017 gains are far above the smallest detectable gain, a CineBrain gain of 0.10 passes the full rule in 90\% to 97\% of stretches, and the CC2017 gains hold over blocks.} (a, b) The red band is the smallest gain that $n$ clips detect with 80\% power. The boxes give the range of the three subjects' gains at 1{,}200 clips for ridge retrieval and NEURONS; their horizontal extent only separates them. (c) No-signal CineBrain stretches with 3\% to 20\% of predictions replaced by the true clip, CLIP identification gain (second pipeline). (d, e) 95\% intervals over blocks of 30 clips (d) and ten clips (e). Legend: upper three entries (d), lower three (e).}
\label{fig:detectfig}
\end{figure*}
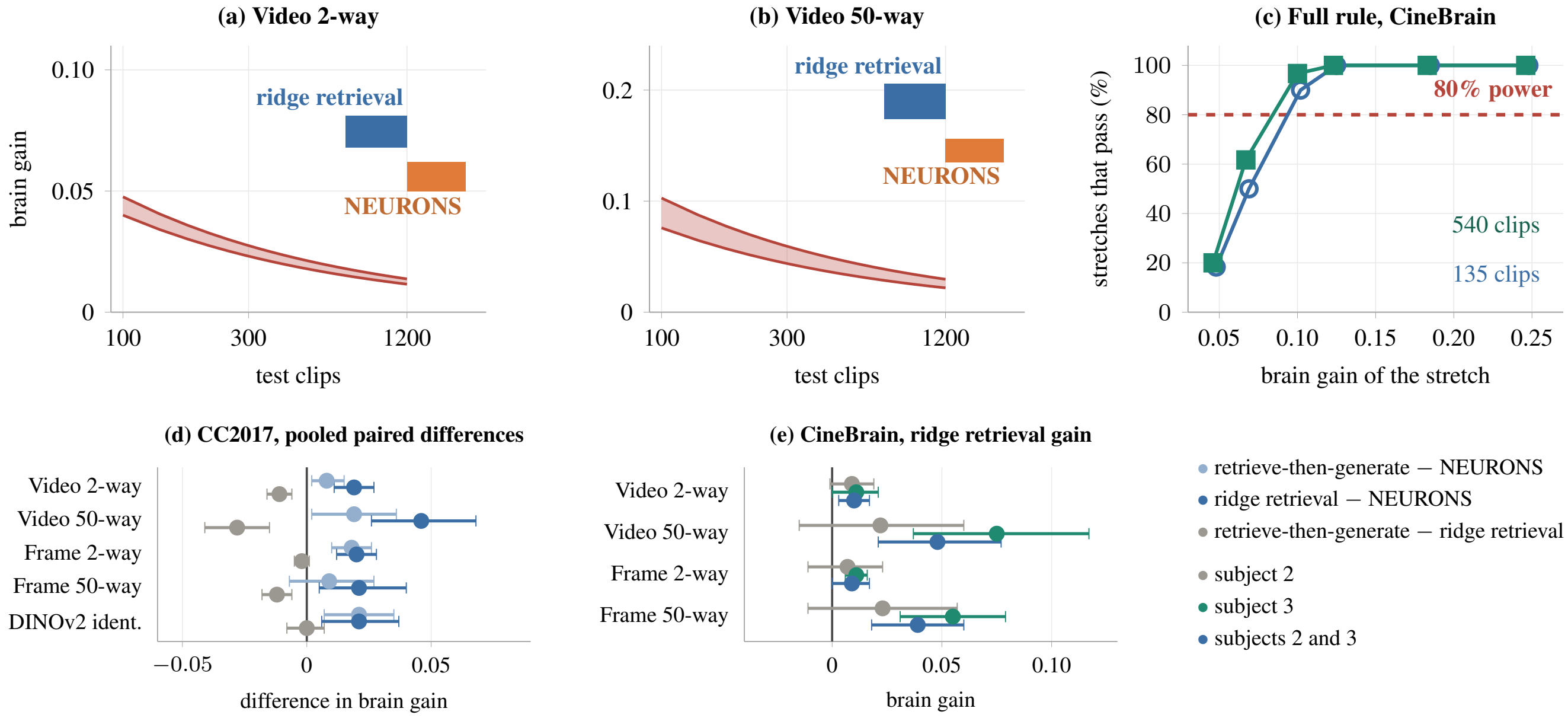%
\pintab{126}
\begin{table*}[!t]
\centering
\scriptsize
\setlength{\tabcolsep}{2pt}
\begin{tabular}{@{}p{0.22\textwidth}p{0.21\textwidth}p{0.22\textwidth}p{0.32\textwidth}@{}}
\toprule
Hypothesis & Prediction & Test & Outcome \\
\midrule
\raggedright Pairing: the documented one is not the one used in training & \raggedright A brain gain at some clip offset or sample lag & \raggedright Clip offsets $-5$ to $+5$, fMRI 7 samples earlier & \raggedright No gain at any offset (\cref{fig:shiftcurves}) or with fMRI 7 samples earlier (\cref{sec:supp-shift}) \tabularnewline
\raggedright Normalisation: trained on standardised fMRI, run on the released values & \raggedright The readout loses its information on released values; \CSstar{} on standardised input gains & \raggedright Standardised-fMRI ridge readout fed released values, cross-subject identification & \raggedright Readout loses clip information (0.597 to 0.530, \cref{sec:supp-ridge}); standardising reveals shared signal (0.845 against 0.570) \tabularnewline
\raggedright Recipe: the released configurations give a model that ignores clip content & \raggedright Contrastive heads untrained, no clip information in the conditioning & \raggedright Logit scales, linear probe of the conditioning tokens (\cref{tab:recipe}) & \raggedright Logit scales at their initial value. Tokens at chance on test clips, 0.491 \tabularnewline
\raggedright Run shortcut: the model learned which run its input comes from & \raggedright Outputs follow the episode of their input on training runs & \raggedright Brain swaps, episode identification, denoising-loss gaps & \raggedright As predicted on training clips: episode identification 0.806 and 0.841; the denoiser's loss gap against another run's fMRI is $+39.07$ nats per clip, against the same run's $+0.09$ \tabularnewline
\bottomrule
\end{tabular}
\caption{\textbf{Why the two released \CSstar{} checkpoints that we ran show no measurable gain.} The explanations are not exclusive, and our runs cannot separate them. Denoising-loss gap: half the gap between \CSstar{}'s noise-prediction errors with a reference fMRI input and with the clip's own, integrated over noise levels, in nats per clip.}
\label{tab:hypotheses}
\end{table*}%

On CineBrain 44.3\% and 64.5\% of the 4{,}860 training clips of the two splits score above the published \CSstar{} on video 2-way.%

\section{Does correcting the N-way function remove the floor?}
\label{sec:supp-topk}
Rescoring every output with one ground-truth class instead of three makes chance exactly $1/N$.
The fixed training clip still scores 0.704 on CC2017 video 2-way and 0.861 and 0.902 on the two CineBrain splits, and all eight intervals of the released \CSstar{} include zero.
The brain gains keep their order.
So the top-3 rule is not the whole source of the raised baseline; the class distribution of the stimuli also raises it.%

\section{Test-set size, gain ceilings and dependence between clips}
\label{sec:supp-power}
This appendix backs two statements of the main paper. The test sets can detect gains of the audited size. The CC2017 gains stay above zero under block resampling.

The smallest mean gain that $n$ clips detect with 80\% power at a two-sided level of 5\% is given below. SD is the standard deviation of the per-clip gain $d_i$ of \cref{eq:gain}, and 2.80 is 1.96 plus 0.84, the normal quantiles for a 5\% two-sided level and 80\% power.
\begin{equation*}
\gain_{\min} \;=\; \frac{2.80\,\mathrm{SD}}{\sqrt{n}}.
\end{equation*}
With all 1{,}200 CC2017 clips it is 0.012 to 0.014 on video 2-way, and every CC2017 gain is far above it. On CineBrain the pooled test detects 12\%, 5\%, 17\% and 5\% of the gain ceiling on the four $N$-way metrics. A gain near 0.10 in CLIP identification passes the full rule with its floor in 90\% of the no-signal stretches with induced signal at 135 clips and 97\% at 540 (second pipeline).

\paragraph{Dependence between clips.}
Intervals over blocks of consecutive clips allow for the shared scenes of neighbouring clips. %
On CC2017 all 40 $N$-way gains of the ten decoder-subject pairs in the NEURONS format keep an interval above zero over blocks of 30 clips. So do the twelve gains of Mind-Animator. \CSstar{}'s pooled null result holds with blocks of 10 to 80 clips and the automatic length. One Holm family of 14 claims fixed before computing keeps every claim at a family-wise level of 1\%. \Cref{fig:detectfig}d,e draw the intervals.%

\section{Recommendations and limitations in detail}
\label{sec:supp-limits}

This appendix backs the main paper's limits paragraph and the hypotheses for the missing gain of the released \CSstar{}. On all usable test clips of two subjects, the protocol shows no measurable gain at the documented pairing and at nearby offsets, and \cref{tab:hypotheses} sets out the explanations and tests.

\end{document}